\documentclass[journal]{IEEEtran}
\ifdefined\pdfinfoomitdate\pdfinfoomitdate=1\pdftrailerid{LoNG}\pdfsuppressptexinfo=-1\fi
\usepackage[T1]{fontenc}
\usepackage{microtype}
\usepackage{amsmath,amssymb,bm}
\usepackage{booktabs}
\usepackage{array}
\usepackage{tabularx}
\usepackage{multirow}
\usepackage{threeparttable}
\usepackage{graphicx}
\usepackage{xcolor}
\usepackage{siunitx}
\usepackage{tikz}
\usetikzlibrary{arrows.meta,positioning,fit,calc,backgrounds,fadings}
\usepackage{cite}
\usepackage{xr-hyper}
\usepackage[colorlinks=true,linkcolor=blue!50!black,citecolor=blue!50!black,urlcolor=blue!50!black]{hyperref}
\usepackage[capitalise]{cleveref}
\makeatletter\renewcommand*{\hyper@linkfile}[3]{#1}\makeatother

\crefformat{equation}{(#2#1#3)}
\Crefformat{equation}{Equation~(#2#1#3)}
\crefrangeformat{equation}{(#3#1#4)--(#5#2#6)}
\crefmultiformat{equation}{(#2#1#3)}{ and~(#2#1#3)}{, (#2#1#3)}{, and~(#2#1#3)}

\newcommand{\tablenote}[1]{\par\vspace{2pt}\noindent{\footnotesize #1\par}}
\newcommand{\tablemark}[1]{\textsuperscript{#1}}
\newcommand{\tbd}{\textcolor{red}{tbd}}
\expandafter\def\csname res@M3@terrain@succ\endcsname{80.9}
\expandafter\def\csname res@M3@terrain@fail\endcsname{6.6}
\expandafter\def\csname res@M3@terrain@n\endcsname{1252}
\expandafter\def\csname res@M3@terrain@aftercap\endcsname{3}
\expandafter\def\csname res@M3@terrain@d02\endcsname{83}
\expandafter\def\csname res@M3@terrain@d610\endcsname{77}
\expandafter\def\csname res@M3@terrain@detour\endcsname{87.6}
\expandafter\def\csname res@M3@terrain@direct\endcsname{78.4}
\expandafter\def\csname res@M3@mazes@succ\endcsname{64.6}
\expandafter\def\csname res@M3@mazes@fail\endcsname{9.8}
\expandafter\def\csname res@M1@terrain@succ\endcsname{20.2}
\expandafter\def\csname res@M1@terrain@fail\endcsname{79.8}
\expandafter\def\csname res@M1@terrain@dsucc\endcsname{\ensuremath{-60.7}}
\expandafter\def\csname res@M1@terrain@dsucclo\endcsname{\ensuremath{-64.3}}
\expandafter\def\csname res@M1@terrain@dsucchi\endcsname{\ensuremath{-56.9}}
\expandafter\def\csname res@M1@terrain@dfail\endcsname{\ensuremath{+73.2}}
\expandafter\def\csname res@M1@terrain@dfaillo\endcsname{\ensuremath{+70.2}}
\expandafter\def\csname res@M1@terrain@dfailhi\endcsname{\ensuremath{+76.0}}
\expandafter\def\csname res@M1@mazes@succ\endcsname{11.0}
\expandafter\def\csname res@M1@mazes@fail\endcsname{89.0}
\expandafter\def\csname res@M1@mazes@dsucc\endcsname{\ensuremath{-53.6}}
\expandafter\def\csname res@M1@mazes@dsucclo\endcsname{\ensuremath{-58.4}}
\expandafter\def\csname res@M1@mazes@dsucchi\endcsname{\ensuremath{-49.0}}
\expandafter\def\csname res@M1@mazes@dfail\endcsname{\ensuremath{+79.2}}
\expandafter\def\csname res@M1@mazes@dfaillo\endcsname{\ensuremath{+74.2}}
\expandafter\def\csname res@M1@mazes@dfailhi\endcsname{\ensuremath{+83.4}}
\expandafter\def\csname res@M2@terrain@succ\endcsname{12.1}
\expandafter\def\csname res@M2@terrain@fail\endcsname{17.3}
\expandafter\def\csname res@M2@terrain@dsucc\endcsname{\ensuremath{-68.8}}
\expandafter\def\csname res@M2@terrain@dsucclo\endcsname{\ensuremath{-72.1}}
\expandafter\def\csname res@M2@terrain@dsucchi\endcsname{\ensuremath{-65.4}}
\expandafter\def\csname res@M2@terrain@dfail\endcsname{\ensuremath{+10.6}}
\expandafter\def\csname res@M2@terrain@dfaillo\endcsname{\ensuremath{+8.1}}
\expandafter\def\csname res@M2@terrain@dfailhi\endcsname{\ensuremath{+13.3}}
\expandafter\def\csname res@M2@mazes@succ\endcsname{21.4}
\expandafter\def\csname res@M2@mazes@fail\endcsname{14.9}
\expandafter\def\csname res@M2@mazes@dsucc\endcsname{\ensuremath{-43.2}}
\expandafter\def\csname res@M2@mazes@dsucclo\endcsname{\ensuremath{-48.0}}
\expandafter\def\csname res@M2@mazes@dsucchi\endcsname{\ensuremath{-38.6}}
\expandafter\def\csname res@M2@mazes@dfail\endcsname{\ensuremath{+5.1}}
\expandafter\def\csname res@M2@mazes@dfaillo\endcsname{\ensuremath{+2.0}}
\expandafter\def\csname res@M2@mazes@dfailhi\endcsname{\ensuremath{+8.2}}
\expandafter\def\csname res@S95@terrain@succ\endcsname{2.1}
\expandafter\def\csname res@S95@terrain@fail\endcsname{4.3}
\expandafter\def\csname res@S95@mazes@succ\endcsname{0.4}
\expandafter\def\csname res@S95@mazes@fail\endcsname{4.4}
\expandafter\def\csname res@S997@terrain@succ\endcsname{0.1}
\expandafter\def\csname res@S997@terrain@fail\endcsname{99.9}
\expandafter\def\csname res@S997@mazes@succ\endcsname{0.0}
\expandafter\def\csname res@S997@mazes@fail\endcsname{100.0}
\expandafter\def\csname res@N99@terrain@succ\endcsname{19.4}
\expandafter\def\csname res@N99@terrain@fail\endcsname{6.0}
\expandafter\def\csname res@N99@terrain@d02\endcsname{59}
\expandafter\def\csname res@N99@terrain@d610\endcsname{2}
\expandafter\def\csname res@N99@mazes@succ\endcsname{17.4}
\expandafter\def\csname res@N99@mazes@fail\endcsname{6.1}
\expandafter\def\csname res@M4@terrain@dsucc\endcsname{\ensuremath{+0.2}}
\expandafter\def\csname res@M4@terrain@dsucclo\endcsname{\ensuremath{-2.1}}
\expandafter\def\csname res@M4@terrain@dsucchi\endcsname{\ensuremath{+2.4}}
\expandafter\def\csname res@M4@terrain@dfail\endcsname{\ensuremath{+1.8}}
\expandafter\def\csname res@M4@terrain@dfaillo\endcsname{\ensuremath{-0.2}}
\expandafter\def\csname res@M4@terrain@dfailhi\endcsname{\ensuremath{+3.8}}
\expandafter\def\csname res@G1@terrain@succ\endcsname{68.0}
\expandafter\def\csname res@G1@terrain@fail\endcsname{32.0}
\expandafter\def\csname res@G1@terrain@dsucc\endcsname{\ensuremath{-12.9}}
\expandafter\def\csname res@G1@terrain@dsucclo\endcsname{\ensuremath{-16.4}}
\expandafter\def\csname res@G1@terrain@dsucchi\endcsname{\ensuremath{-9.6}}
\expandafter\def\csname res@G1@terrain@dfail\endcsname{\ensuremath{+25.4}}
\expandafter\def\csname res@G1@terrain@dfaillo\endcsname{\ensuremath{+21.7}}
\expandafter\def\csname res@G1@terrain@dfailhi\endcsname{\ensuremath{+29.1}}
\expandafter\def\csname res@G1@terrain@detour\endcsname{41.1}
\expandafter\def\csname res@G1@terrain@direct\endcsname{77.9}
\expandafter\def\csname res@G1@mazes@succ\endcsname{29.0}
\expandafter\def\csname res@G1@mazes@fail\endcsname{71.0}
\expandafter\def\csname res@G1@mazes@dsucc\endcsname{\ensuremath{-35.6}}
\expandafter\def\csname res@G1@mazes@dsucclo\endcsname{\ensuremath{-42.5}}
\expandafter\def\csname res@G1@mazes@dsucchi\endcsname{\ensuremath{-28.9}}
\expandafter\def\csname res@G1@mazes@dfail\endcsname{\ensuremath{+61.2}}
\expandafter\def\csname res@G1@mazes@dfaillo\endcsname{\ensuremath{+53.2}}
\expandafter\def\csname res@G1@mazes@dfailhi\endcsname{\ensuremath{+68.8}}
\expandafter\def\csname res@G2@terrain@succ\endcsname{17.7}
\expandafter\def\csname res@G2@terrain@fail\endcsname{60.2}
\expandafter\def\csname res@G2@terrain@reached\endcsname{18.4}
\expandafter\def\csname res@G2@terrain@posesucc\endcsname{0.2}
\expandafter\def\csname res@G2@terrain@missyaw\endcsname{0.25}
\expandafter\def\csname res@G2@terrain@dsucc\endcsname{\ensuremath{-63.2}}
\expandafter\def\csname res@G2@terrain@dsucclo\endcsname{\ensuremath{-66.6}}
\expandafter\def\csname res@G2@terrain@dsucchi\endcsname{\ensuremath{-59.6}}
\expandafter\def\csname res@G2@terrain@dfail\endcsname{\ensuremath{+53.6}}
\expandafter\def\csname res@G2@terrain@dfaillo\endcsname{\ensuremath{+50.0}}
\expandafter\def\csname res@G2@terrain@dfailhi\endcsname{\ensuremath{+57.3}}
\expandafter\def\csname res@G2@mazes@succ\endcsname{20.8}
\expandafter\def\csname res@G2@mazes@fail\endcsname{52.0}
\expandafter\def\csname res@G2@mazes@posesucc\endcsname{0.2}
\expandafter\def\csname res@G2@mazes@dsucc\endcsname{\ensuremath{-43.9}}
\expandafter\def\csname res@G2@mazes@dsucclo\endcsname{\ensuremath{-49.6}}
\expandafter\def\csname res@G2@mazes@dsucchi\endcsname{\ensuremath{-37.9}}
\expandafter\def\csname res@G2@mazes@dfail\endcsname{\ensuremath{+42.2}}
\expandafter\def\csname res@G2@mazes@dfaillo\endcsname{\ensuremath{+37.2}}
\expandafter\def\csname res@G2@mazes@dfailhi\endcsname{\ensuremath{+47.2}}
\expandafter\def\csname res@P1@terrain@succ\endcsname{79.7}
\expandafter\def\csname res@P1@terrain@fail\endcsname{7.8}
\expandafter\def\csname res@P1@terrain@dsucc\endcsname{\ensuremath{-1.2}}
\expandafter\def\csname res@P1@terrain@dsucclo\endcsname{\ensuremath{-3.3}}
\expandafter\def\csname res@P1@terrain@dsucchi\endcsname{\ensuremath{+0.9}}
\expandafter\def\csname res@P1@terrain@dfail\endcsname{\ensuremath{+1.2}}
\expandafter\def\csname res@P1@terrain@dfaillo\endcsname{\ensuremath{-0.6}}
\expandafter\def\csname res@P1@terrain@dfailhi\endcsname{\ensuremath{+3.1}}
\expandafter\def\csname res@P2@terrain@succ\endcsname{76.9}
\expandafter\def\csname res@P2@terrain@fail\endcsname{9.1}
\expandafter\def\csname res@P2@terrain@dsucc\endcsname{\ensuremath{-4.0}}
\expandafter\def\csname res@P2@terrain@dsucclo\endcsname{\ensuremath{-6.3}}
\expandafter\def\csname res@P2@terrain@dsucchi\endcsname{\ensuremath{-1.7}}
\expandafter\def\csname res@P2@terrain@dfail\endcsname{\ensuremath{+2.5}}
\expandafter\def\csname res@P2@terrain@dfaillo\endcsname{\ensuremath{+0.5}}
\expandafter\def\csname res@P2@terrain@dfailhi\endcsname{\ensuremath{+4.5}}
\expandafter\def\csname res@P3@terrain@succ\endcsname{80.8}
\expandafter\def\csname res@P3@terrain@fail\endcsname{6.9}
\expandafter\def\csname res@P3@terrain@dsucc\endcsname{\ensuremath{-0.1}}
\expandafter\def\csname res@P3@terrain@dsucclo\endcsname{\ensuremath{-2.0}}
\expandafter\def\csname res@P3@terrain@dsucchi\endcsname{\ensuremath{+1.9}}
\expandafter\def\csname res@P3@terrain@dfail\endcsname{\ensuremath{+0.2}}
\expandafter\def\csname res@P3@terrain@dfaillo\endcsname{\ensuremath{-1.4}}
\expandafter\def\csname res@P3@terrain@dfailhi\endcsname{\ensuremath{+1.9}}
\expandafter\def\csname res@P2N@terrain@succ\endcsname{76.4}
\expandafter\def\csname res@P2N@terrain@fail\endcsname{9.0}
\expandafter\def\csname res@P2N@terrain@dsucc\endcsname{\ensuremath{-4.5}}
\expandafter\def\csname res@P2N@terrain@dsucclo\endcsname{\ensuremath{-6.7}}
\expandafter\def\csname res@P2N@terrain@dsucchi\endcsname{\ensuremath{-2.3}}
\expandafter\def\csname res@P2N@terrain@dfail\endcsname{\ensuremath{+2.4}}
\expandafter\def\csname res@P2N@terrain@dfaillo\endcsname{\ensuremath{+0.5}}
\expandafter\def\csname res@P2N@terrain@dfailhi\endcsname{\ensuremath{+4.4}}
\expandafter\def\csname res@M3N@terrain@succ\endcsname{74.8}
\expandafter\def\csname res@M3N@terrain@fail\endcsname{8.5}
\expandafter\def\csname res@M3N@terrain@dsucc\endcsname{\ensuremath{-6.2}}
\expandafter\def\csname res@M3N@terrain@dsucclo\endcsname{\ensuremath{-8.4}}
\expandafter\def\csname res@M3N@terrain@dsucchi\endcsname{\ensuremath{-4.0}}
\expandafter\def\csname res@M3N@terrain@dfail\endcsname{\ensuremath{+1.9}}
\expandafter\def\csname res@M3N@terrain@dfaillo\endcsname{\ensuremath{+0.2}}
\expandafter\def\csname res@M3N@terrain@dfailhi\endcsname{\ensuremath{+3.7}}
\expandafter\def\csname res@R0@terrain@dsucc\endcsname{\ensuremath{-3.5}}
\expandafter\def\csname res@R0@terrain@dsucclo\endcsname{\ensuremath{-5.8}}
\expandafter\def\csname res@R0@terrain@dsucchi\endcsname{\ensuremath{-1.3}}
\expandafter\def\csname res@R0@terrain@dfail\endcsname{\ensuremath{+3.8}}
\expandafter\def\csname res@R0@terrain@dfaillo\endcsname{\ensuremath{+1.7}}
\expandafter\def\csname res@R0@terrain@dfailhi\endcsname{\ensuremath{+5.8}}
\expandafter\def\csname res@LSTM@terrain@dsucc\endcsname{\ensuremath{-2.2}}
\expandafter\def\csname res@LSTM@terrain@dsucclo\endcsname{\ensuremath{-4.3}}
\expandafter\def\csname res@LSTM@terrain@dsucchi\endcsname{\ensuremath{-0.2}}
\expandafter\def\csname res@LSTM@terrain@dfail\endcsname{\ensuremath{+1.5}}
\expandafter\def\csname res@LSTM@terrain@dfaillo\endcsname{\ensuremath{-0.2}}
\expandafter\def\csname res@LSTM@terrain@dfailhi\endcsname{\ensuremath{+3.2}}
\expandafter\def\csname res@TwoClock@terrain@dsucc\endcsname{\ensuremath{+0.9}}
\expandafter\def\csname res@TwoClock@terrain@dsucclo\endcsname{\ensuremath{-1.2}}
\expandafter\def\csname res@TwoClock@terrain@dsucchi\endcsname{\ensuremath{+3.0}}
\expandafter\def\csname res@TwoClock@terrain@dfail\endcsname{\ensuremath{+1.0}}
\expandafter\def\csname res@TwoClock@terrain@dfaillo\endcsname{\ensuremath{-0.6}}
\expandafter\def\csname res@TwoClock@terrain@dfailhi\endcsname{\ensuremath{+2.7}}

\expandafter\def\csname res@grid@train@mem\endcsname{23.4}
\expandafter\def\csname res@image@train@mem\endcsname{33.8}

\expandafter\def\csname res@P3@gaze@side\endcsname{50}
\expandafter\def\csname res@P3@gaze@dev\endcsname{20.3}
\expandafter\def\csname res@P3@gaze@strong\endcsname{47}
\expandafter\def\csname res@P3@gaze@onside\endcsname{52}
\expandafter\def\csname res@P3@gaze@turnyaw\endcsname{0.1}
\expandafter\def\csname res@M3N@gaze@side\endcsname{57}
\expandafter\def\csname res@M3N@gaze@dev\endcsname{26.5}
\expandafter\def\csname res@M3N@gaze@strong\endcsname{56}
\expandafter\def\csname res@M3N@gaze@onside\endcsname{49}
\expandafter\def\csname res@M3N@gaze@turnyaw\endcsname{6.6}
\expandafter\def\csname res@M3@gaze@side\endcsname{79}
\expandafter\def\csname res@M3@gaze@dev\endcsname{13.4}
\expandafter\def\csname res@M3@gaze@strong\endcsname{90}
\expandafter\def\csname res@M3@gaze@onside\endcsname{71}
\expandafter\def\csname res@M3@gaze@turnyaw\endcsname{12.3}

\expandafter\def\csname res@M3@recon@noreturn\endcsname{54}
\expandafter\def\csname res@M3@recon@memory\endcsname{5.8}
\expandafter\def\csname res@M3@recon@frame\endcsname{14.8}

\makeatletter
\newcommand{\res}[3]{\ifdefined\res@rows\res@cell{#1}{#2}{#3}\else\res@plain{#1}{#2}{#3}\fi}
\newcommand{\resrows}[1]{\def\res@rows{#1}}
\newcommand{\res@plain}[3]{\ifcsname res@#1@#2@#3\endcsname\csname res@#1@#2@#3\endcsname\else\tbd\fi}
\def\res@better@succ{>}
\def\res@better@fail{<}
\def\res@better@mem{<}
\newcount\res@count
\newlength{\res@width}
\newcommand{\res@cell}[3]{%
  \ifcsname res@better@#3\endcsname
    \let\res@best\@empty \res@count=0
    \@for\res@arm:=\res@rows\do{%
      \ifcsname res@\res@arm @#2@#3\endcsname
        \advance\res@count by 1
        \edef\res@value{\csname res@\res@arm @#2@#3\endcsname}%
        \ifx\res@best\@empty \let\res@best\res@value
        \else\ifdim\res@value pt\csname res@better@#3\endcsname\res@best pt\relax \let\res@best\res@value\fi\fi
      \fi}%
    \ifcsname res@#1@#2@#3\endcsname
      \settowidth{\res@width}{00.0}%
      \makebox[\res@width][r]{%
        \ifnum\res@count>1 \ifdim\csname res@#1@#2@#3\endcsname pt=\res@best pt\relax
          \textbf{\res@plain{#1}{#2}{#3}}\else\res@plain{#1}{#2}{#3}\fi
        \else\res@plain{#1}{#2}{#3}\fi}%
    \else\tbd\fi
  \else\res@plain{#1}{#2}{#3}\fi}
\newcommand{\resn}[3]{\settowidth{\res@width}{00.0}\makebox[\res@width][r]{\res@plain{#1}{#2}{#3}}}
\newcommand{\resd}[3]{\settowidth{\res@width}{$+$00.0}\makebox[\res@width][r]{\res@plain{#1}{#2}{#3}}}
\newcommand{\resdd}[3]{\settowidth{\res@width}{$+$00.0}\makebox[\res@width][r]{\res@plain{#1}{#2}{d#3}}}
\makeatother
\newcommand{\ours}{LoNG}

\definecolor{cFast}{HTML}{0072B2}
\definecolor{cSlow}{HTML}{D55E00}
\definecolor{cPerc}{HTML}{009E73}
\definecolor{cInk}{HTML}{1A1A1A}
\definecolor{cMute}{HTML}{6A6A6A}
\definecolor{cRule}{HTML}{C9C9C9}
\colorlet{cFastFill}{cFast!13}
\colorlet{cSlowFill}{cSlow!13}
\colorlet{cPercFill}{cPerc!13}
\colorlet{cPanel}{black!3}

\tikzset{
  tanfig/.style={font=\sffamily\footnotesize, text=cInk, line cap=round, line join=round,
               >={Stealth[length=1.9mm,width=1.5mm]}},
  note/.style={font=\sffamily\footnotesize, text=cMute, align=center, inner sep=1.5pt},
  lbl/.style={font=\sffamily\footnotesize, text=cInk, align=center, inner sep=1.5pt},
  panel/.style={font=\sffamily\footnotesize\bfseries, text=cInk, anchor=base west, inner sep=0pt},
  blk/.style={draw=cInk!75, line width=0.5pt, rounded corners=1.5pt, align=center,
              inner sep=3pt, minimum height=8.5mm, fill=white},
  inp/.style={blk, draw=cInk!55},
  perc/.style={blk, draw=cPerc!80!black, fill=cPercFill},
  fastb/.style={blk, draw=cFast!85!black, fill=cFastFill},
  slowb/.style={blk, draw=cSlow!85!black, fill=cSlowFill},
  neut/.style={blk, fill=black!5},
  train/.style={blk, draw=cMute, densely dashed, fill=white},
  sig/.style={circle, draw=cInk!75, line width=0.5pt, inner sep=1.2pt, fill=white, minimum size=5.4mm},
  flow/.style={->, draw=cInk!85, line width=0.55pt},
  tflow/.style={->, draw=cMute, line width=0.5pt, densely dashed},
  junction/.style={circle, fill=cInk!85, inner sep=0pt, minimum size=2.6pt},
  curve/.style={line width=1.05pt, line join=round, line cap=round},
  area/.style={fill opacity=0.13},
  rule/.style={draw=cRule!75, line width=0.25pt},
  baseline/.style={draw=cInk!60, line width=0.4pt},
  tickmark/.style={draw=cInk!60, line width=0.35pt},
  ticklabel/.style={font=\sffamily\footnotesize, text=cInk!85, inner sep=1.5pt},
}

\usepackage{placeins}
\usepackage{float}

\newcommand{\imagefiles}[1]{}

\begin{document}
\bstctlcite{ieee:bstcontrol}

\title{\ours{}: Learning Unified Humanoid Locomotion, Navigation, and Gaze}
\author{Fan Yang, David Hoeller, Mitja Alge, Dylan Vogel, Julian Nubert, Nikita Rudin, Cesar Cadena, and Marco Hutter%
\thanks{This work has been submitted to the IEEE for possible publication. Copyright may be transferred without notice, after which this version may no longer be accessible.}%
\thanks{F. Yang, C. Cadena, and M. Hutter are with the Robotic Systems Lab, ETH Zurich, 8092 Zurich, Switzerland (e-mail: fanyang1@ethz.ch).}%
\thanks{D. Hoeller, M. Alge, D. Vogel, J. Nubert, and N. Rudin are with Flexion Robotics AG, 8047 Zurich, Switzerland.}}
\markboth{}{}
\maketitle

\begin{abstract}
Humanoid navigation on rough terrain often uses perception, planning, and locomotion modules with fixed interfaces, or multi-stage teacher--student training.
We present \ours{}, which learns locomotion, navigation, and gaze in one policy and one training stage, without human motion references, a teacher policy, or pretrained modules.
Learning them at once is hard: decisions range from subsecond balance corrections to route choices rewarded seconds later, and no label says where to look.
\ours{} separates these time scales in the objective: a dense stability channel and a sparse navigation channel each have their own critic and horizon.
Navigation is learned from a goal reward that prescribes no path.
Gaze is part of the action, guided by a self-supervised hindsight prior that rewards the head for having looked where the robot walked next.
Each depth frame is reprojected into a robot-centric height grid that stays aligned as the head moves.
In simulation, \ours{} reaches \res{M3}{terrain}{succ}\,\% of goals on terrain with obstacles and mazes, against at most \res{M1}{terrain}{succ}\,\% with the same reward at a shared horizon.
On the robot, one policy walks over stairs, detours around obstacles, and reaches goals beyond \SI{20}{\meter}.
\end{abstract}


\section{Introduction}
\label{sec:intro}

\begin{figure*}[!t]
  \centering
  \input{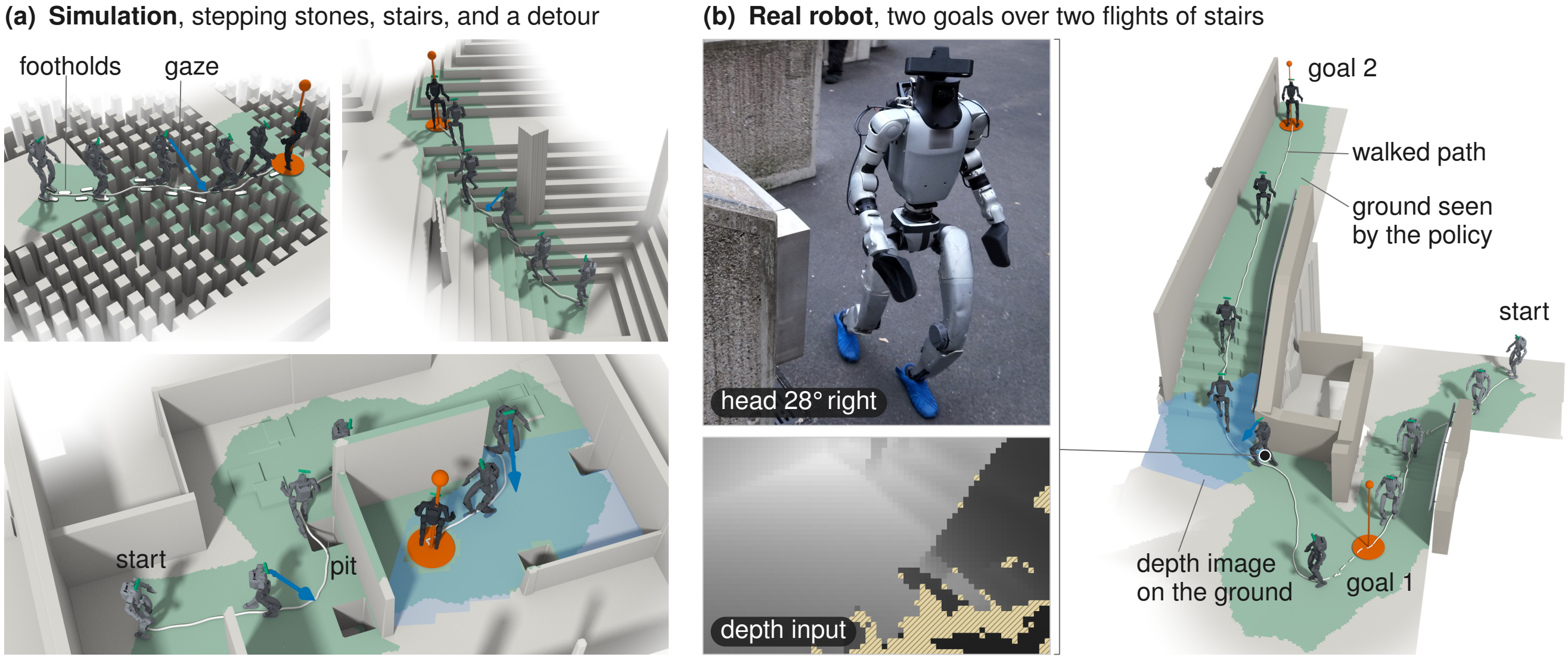}\par
  \caption{\ours{} learns whole-body control, goal-directed navigation, and gaze in one recurrent policy, trained jointly from scratch. (a)~In simulation, the robot crosses stepping stones, climbs stairs, and walks \SI{9.4}{\meter} around a wall and along the rim of a pit to a goal \SI{4.0}{\meter} away. (b)~The real robot reaches two goals over two flights of stairs and around a low wall (\SI{22.0}{\meter} walked, \SI{2.9}{\meter} climbed); between the goals, the operator guides it aside under the same policy to let people pass (dashed). The view of the robot and the depth image, the policy's only terrain input (darker: nearer; hatched: no return), show the instant of the marked robot. The scene in~(b) is an offline visualization of the recorded run on a lidar map. The robot is drawn from light to dark gray over time. In the images of this paper, identifying details such as the lettering on the robot are blurred, and in \cref{fig:course,fig:stones,fig:arm} the surroundings are faded toward white.}
  \label{fig:teaser}
\end{figure*}

\IEEEPARstart{A}{humanoid} that walks to a goal beyond its current view makes decisions on three time scales.
It corrects its balance within a fraction of a gait cycle, chooses footholds and a gaze direction for the next one or two steps, and commits to a route whose outcome is known only seconds later.
These decisions are coupled: which route is traversable depends on how well the robot walks, where it can step depends on what its camera has seen, and what the camera sees depends on where the body and the head have moved.
Common practice decouples them through fixed interfaces: a mapper fuses sensor data, a planner selects a route, and a locomotion controller tracks velocity commands~\cite{miki2022learning,wellhausen2021rough}.
While this supports independent development, the planner must approximate what the controller can traverse, and the controller does not know the planner's intent.
In a narrow passage, for example, the planner must leave room for the arms, which it cannot move out of the way.
Policies trained by reinforcement learning (RL) have narrowed this gap, by learning locomotion and local navigation together~\cite{rudin2022advanced,he2024agile} or navigation over pretrained skills~\cite{hoeller2024anymal,lee2024learning,zhang2024resilient}.
Their training, however, is often decoupled in turn: a teacher with privileged access to the terrain is distilled into a student that uses only deployable sensing~\cite{lee2020learning,miki2022learning,agarwal2022legged,cheng2024extreme}, a scheme recently extended to humanoid navigation~\cite{han2026guidewalk}.
Such a teacher can walk without looking, so its actions do not show the student where to look.
We therefore ask: can whole-body control, goal-directed navigation, and gaze instead be learned jointly, in one stage and in one network?

Two difficulties stand in the way.
The first lies in the objective.
RL for legged robots is typically actor--critic, most often proximal policy optimization (PPO)~\cite{schulman2017proximal,rudin2022learning}: a learned value function, the critic, estimates the discounted sum of future rewards, and the discount sets the horizon over which the consequences of an action are counted.
For this task, a single horizon is a compromise, because rewards differ in their \emph{response time}, the delay with which they respond to an action.
Rewards for balance and contact respond within a fraction of a second, whereas a sparse reward for reaching the goal arrives after many seconds.
A dense reward for progress toward the goal would respond sooner, but it prescribes the path: the policy loses reward when it explores, takes a detour, or chooses easier terrain.
Without one, a short horizon discounts the goal reward to almost nothing before it reaches the route decision, whereas a long horizon adds the variance of long returns to the stability signal.
The second difficulty lies in perception.
A walking human chooses where to look: the head is held steady in pitch~\cite{pozzo1990head} and turns toward the future direction of the path before the body follows~\cite{grasso1998eye}.
A camera on an actuated neck gives the policy the same choice.
We want the robot to look ahead as a human does, toward the path it is about to walk.
But this path is not planned in advance: the route is the policy's own choice, known only once the robot has walked it.

To address both difficulties, we present \ours{}.
It separates the time scales in the learning objective rather than in a control hierarchy: one policy commands every joint at every control step, while rewards are evaluated over horizons that match their response times, short for balance and long for reaching the goal.
We refer to this as temporal abstraction in the objective.
For perception, it lets the robot's own motion supervise the gaze.
In summary, to learn whole-body control, goal-directed navigation, and gaze jointly in one training stage, we make the following contributions:
\begin{enumerate}
  \item \emph{Temporal Abstraction in the Objective:}
  We separate the reward by response time into a dense stability channel and a sparse navigation channel, each with its own critic, privileged inputs, and discount horizon, optimized jointly in one PPO update.
  Navigation is thereby learned from a sparse reward on the goal pose, with no dense progress reward to prescribe a path (\cref{sec:objective}).

  \item \emph{Active Perception With a Hindsight Gaze Prior:}
  We make the neck joints part of the whole-body action and guide the gaze with a self-supervised hindsight prior, which rewards the head for having looked where the robot walked next.
  The policy thus learns where to look without gaze labels or a planned path.
  To keep the depth representation aligned as the head moves, we reproject each depth frame explicitly into a robot-centric height grid and leave the fusion of frames to the policy's recurrent memory (\cref{sec:perception}).

  \item \emph{One-Stage Training and Direct Transfer to Hardware:}
  We train a single recurrent policy from scratch in one stage, without human motion references, a teacher policy, or pretrained modules.
  It transfers directly to a Unitree G1 with a two-degree-of-freedom neck, where it walks over stairs and stepping stones, detours around walls and obstacles, and reaches goals more than \SI{20}{\meter} away, with depth as its only terrain input (\cref{sec:policy,sec:environment,sec:exp_real}).
\end{enumerate}

On the robot, the policy chooses its route, speed, gaze, and footholds itself; \cref{fig:teaser}(b) shows two consecutive goals from these experiments.
Since one policy commands every joint, the robot also walks through narrow spaces, where its arms give way to obstacles (\cref{sec:exp_real}).

\section{Related Work}
\label{sec:related}

\subsection{Learned Legged Locomotion and Navigation}
RL in massively parallel simulation is widely used for legged locomotion control~\cite{rudin2022learning,mittal2025isaaclab}.
Blind policies trained with privileged information cross natural terrain~\cite{lee2020learning,kumar2021rma}, and exteroception, as an elevation map~\cite{miki2022learning} or as egocentric depth~\cite{agarwal2022legged,cheng2024extreme,zhuang2023robot}, extends learned locomotion to stairs, gaps, and parkour-like obstacles, also on humanoids~\cite{zhuang2024humanoid,long2024learning,wang2025beamdojo,sun2026now}.
Most of these policies follow an externally supplied velocity and leave route selection to an operator or a planner.
Navigation is classically a separate layer: a planner, geometric~\cite{wellhausen2021rough} or learned~\cite{yang2023iplanner}, supplies a path, which a locomotion controller follows through velocity commands.
Goal-conditioned policies learn locomotion and local navigation jointly~\cite{rudin2022advanced,he2024agile,zhang2026ame}, and hierarchical systems train a navigation policy on top of pretrained locomotion skills~\cite{hoeller2024anymal,lee2024learning,zhang2024resilient}.
Recurrent end-to-end policies solve point-goal navigation in simulation~\cite{wijmans2020ddppo} and, on quadrupedal and wheeled-legged robots, escape dead ends and solve mazes~\cite{yang2025spatially,wang2026guide}, where they command a separately trained locomotion layer.
Without such a layer, Magnus et al.~\cite{magnus2026remember} learn spatial memory and joint-level control of a quadruped in one policy, which explores mazes from height samples without a goal.
Recent humanoid systems combine locomotion and navigation in one network: Gallant~\cite{ben2026gallant} learns both from a voxelized lidar scan, with a goal reward paid in the final seconds of an episode~\cite{rudin2022advanced} and a directional velocity term, and GuideWalk~\cite{han2026guidewalk} distills a composite teacher into a policy on depth and a lidar elevation map and refines it with RL.
Among the learned goal-reaching systems of \cref{tab:related}, \ours{} learns the joint-level control of a humanoid together with its gaze, with depth as its only terrain input, in one training stage.
The same policy extends to discontinuous terrain such as gaps and stepping stones, without a separate foothold predictor~\cite{heyrman2026watch}.

\begin{table}[t]
  \centering
  \caption{Learned Goal-Reaching Systems}
  \label{tab:related}
  \footnotesize\setlength{\tabcolsep}{1.7pt}
  \begin{threeparttable}
  \begin{tabularx}{\columnwidth}{@{}Xclllc@{}}
    \toprule
    Work & Robot & Terrain input & Output & Training & Gaze \\
    \midrule
    Rudin et al.~\cite{rudin2022advanced} & Q & height samples & joints & one stage & -- \\
    Hoeller et al.~\cite{hoeller2024anymal} & Q & depth, lidar & joints & modular & -- \\
    Yang et al.~\cite{yang2025spatially} & WL & depth & velocity & separate layers & -- \\
    Wang et al.~\cite{wang2026guide} & Q & depth & velocity & separate layers & -- \\
    G\"okbakan et al.~\cite{gokbakan2026leap} & Q & depth & velocity & separate layers & \checkmark \\
    Zhang et al.~\cite{zhang2026ame} & Q, B & elev.\ map & joints & teacher--student & -- \\
    Ben et al.~\cite{ben2026gallant} & H & lidar voxels & joints & one stage & -- \\
    Han et al.~\cite{han2026guidewalk} & H & depth, elev.\ map & joints & distill, refine & -- \\
    \midrule
    \textbf{\ours{} (ours)} & H & depth & joints & one stage & \checkmark \\
    \bottomrule
  \end{tabularx}
  \tablenote{Q: quadruped, WL: wheeled-legged, B: biped, H: humanoid. Output and training refer to the policy that receives exteroception; separate layers: a navigation policy above a separately trained locomotion policy. Gaze: the policy directs the camera.}
  \end{threeparttable}
\end{table}

\subsection{Multiple Horizons and Objectives in Policy Optimization}
Temporal abstraction in RL is classically formulated through options and semi-Markov decision processes~\cite{sutton1999between} and realized by hierarchical agents whose levels act at different rates~\cite{vezhnevets2017feudal}.
We keep a single policy that acts at every step and abstract time in the value estimate instead.
Several discount factors can represent several horizons of one reward~\cite{fedus2019hyperbolic,sun2026representation}, and random network distillation~\cite{burda2019exploration} gives PPO one value head and discount per reward, extrinsic and intrinsic.
Multi-critic actor learning~\cite{mysore2022multicritic} keeps one critic per behavior style for a shared actor, so that the styles do not interfere in the value estimate.
Policies for legged navigation and humanoid soccer adopt it to train one critic on task rewards and another on shaping or style terms~\cite{wang2026guide,wang2025soccer}.
BeamDojo~\cite{wang2025beamdojo} trains one critic on dense locomotion rewards and one on a sparse foothold reward, and normalizes their advantages separately.
GCR-PPO~\cite{munn2025scalable} also decomposes the reward with a multi-head critic and resolves conflicts between the per-objective gradients by priority, building on gradient surgery~\cite{yu2020gradient}.
Following these methods, we give each critic its own privileged inputs~\cite{pinto2018asymmetric} and a discount horizon matched to the response time of its channel.

\subsection{Active Perception and Depth Representations}
Active perception treats sensing as a process that the agent controls according to its task~\cite{bajcsy1988active}.
On legged robots, the camera is usually fixed to the body, and its limited field of view may cause a navigation policy to miss traversable openings in confined spaces~\cite{wang2026guide}.
Systems whose policy directs the camera differ in what supervises the gaze: a reward toward a task-relevant object~\cite{wang2025soccer}, head targets learned from human demonstrations~\cite{zhao2026halomi}, or, in agile flight, a reward toward a planned reference path~\cite{song2023learning}.
Other systems give the gaze no reward and let it emerge from the task, for the pan-tilt camera of a quadruped~\cite{gokbakan2026leap} and for a gaze that attends within a height scan~\cite{li2026taga}.
We guide the gaze with a prior whose target is the position that the robot itself reaches a moment later, assigned in hindsight, as goals are in hindsight experience replay~\cite{andrychowicz2017hindsight}.

For the depth input, egocentric policies pass the image to a learned encoder~\cite{agarwal2022legged,cheng2024extreme,zhuang2023robot}, and elevation-map policies receive a map that a separate module has fused over time~\cite{miki2022learning}.
Between the two, ADAPT~\cite{shao2026adapt} rasterizes a lidar point cloud into two robot-centric projections, a horizontal elevation map and a vertical distance map, and reports less training memory and time than methods on depth images or voxel grids.
We compute a horizontal projection of this kind from each depth frame of the actuated camera, so that each grid cell keeps its place relative to the torso when the head moves, and leave the fusion of successive frames to a recurrent memory~\cite{yang2025spatially}, supervised by an auxiliary terrain reconstruction~\cite{jaderberg2017reinforcement,mirowski2017learning}.

\section{Problem Statement}
\label{sec:problem}

A humanoid robot must reach a goal pose on rough, cluttered terrain using only onboard sensing.
A goal consists of a planar position $\mathbf{p}_g$ and a final heading $\psi_g$, with a time budget $T_g$.
For torso position $\mathbf{p}_t=(x_t,y_t)$ and heading $\psi_t$, the remaining distance is $d_t=\lVert\mathbf{p}_g-\mathbf{p}_t\rVert_2$ and the heading error is \mbox{$\Delta\psi_t=\operatorname{wrap}_{[-\pi,\pi)}(\psi_g-\psi_t)$}.
A \emph{pose capture} occurs once position and heading are within tolerance at the same time:
\begin{equation}
  d_t\le\varepsilon_p,\qquad |\Delta\psi_t|\le\varepsilon_\psi,
  \label{eq:pose_capture}
\end{equation}
where $\varepsilon_p=\SI{0.5}{\meter}$ and $\varepsilon_\psi=\SI{0.1}{\radian}$.
An episode is a \emph{success} if pose capture occurs before $T_g$ expires.
The terrain between start and goal contains stairs, gaps, stepping stones, uneven ground, and obstacles; some goals lie behind barriers or inside mazes and can be reached only by a detour.
The robot is given no map, path, or intermediate waypoint.

The robot has $23$ actuated body joints and a two-degree-of-freedom neck (yaw and pitch) that carries a stereo depth camera.
At control step $t$, the robot observes \mbox{$\mathbf{o}_t=(\mathbf{D}_t,\mathbf{x}^{\mathrm{prop}}_t,\mathbf{x}^{\mathrm{goal}}_t)$}: the depth image $\mathbf{D}_t$, the proprioception $\mathbf{x}^{\mathrm{prop}}_t\in\mathbb{R}^{84}$, and the goal $\mathbf{x}^{\mathrm{goal}}_t\in\mathbb{R}^{5}$.
The proprioception comprises the estimated linear and angular velocity and the gravity vector in the torso frame, the positions and velocities of all $25$ joints, and the previous action.
The goal is expressed in the current torso frame, as its direction, its logarithmically compressed distance, and the cosine and sine of the heading error (\cref{S-sec:details}).
A single policy $\pi_\theta$ maps $\mathbf{o}_t$ directly to an action $\mathbf{a}_t\in\mathbb{R}^{25}$, one component per joint.
Because $\mathbf{o}_t$ does not determine the state $s_t$, the problem is partially observable and the policy is recurrent.
We seek the parameters $\theta$ that maximize the probability of success over the terrains and goals.

\section{Method}
\label{sec:method}
\subsection{Overview}
\label{sec:overview}

\begin{figure*}[t]
  \centering
  \begin{tikzpicture}[tanfig, x=1.271cm]
  \def\xa{0.903}\def\xb{12}
  \def\xstab{4.806}\def\xwin{6.322}\def\xnav{8.472}\def\xmax{10.806}
  \def\xh{0.30}
  \def\hb{0.44}
  \def\hd{0.24}
  \def\yn{0.52}
  \def\ys{1.14}
  \def\yr{2.12}
  \def\yd{2.52}
  \tikzset{
    hd/.style={font=\sffamily\footnotesize\bfseries, text=cInk, anchor=base east, inner sep=0pt},
    tx/.style={font=\sffamily\footnotesize, text=cInk, anchor=base, inner sep=0pt},
    mt/.style={font=\sffamily\footnotesize, text=cMute, anchor=base, inner sep=0pt},
  }
  \newcommand{\pill}[5]{\draw[line cap=round, line width=#5cm, #1]
    ({#2+0.5*#5/1.271},#4) -- ({#3-0.5*#5/1.271},#4);}
  \node[hd] at (\xh,\yd+0.30) {Decision};
  \node[mt, anchor=base east] at (\xh,\yd-0.07) {time to its outcome};
  \pill{cFast!80}{\xa}{\xstab}{\yd}{\hd}
  \pill{cPerc!80}{5.097}{6.903}{\yd}{\hd}
  \pill{cSlow!80}{8.097}{\xmax}{\yd}{\hd}
  \node[tx] at (2.855,\yd+0.30) {balance and contact};
  \node[tx] at (6.000,\yd+0.30) {foothold and gaze};
  \node[tx] at (9.452,\yd+0.30) {route to the goal};

  \fill[black!4] (\xwin,0) rectangle (\xb,\yr);
  \node[hd] at (\xh,0.5*\ys+0.5*\yn+0.11) {Reward channel};
  \node[mt, anchor=base east] at (\xh,0.5*\ys+0.5*\yn-0.26) {horizon of its critic};
  \foreach \y/\c/\xe in {\ys/cFast/\xstab, \yn/cSlow/\xnav} {
    \fill[\c!14] (\xa,\y-0.5*\hb) rectangle (\xe,\y+0.5*\hb);
    \fill[\c] (\xe-0.045,\y-0.5*\hb) rectangle (\xe,\y+0.5*\hb);
  }
  \node[tx, anchor=base west] at (\xa+0.11,\ys-0.085) {stability, $\gamma_{\mathrm{stab}}={}$\num{0.95}};
  \node[tx, anchor=base west] at (\xa+0.11,\yn-0.085) {navigation, $\gamma_{\mathrm{nav}}={}$\num{0.997}};
  \node[tx, anchor=base west] at (\xstab+0.09,\ys-0.085) {\SI{0.4}{\second}};
  \node[tx, anchor=base west] at (\xnav+0.09,\yn-0.085) {\SI{6.7}{\second}};
  \draw[cInk!80, line width=0.5pt, densely dashed] (\xwin,0) -- (\xwin,\yr);
  \node[mt, anchor=base east] at (\xwin-0.15,\ys+0.5*\hb+0.26) {rewards observed within a rollout of \num{64} steps (\SI{1.28}{\second})};
  \node[mt, anchor=base west] at (\xwin+0.15,\ys+0.5*\hb+0.26) {credit carried by the value function};

  \def\ytop{3.24}
  \draw[cInk, line width=0.5pt] (\xa,\ytop) -- (\xb,\ytop);
  \foreach \d in {0,3,6,9} \foreach \k in {2,...,9} {
    \pgfmathsetmacro{\xt}{\xa+\d+3*log10(\k)}
    \ifdim\xt pt<12.001pt \draw[cInk, line width=0.3pt] (\xt,\ytop) -- ++(0,0.06);\fi
  }
  \foreach \d/\l in {0/1,3/10,6/100,9/1000,11.097/5000} {
    \draw[cInk, line width=0.5pt] (\xa+\d,\ytop) -- ++(0,0.11);
    \node[tx] at (\xa+\d,\ytop+0.22) {\l};
  }
  \node[tx, anchor=base east] at (\xh,\ytop+0.22) {control steps (\SI{50}{\hertz})};
  \draw[cInk, line width=0.5pt] (\xa,0) -- (\xb,0);
  \foreach \d in {0,3,6,9} \foreach \k in {2,...,9}
    \draw[cInk, line width=0.3pt] ({\d+3*log10(\k)},0) -- ++(0,-0.06);
  \foreach \x/\l in {3/0.1,6/1,9/10,12/100} {
    \draw[cInk, line width=0.5pt] (\x,0) -- (\x,-0.11);
    \node[tx] at (\x,-0.43) {\l};
  }
  \draw[cInk, line width=0.5pt] (\xa,0) -- (\xa,-0.11);
  \node[tx] at (\xa,-0.43) {0.02};
  \node[tx, anchor=base east] (tl) at (\xh,-0.43) {time after an action (s)};
  \draw[cRule, line width=0.3pt, line cap=butt] (tl.west |- 0,\yr) -- (\xb,\yr);
\end{tikzpicture}\par
  \caption{Time scales of the task (top) and of the objective (bottom). Each kind of decision spans the approximate time until its outcome shows. Each reward channel extends to the return horizon of its own critic, $1/(1-\gamma_k)$ control steps of \SI{20}{\milli\second} for the discount $\gamma_k$: the stability horizon covers balance and contact, and the navigation horizon reaches the time scale of a route. The dashed line marks the length of a rollout, beyond which credit is carried by the value function.}
  \label{fig:scales}
\end{figure*}
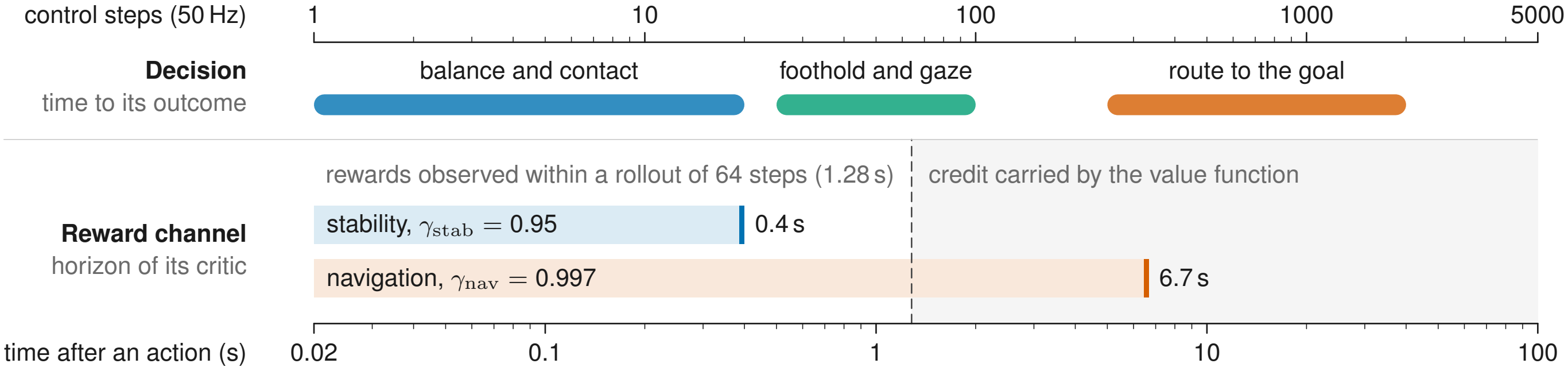

\begin{figure*}[t]
  \centering
  \begin{tikzpicture}[tanfig, x=1mm, y=1cm]
  \newcommand{\q}[1]{{\color{cMute}#1}}
  \tikzset{
    every node/.append style={minimum height=0pt},
    w/.style={text width=\dimexpr#1-6.5pt\relax},
    blk/.append style={minimum height=8mm},
    low/.style={minimum height=6.5mm},
    sig/.append style={minimum size=5mm, inner sep=0.8pt},
    rc/.style={rounded corners=2pt},
    hd/.style={font=\sffamily\footnotesize\bfseries, text=cInk, inner sep=0pt},
    wire/.style={note, text=cInk, inner sep=2pt},
    tsolid/.style={->, draw=cMute, line width=0.5pt},
    tjunction/.style={junction, fill=cMute},
  }
  \def\yb{-1.20}
  \def\yf{0.72}
  \def\yl{-1.60}
  \def\yg{-2.10}
  \def\yq{1.47}
  \def\yN{1.995}
  \def\yS{2.845}
  \def\yt{2.42}
  \def\yT{3.37}
  \def\ytap{1.02}
  \def\xl{31.8}\def\xr{156}\def\xp{65.7}
  \node[inp, w=22.4mm] (depth) at (16.2,0)   {Depth image};
  \node[inp, w=22.4mm] (prop)  at (16.2,\yb) {Proprioception\\and goal};
  \node[inp, w=20mm] (body) at (170.2,0)   {Body joints\\\q{23 targets}};
  \node[perc, w=20mm]              (neck) at (170.2,\yb) {Neck joints\\\q{2 targets}};
  \node[train, w=22.4mm] (priv)  at (16.2,\yt)  {Privileged\\state};
  \node[train, w=20mm]   (truth) at (170.2,\yt) {True terrain\\height};
  \begin{scope}[on background layer]
    \fill[cPanel, rounded corners=3pt] (\xp,\yl) rectangle (\xr,\yf);
    \draw[cRule, line width=0.5pt, rounded corners=3pt] (\xp,\yl) rectangle (\xr,\yf);
    \draw[cMute!70, line width=0.5pt, densely dashed, rounded corners=3pt] (\xl,\yq) rectangle (\xr,\yT);
  \end{scope}
  \node[hd, anchor=base east] at (\xr,\yf+0.13) {Policy $\pi_\theta$};
  \node[hd, anchor=base east] at (\xr,\yT+0.13) {Training only};
  \node[blk, fill=white, w=18.5mm] (reproj) at (40.65,0) {Depth\\reprojection};
  \node[neut, w=12.5mm]  (enc)    at (75.95,0)     {Terrain\\encoder};
  \node[sig]             (cat)    at (93.45,0)  {$\mathbf{z}_t$};
  \node[neut, w=26mm]    (mem)    at (117.7,0)  {Recurrent memory\\\q{SRU}};
  \node[neut, w=10.5mm]  (head)   at (146.45,0) {Policy\\head};
  \draw[flow] (depth) -- (reproj);
  \draw[flow] (reproj) -- node[wire, above, pos=0.40] {height grid} (enc);
  \draw[flow] (enc) -- (cat);
  \draw[flow, rc] (prop.east) -| (cat.south);
  \node[junction] (jp) at (40.65,\yb) {};
  \draw[flow] (jp) -- (reproj.south);
  \node[wire, anchor=west] at (41.9,-0.80) {camera pose};
  \draw[flow] (cat) -- (mem);
  \draw[flow] (mem) -- node[wire, above, pos=0.28] {$\mathbf{y}_t$} (head);
  \draw[flow, rc] ([xshift=5.5mm]mem.south) -- ++(0,-0.42) -| ([xshift=-5.5mm]mem.south);
  \node[wire, anchor=west] at ([xshift=6.5mm,yshift=-2.3mm]mem.south) {$(\mathbf{h}_t,\mathbf{c}_t)$};
  \draw[flow] (head) -- (body);
  \draw[flow, rc] (head.south) |- (neck.west);
  \draw[->, draw=cPerc!85!black, line width=0.8pt, rounded corners=3pt]
    (neck.south) -- (170.2,\yg) -- (0.3,\yg) -- (0.3,0) -- (depth.west);
  \node[note, text=cInk, anchor=south, inner ysep=2pt] at (85.25,\yg) {gaze: the neck moves the camera};
  \node[fastb, low, w=22.5mm] (vs) at (47.35,\yS) {Stability critic};
  \node[slowb, low, w=22.5mm] (vn) at (47.35,\yN) {Navigation critic};
  \node[blk, draw=cInk!60, w=19.5mm, minimum height=15mm] (comb) at (78.35,\yt) {Horizon-split\\policy update};
  \node[neut, low, w=22mm] (dec) at (130.6,\yt) {Terrain decoder};
  \node[tjunction] (jq) at (29.6,\yt) {};
  \draw[tsolid, -] (priv) -- (jq);
  \draw[tsolid, rc] (jq) |- (vs.west);
  \draw[tsolid, rc] (jq) |- (vn.west);
  \draw[tsolid, draw=cFast!85!black] (vs.east) -- node[wire, above, pos=0.42, inner ysep=1pt] {$\hat{A}^{\mathrm{stab}}$} (vs.east -| comb.west);
  \draw[tsolid, draw=cSlow!85!black] (vn.east) -- node[wire, above, pos=0.42, inner ysep=1pt] {$\hat{A}^{\mathrm{nav}}$} (vn.east -| comb.west);
  \draw[tsolid] (truth) -- node[wire, above, pos=0.58] {target} (dec);
  \draw[tsolid] (dec) -- node[wire, above] {$L_{\mathrm{rec}}$} (comb);
  \draw[tflow, rc] ([xshift=3.6mm]enc.north) -- ([xshift=3.6mm]enc.north |- 0,\ytap) -| ([xshift=-6mm]dec.south);
  \node[wire, anchor=south] at (104.3,\ytap) {intermediate feature map};
  \coordinate (jy) at ([xshift=6mm]dec.south |- mem);
  \draw[tflow] (jy) -- (jy |- dec.south);
  \node[junction] at (jy) {};
  \draw[tflow] ([xshift=-4mm]comb.south) -- ([xshift=-4mm]comb.south |- 0,\yf);
  \node[wire, anchor=east] at ([xshift=-5mm]comb.south |- 0,0.5*\yf+0.5*\yq) {$\nabla_\theta L_{\mathrm{actor}}$};
\end{tikzpicture}\par
  \caption{Policy and training signals of \ours{}. A fixed geometric reprojection maps each depth image to a height grid, with the camera pose from the neck angles and the estimated attitude. In the policy $\pi_\theta$ (shaded), a spatially-enhanced recurrent unit (SRU) integrates the encoded grid, proprioception, and goal over time. The policy head sets all joint targets, and the neck moves the camera (green). In training only (dashed), two critics on privileged state supply the advantages $\hat{A}^{\mathrm{stab}}$ and $\hat{A}^{\mathrm{nav}}$, normalized per channel, to the policy update, and a terrain decoder reconstructs the true terrain height from memory (loss $L_{\mathrm{rec}}$).}
  \label{fig:overview}
\end{figure*}
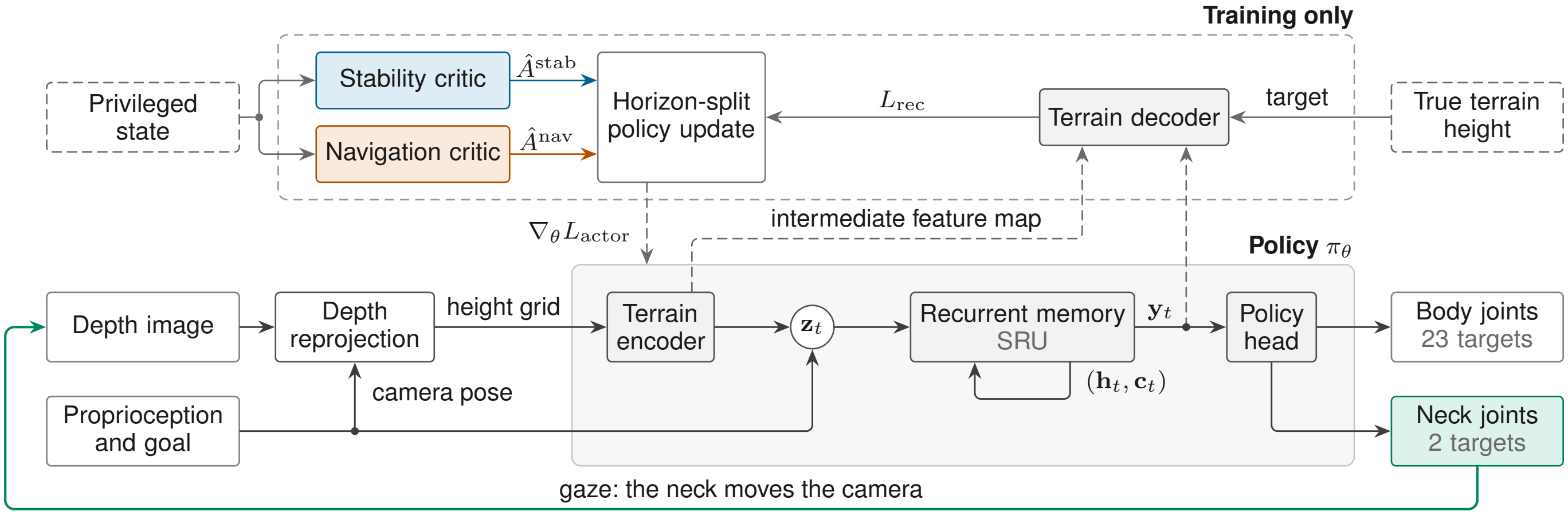

\ours{} addresses the two difficulties of \cref{sec:intro} in one policy (\cref{fig:overview}): the task spans different time scales (\cref{fig:scales}), and no label says where to look.
In the objective, each of two reward channels is evaluated by its own critic over its own horizon (\cref{sec:objective}).
For perception, the neck joints are part of the action, a hindsight prior guides the gaze, and depth reaches the policy as a compact robot-centric height grid, computed by an explicit reprojection (\cref{sec:perception}).
A recurrent network integrates the observations over time and outputs the action (\cref{sec:policy}).
The policy is trained in \emph{one stage}: a single optimization from scratch.
Privileged simulator state is used only in training: as input to the critics, as the target of an auxiliary terrain reconstruction, and in a sensing curriculum (\cref{S-sec:dr}).

\subsection{Temporal Abstraction in the Objective}
\label{sec:objective}

\subsubsection{Reward Design and Separation}
\label{sec:rewards}
The reward is the sum of a stability and a navigation channel,
\begin{equation}
  r_t = r^{\mathrm{stab}}_t + r^{\mathrm{nav}}_t .
  \label{eq:channels}
\end{equation}
The \emph{navigation channel} centers on a goal reward $r^{\mathrm{goal}}_t$ for the pose that the robot holds at the goal, not the way it gets there.
The goal reward builds on the reward of Rudin et al.~\cite{rudin2022advanced}, which is paid in the final seconds of an episode for the position reached and leaves the path to the policy; we add a second, sharper scale and a gate that also opens on arrival.
With the bounded kernel $\kappa(e;s)=1/(1+(e/s)^2)$, its position term is
\begin{equation}
  r^{\mathrm{pos}}_t = g_t\,\big[\,w_b\,\kappa(d_t;s_b)+w_s\,\kappa(d_t;s_s)\,\big],
  \label{eq:goal_reward}
\end{equation}
with a broad and a sharp scale, $s_b=\SI{2.5}{\meter}$ and $s_s=\SI{0.25}{\meter}$, and weights $w_b$ and $w_s$.
The gate $g_t\in\{0,1\}$ opens once the robot has arrived within $\varepsilon_p$ of the goal and, otherwise, only during the final seconds of the time budget, so that a robot that does not arrive is still rewarded according to its final distance.
The other terms of $r^{\mathrm{goal}}_t$ reward the final heading and standing still at the goal.
The channel has no reward for velocity toward the goal and none for the distance covered, which allows the policy to explore toward goals outside the field of view or to choose easier and safer terrain.
The price is a sparse goal reward: a route decision is rewarded only many seconds later.
Besides the goal reward, the channel carries a penalty for physical failure, which lets the estimated value of a route include its risk; the yaw term of the gaze prior (\cref{sec:active}); and two action regularizers,
\begin{equation}
  r^{\mathrm{nav}}_t = r^{\mathrm{goal}}_t + r^{\mathrm{fail}}_t + r^{\mathrm{gaze}}_t + r^{\mathrm{reg}}_t ,
  \label{eq:nav_reward}
\end{equation}
where neither $r^{\mathrm{gaze}}_t$ nor $r^{\mathrm{reg}}_t$ depends on progress toward the goal.
The \emph{stability channel} contains the dense terms whose consequences unfold within a fraction of a second: gait and contact quality, body motion, actuation limits, posture and smoothness of body and neck, and, as in the navigation channel, action regularizers and a penalty for the same failure events.
The assignment of the goal and stability terms follows their response time (\cref{S-tab:rewards}).

\begin{figure*}[t]
  \centering
  \input{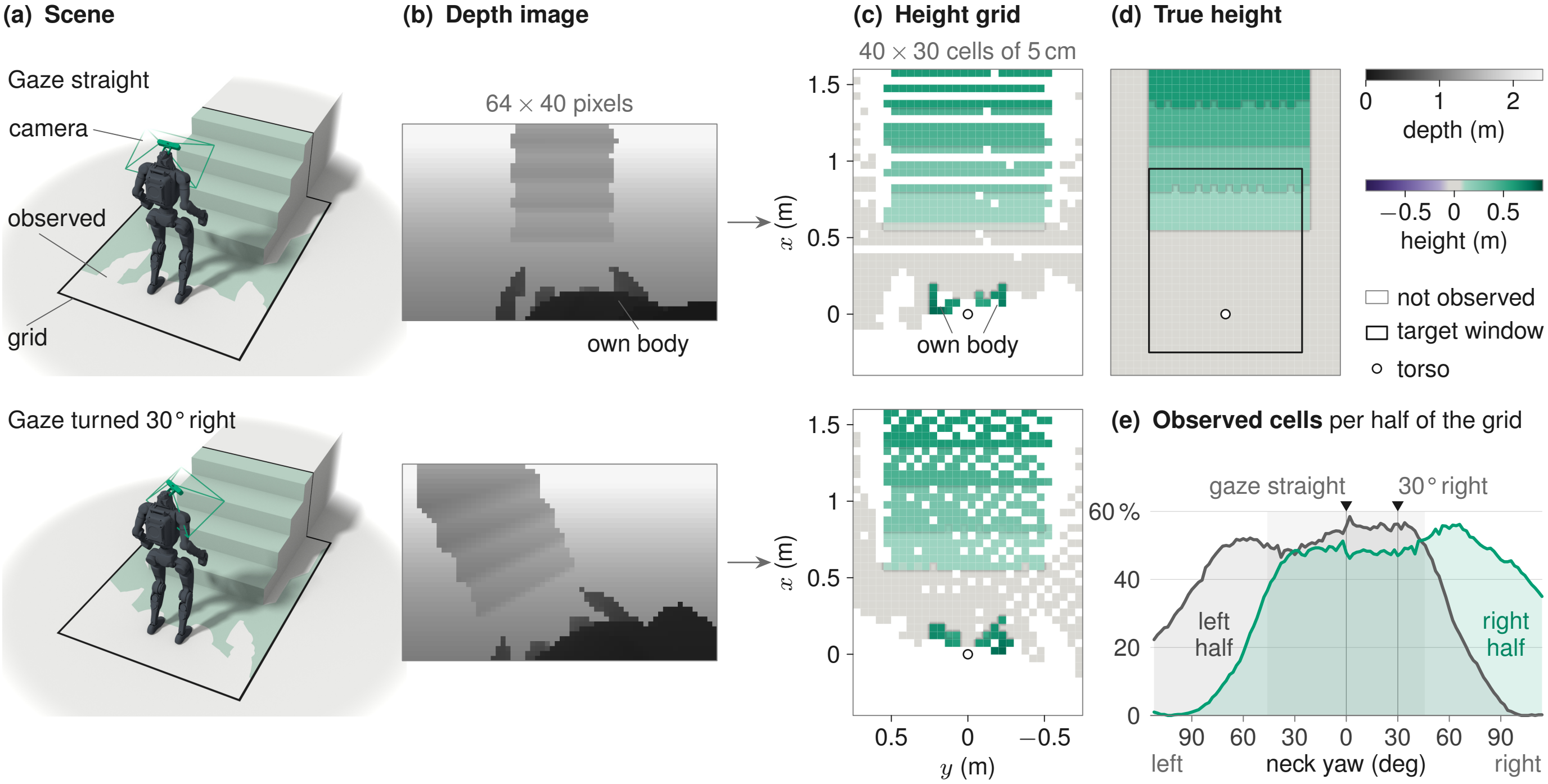}\par
  \caption{Depth reprojection for two gaze directions: the depth image~(b) is reprojected into a robot-centric height grid~(c), where the terrain keeps its coordinates and only the observed cells differ. In the grid, $x$ points forward and $y$ to the left, and heights are relative to the plane \SI{1}{\meter} below the torso. The window in~(d) is the target of the terrain decoder, and (e) plots the observed share of each grid half over the neck yaw, the band being the target range of the gaze prior.}
  \label{fig:perception}
\end{figure*}

\subsubsection{Two Critics With Separate Horizons}
Each channel $k\in\{\mathrm{stab},\mathrm{nav}\}$ has its own critic $V^{k}$, discount $\gamma_k$, and generalized-advantage parameter $\lambda_k$~\cite{schulman2016high}, and its own advantages,
\begin{equation}
\begin{aligned}
  \delta^{k}_t &= r^{k}_t+\gamma_k(1-\chi_t)\,V^{k}(s_{t+1})-V^{k}(s_t),\\
  \hat{A}^{k}_t &= \delta^{k}_t+\gamma_k\lambda_k(1-b_t)\,\hat{A}^{k}_{t+1},
\end{aligned}
  \label{eq:gae}
\end{equation}
where $\chi_t$ marks a terminal transition and $b_t$ any episode boundary, including truncations (\cref{S-sec:goal_details}).
The value target is $G^{k}_t=\hat{A}^{k}_t+V^{k}(s_t)$.
The two critics judge an action on different time scales: the \emph{stability critic} by its effect on balance and contact within a fraction of a second, and the \emph{navigation critic} by its effect on reaching the goal, many seconds later.
Accordingly, the stability critic uses $\gamma_{\mathrm{stab}}=0.95$, i.e., a return horizon $1/(1-\gamma_{\mathrm{stab}})$ of \SI{0.4}{\second} at the control period of \SI{20}{\milli\second}, and the navigation critic uses $\gamma_{\mathrm{nav}}=0.997$, i.e., a horizon of \SI{6.7}{\second} (\cref{fig:scales}).
A single critic would have to choose one of the two horizons.
At the short horizon, a goal reward that lies \SI{10}{\second} ahead is discounted by $0.95^{500}\approx10^{-11}$ and is negligible, whereas the long horizon retains a factor of $0.997^{500}\approx0.22$.
At the long horizon, however, the critic must predict the sum of several seconds of dense stability rewards.
The error of this prediction enters every advantage, where it can mask the effect of a balance correction, which shows within a fraction of a second.
Even with its own critic, the long horizon is never observed directly: a rollout spans only $H=64$ steps, or \SI{1.28}{\second}, whereas a route takes many seconds.
The outcome of a route decision therefore reaches the policy through the value that the navigation critic predicts, not through observed rewards (\cref{S-sec:eval_details}), so the inputs of this critic matter.

\subsubsection{Privileged Inputs Matched to Each Horizon}
\label{sec:critics}
Both critics are asymmetric~\cite{pinto2018asymmetric}: they receive noise-free, undelayed proprioception and goal, and each receives the privileged terrain information that its horizon requires (\cref{tab:obs}).
The stability critic observes the true terrain height on the robot-centric grid of \cref{sec:perception} and under each foot, together with the foot contact forces, i.e., the quantities relevant to stability within its horizon.
The navigation critic observes these terrain heights and, in addition, the height grid from noise-free depth, a wide height map of $\pm\SI{3.2}{\meter}$ around the robot, and the remaining fraction of the time budget, i.e., the quantities relevant to whether and how the goal can be reached.
Both critics are recurrent and have their own encoders.

\begin{table}[t]
  \centering
  \caption{Inputs of the Actor and of the Two Critics}
  \label{tab:obs}
  \footnotesize\setlength{\tabcolsep}{3pt}
  \begin{threeparttable}
  \begin{tabularx}{\columnwidth}{@{}Xccc@{}}
    \toprule
    Input (dimension) & Actor & $V^{\mathrm{stab}}$ & $V^{\mathrm{nav}}$ \\
    \midrule
    Proprioception ($84$), goal ($5$) & noisy & clean & clean \\
    Height grid from depth ($2\times40\times30$) & noisy & -- & clean \\
    True height on the grid ($40\times30$) & -- & \checkmark & \checkmark \\
    Height samples under feet ($2\times36$) & -- & \checkmark & \checkmark \\
    Foot contact forces ($2$) & -- & \checkmark & -- \\
    Wide height map ($32\times32$) & -- & -- & \checkmark \\
    Remaining time budget ($1$) & -- & -- & \checkmark \\
    \bottomrule
  \end{tabularx}
  \tablenote{Noisy: with the simulated sensor noise, bias, and delay; clean: without them.}
  \end{threeparttable}
\end{table}

\subsubsection{Horizon-Split Policy Update}
The policy is updated with an extension of PPO~\cite{schulman2017proximal} that keeps the two channels separate up to the surrogate loss.
Let $\omega_t=\pi_\theta(\mathbf{a}_t\mid\cdot)/\pi_{\theta_{\mathrm{old}}}(\mathbf{a}_t\mid\cdot)$ be the importance ratio, $\epsilon$ the clip range, and $\bar{A}^{k}_t$ the advantage of channel $k$, normalized to zero mean and unit variance per channel in every mini-batch.
Each channel defines its own clipped surrogate,
\begin{equation}
  L^{k}=\mathbb{E}_t\Big[\max\big(-\bar{A}^{k}_t\omega_t,\ -\bar{A}^{k}_t\operatorname{clip}(\omega_t,1-\epsilon,1+\epsilon)\big)\Big],
  \label{eq:surrogate}
\end{equation}
and the actor minimizes
\begin{equation}
  L_{\mathrm{actor}}=L^{\mathrm{stab}}+L^{\mathrm{nav}}+L^{\mathrm{ent}}+w_{\mathrm{rec}}L_{\mathrm{rec}}+w_{\mathrm{sym}}L_{\mathrm{sym}},
  \label{eq:actor_loss}
\end{equation}
with an entropy bonus $L^{\mathrm{ent}}$, the terrain reconstruction loss $L_{\mathrm{rec}}$, and the symmetry loss $L_{\mathrm{sym}}$ (\cref{sec:policy}).
The separate normalization places the two channels on a common scale, so that the rare, large navigation reward neither disappears among the dense stability terms nor dominates them.
Because the channels are discounted differently, \cref{eq:actor_loss} is not the surrogate of one discounted return: the update has two objectives with equal weight.
Each critic is trained by clipped value regression on its target $G^{k}_t$ (\cref{S-tab:hyper}).

\subsection{Active Perception With a Hindsight Gaze Prior}
\label{sec:perception}

\subsubsection{Hindsight Gaze Prior}
\label{sec:active}
The two neck joints are part of the action, so that the policy chooses what it sees next and can look into a turn before the body rotates.
A camera that moves at random, however, shows little of the terrain that the policy needs to learn to walk, so we guide the gaze with a soft prior of three reward terms (\cref{S-sec:gaze_details}) rather than leave it to emerge from the task~\cite{gokbakan2026leap}.
A \emph{pitch} term holds the camera at \SI{60}{\degree} below the horizon, relative to gravity, so that the neck compensates for the pitch of the torso, and a \emph{smoothness} term penalizes fast camera motion.
For the \emph{yaw} term, no target is available in advance: the policy outputs joint targets, with no path or velocity command that says where the robot will walk.
A moment later, however, the robot's own motion has answered this question, so the yaw term scores the gaze in hindsight.
At step $t$, it computes the bearing of the robot's present position as seen from the torso pose of $\tau=\SI{1.2}{\second}$ earlier,
\begin{equation}
  \beta_t=\operatorname{wrap}_{[-\pi,\pi)}\!\big(\operatorname{atan2}(y_t-y_{t-\tau},\,x_t-x_{t-\tau})-\psi_{t-\tau}\big),
  \label{eq:hindsight}
\end{equation}
limits it to $\pm\SI{0.8}{\radian}$, and penalizes the deviation of the neck yaw at $t-\tau$ from this bearing.
The term is thus self-supervised: it needs neither gaze labels nor a planned path, and it favors a head that turns toward the coming path before the body does, as in human walking~\cite{grasso1998eye}.
Humans look about \SI{1.5}{\second} ahead~\cite{matthis2018gaze}, a time comparable to $\tau$.
The reward of the yaw term arrives $\tau$ after the gaze, beyond the stability horizon of \SI{0.4}{\second}, so the term belongs to the navigation channel ($r^{\mathrm{gaze}}_t$ in~\cref{eq:nav_reward}), whose critic observes the neck angles and, as for a route decision, credits the gaze before the reward arrives.

\subsubsection{Depth Representation}
Depth enters the policy as a robot-centric height grid, which an explicit reprojection computes from every depth frame (\cref{fig:perception}).
Each valid pixel of the depth image $\mathbf{D}_t$ (range \SIrange{0.3}{5}{\meter}) is back-projected with the camera intrinsics and the camera pose, which follows from the neck kinematics and the estimated attitude, into a gravity-aligned frame centered at the torso.
The points are rasterized into a $40\times30$ grid of \SI{5}{\centi\meter} cells that covers \SIrange{-0.4}{1.6}{\meter} forward and $\pm\SI{0.75}{\meter}$ sideways, and the observation $\mathbf{M}_t\in\mathbb{R}^{2\times40\times30}$ holds, per cell, the highest observed surface, relative to a plane \SI{1}{\meter} below the torso, and a binary mask of the observed cells.
The reprojection has no learned parameters and uses a single frame.
Its purpose is to align the spatial information of successive frames under the motion of the head: a head turn changes which cells are observed, but each cell keeps its place relative to the torso (\cref{fig:perception}(c); \cref{S-sec:projection_analysis}).
The policy can thus learn where to look without also learning where each pixel lies relative to the torso (\cref{sec:exp_active}).
Its recurrent memory then fuses successive frames by the motion of the torso alone.
The price is a local grid: it omits what the image shows farther away, and on the robot it depends on calibration, attitude estimation, and time synchronization, whose errors are modeled in training (\cref{S-sec:dr}).

\subsection{Policy Network and Auxiliary Supervision}
\label{sec:policy}

\subsubsection{Network}
The network receives the proprioception $\mathbf{x}^{\mathrm{prop}}_t$ and the goal $\mathbf{x}^{\mathrm{goal}}_t$ of \cref{sec:problem}, and the depth as the grid $\mathbf{M}_t$ of \cref{sec:perception}; \cref{S-sec:details} specifies its encoder, recurrent unit, action map, and losses.
A small convolutional encoder reduces the grid $\mathbf{M}_t$ to a terrain embedding $\mathbf{e}_t$.
The encoded observation $\mathbf{z}_t=[\mathbf{x}^{\mathrm{prop}}_t;\mathbf{x}^{\mathrm{goal}}_t;\mathbf{e}_t]$ is integrated by one spatially-enhanced recurrent unit (SRU)~\cite{yang2025spatially} of width $512$,
\begin{equation}
  (\mathbf{y}_t,\mathbf{h}_t,\mathbf{c}_t)=\mathrm{SRU}\big(\mathbf{z}_t;\ \mathbf{h}_{t-1},\mathbf{c}_{t-1}\big),
  \label{eq:memory}
\end{equation}
where $(\mathbf{h}_t,\mathbf{c}_t)$ is the recurrent state and the output $\mathbf{y}_t$ provides the policy features.
No observation history is stacked, so this unit alone fuses the grids of successive frames, each taken from a different pose of body and head.
The SRU is designed for this purpose: it extends the long short-term memory (LSTM) cell to integrate observations from changing viewpoints.
Updated at every control step, the unit serves two purposes on different time scales: immediate state estimation and the recall of terrain and route over many seconds.
A multilayer perceptron maps $\mathbf{y}_t$ to the mean of a Gaussian action distribution with a learned, state-independent standard deviation.
The action sets the position targets of the joints, which PD controllers track at \SI{200}{\hertz}.

\subsubsection{Auxiliary Losses}
Much of the terrain that the next steps depend on is missing from the current frame, e.g., the ground under and behind the robot.
The memory must retain what was seen earlier, which the reward supervises only indirectly.
A terrain decoder, used only during training, therefore predicts the true terrain height on the part of the grid, under and ahead of the robot, that matters most for foothold placement (\cref{fig:perception}(d)); its error is the reconstruction loss $L_{\mathrm{rec}}$.
The target includes cells that are currently unobserved, so the loss gives dense, privileged supervision to the encoder and the memory without a teacher policy.
A second loss, $L_{\mathrm{sym}}$, acts as a regularizing prior against left--right asymmetries of gait and gaze: a mirrored copy of the observation history is processed alongside the original, and its action mean is regressed toward the mirrored action mean of the original~\cite{yu2018learning,mittal2024symmetry}.

\subsection{Training Environment}
\label{sec:environment}

\begin{figure*}[t]
  \centering
  \input{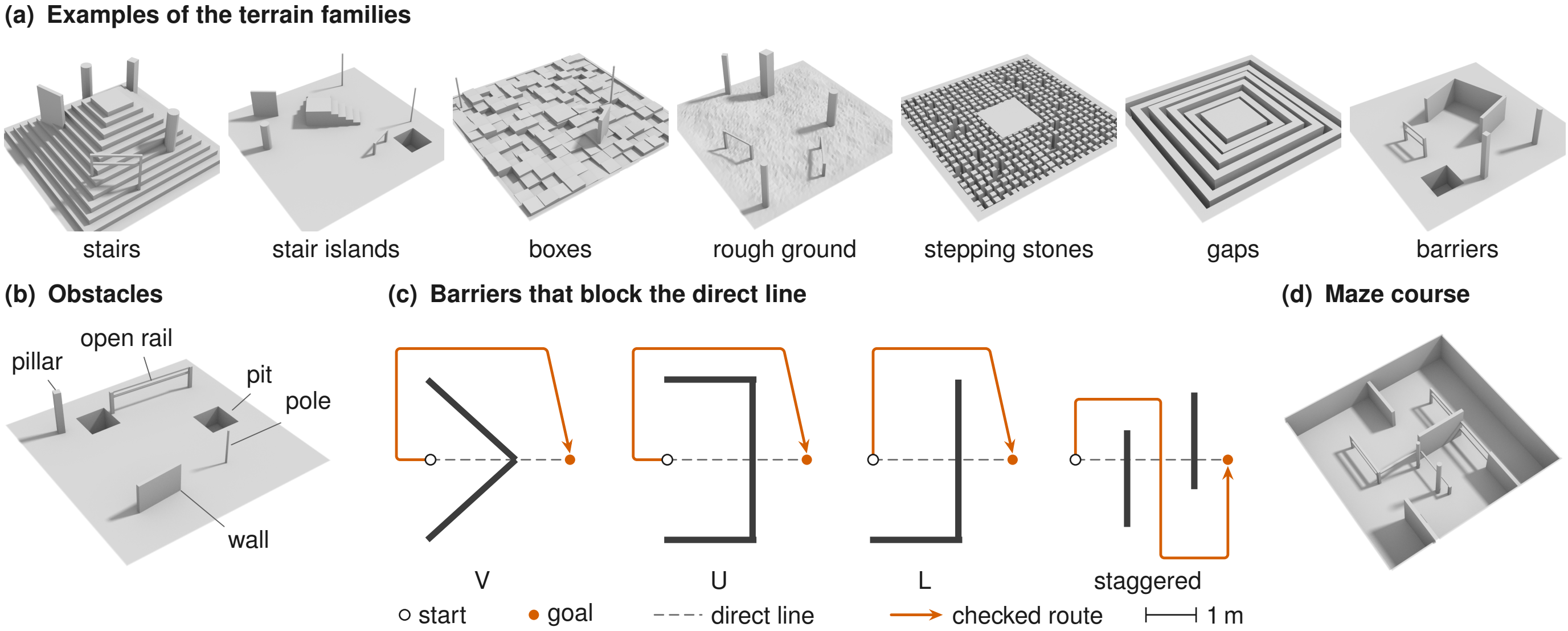}\par
  \caption{Terrain of the training ground in simulation. The checked route in~(c) is the collision-free route that sets the time budget; it is never shown to the policy.}
  \label{fig:terrain}
\end{figure*}

The policy is trained for a Unitree G1 in Isaac Lab~\cite{mittal2025isaaclab} on the PhysX engine.
For direct transfer to the robot, the simulation models its actuators, its depth camera, and the errors of the camera pose; randomizes dynamics, delays, and disturbances; and eases training with curricula on terrain, sensing, and gravity (\cref{S-sec:terrain_details,S-sec:dr}).

\subsubsection{Goals and Episodes}
\label{sec:goals}
In training, a walking goal is issued at a distance drawn uniformly between \SI{0.5}{\meter} and $d_{\max}=\SI{10}{\meter}$.
Its time budget $T_g$ grows with this distance.
An episode ends once the pose has been captured and a short hold has passed, when the budget expires, or when a \emph{physical failure} occurs, such as a fall or a collision of the torso or an arm with an obstacle.
Episodes that ask only for a turn in place or for holding the pose are mixed in (\cref{S-sec:goal_details}).

\subsubsection{Terrain}
\label{sec:terrain}
The training ground is a grid of $10\times74$ tiles of $8\times\SI{8}{\meter}$, in which the row sets the difficulty and the column the terrain family (\cref{S-sec:terrain_details}).
The families comprise stairs, stair islands, boxes, discrete steps, rough ground, stepping stones, gaps, and flat ground (\cref{fig:terrain}(a)), with pillars, poles, walls, open rails, and pits superimposed as obstacles that cannot be stepped over (\cref{fig:terrain}(b)).
Two families make the route itself part of the task.
On barrier tiles, walls block the direct line, so that the robot must first walk away from the goal and explore to find a way around the barrier (\cref{fig:terrain}(c)).
On maze tiles (\cref{fig:terrain}(d)), routes are up to \SI{16}{\meter} long, and the longest lead away from the goal at least twice.
For both, a collision-free route is computed at generation and sets the time budget in place of the straight line, but it is never shown to the policy.

\section{Experiments}
\label{sec:experiments}

\subsection{Setup}
\label{sec:exp_setup}

The experiments examine, in simulation, the objective (\cref{sec:exp_objective}), the perception (\cref{sec:exp_active}), and alternatives to the design of the policy (\cref{sec:exp_alternatives}), and then the transfer of the policy to the robot (\cref{sec:exp_real}).
Unless a comparison states otherwise, the configurations share the actor network, the task distribution, the randomization, and the sample budget.
Every policy is evaluated with the sensor noise and the randomization of training, on five held-out seeds (\cref{sec:environment}; \cref{S-sec:eval_details}).
The \emph{terrain suite} is the overall test: it contains all terrain families of the training ground, barriers and mazes included, at four of the ten difficulty levels, with \res{M3}{terrain}{n} walking goals.
The \emph{maze suite} isolates what the long navigation horizon is meant to provide, route finding with detours: it contains $800$ goals in $50$ mazes of all ten difficulty levels, on routes that are on average $2.4$ times as long as the straight line, and is used for the comparison of objectives.
We report the \emph{success rate}, i.e., the share of walking goals with pose capture~\cref{eq:pose_capture} within the time budget, and the rate of \emph{physical failures} (\cref{sec:goals}) before a pose capture; the remaining walking goals run out of time.
All policies run the same episodes, so each is compared with \ours{} by the paired difference on the same walking goals, with a \SI{95}{\percent} bootstrap confidence interval (\cref{S-tab:paired,S-tab:paired_terrain}).

\subsection{Horizon-Split Objective}
\label{sec:exp_objective}

\begin{table}[t]
  \centering
  \caption{Comparison of Objectives and Navigation Rewards}
  \label{tab:objective}
  \footnotesize\setlength{\tabcolsep}{2.1pt}\resrows{G1,G2,M1,M2,M3}
  \begin{threeparttable}
  \begin{tabularx}{\columnwidth}{@{}Xccccc@{}}
    \toprule
    & & \multicolumn{2}{c}{Terrain suite} & \multicolumn{2}{c}{Maze suite} \\
    \cmidrule(lr){3-4}\cmidrule(l){5-6}
    Configuration & $(\gamma,\lambda)$ & Succ.\ $\uparrow$ & Fail.\ $\downarrow$ & Succ.\ $\uparrow$ & Fail.\ $\downarrow$ \\
    \midrule
    \multicolumn{6}{@{}l}{\emph{Dense-reward baselines, single-critic PPO}} \\
    Directional guidance~\cite{ben2026gallant} & $(0.99,0.95)$ & \res{G1}{terrain}{succ} & \res{G1}{terrain}{fail} & \res{G1}{mazes}{succ} & \res{G1}{mazes}{fail} \\
    Dense pose reward~\cite{dugar2025nomore} & $(0.99,0.95)$ & \res{G2}{terrain}{succ}\rlap{\tablemark{a}} & \res{G2}{terrain}{fail} & \res{G2}{mazes}{succ}\rlap{\tablemark{a}} & \res{G2}{mazes}{fail} \\
    \midrule
    \multicolumn{6}{@{}l}{\emph{Our reward, shared horizon}} \\
    Single-critic PPO & $(0.99,0.95)$ & \res{M1}{terrain}{succ} & \res{M1}{terrain}{fail} & \res{M1}{mazes}{succ} & \res{M1}{mazes}{fail} \\
    Separated reward, two critics & $(0.99,0.95)$ & \res{M2}{terrain}{succ} & \res{M2}{terrain}{fail} & \res{M2}{mazes}{succ} & \res{M2}{mazes}{fail} \\
    \midrule
    \ours{}: separate horizons & split\tablemark{b} & \res{M3}{terrain}{succ} & \res{M3}{terrain}{fail} & \res{M3}{mazes}{succ} & \res{M3}{mazes}{fail} \\
    \bottomrule
  \end{tabularx}
  \tablenote{Success and physical-failure rates in percent, best in bold. \tablemark{a}With a heading tolerance of \SI{0.5}{\radian}, matched to this reward; at \SI{0.1}{\radian}, as in the other rows, \res{G2}{terrain}{posesucc}\,\% and \res{G2}{mazes}{posesucc}\,\%. \tablemark{b}Stability $(0.95,0.95)$, navigation $(0.997,0.97)$.}
  \end{threeparttable}
\end{table}

\Cref{tab:objective} examines the two elements of the objective in turn: the separate horizons and the sparse navigation reward.
To test the horizons, three configurations use our reward: \emph{single-critic PPO} sums the two channels for one critic at the common setting $(\gamma,\lambda)=(0.99,0.95)$~\cite{schulman2017proximal,rudin2022learning}, the \emph{separated reward} gives each channel its own critic at this shared horizon, and \ours{} also gives each critic its own horizon (\cref{S-sec:eval_details}).
To test the reward, two baselines train the dense navigation reward of a prior system as that system does, in one summed reward with single-critic PPO at the common setting.
\emph{Directional guidance} adds the term of Gallant~\cite{ben2026gallant}, which rewards velocity toward the goal and repels the robot from nearby obstacles, and the \emph{dense pose reward} replaces our pose terms with that of Dugar et al.~\cite{dugar2025nomore}, which rewards position and heading continuously during the approach.

As shown in \cref{tab:objective}, the horizons, not the number of critics, decide whether distant goals can be learned from the sparse reward.
At the shared horizon, neither configuration with our reward learns to reach distant goals: single-critic PPO succeeds on \res{M1}{terrain}{succ}\,\% of the walking goals of the terrain suite and the separated reward on \res{M2}{terrain}{succ}\,\%, and neither reaches a goal beyond \SI{6}{\meter} (\cref{S-fig:distance}).
They fail in different ways: with one critic, all unsuccessful walking goals end in a physical failure, whereas with two critics the robot stays on its feet on most of them and runs out of time.
With separate horizons, the same reward, actor network, and sample budget yield \res{M3}{terrain}{succ}\,\% on the terrain suite, including \res{M3}{terrain}{d610}\,\% of its goals beyond \SI{6}{\meter}, and \res{M3}{mazes}{succ}\,\% in the mazes.
The horizon explains the gap (\cref{sec:objective}): at $\gamma=0.99$, a reward \SI{10}{\second} ahead retains a factor of only $0.99^{500}\approx0.007$.
Each channel needs its own horizon (\cref{S-tab:horizons}; \cref{S-fig:horizon}): when only the navigation horizon is shortened to $\gamma=0.99$, success is \res{N99}{terrain}{succ}\,\%; with both critics at the stability horizon, only nearby goals are reached; and with both at the navigation horizon, walking is not learned.
A dense navigation reward can replace the long horizon only where the route is direct.
Outside the barrier and maze tiles of the terrain suite, directional guidance is level with \ours{}, at \res{G1}{terrain}{direct}\,\% against \res{M3}{terrain}{direct}\,\%.
On barrier and maze tiles, where a reward for velocity toward the goal discourages the first steps of every detour, it reaches \res{G1}{terrain}{detour}\,\% against \res{M3}{terrain}{detour}\,\% (pooled from \cref{S-fig:breakdown}(b)), and \res{G1}{mazes}{succ}\,\% on the maze suite.
The dense pose reward, which the original work trains on targets within about \SI{2}{\meter}~\cite{dugar2025nomore}, falls below \SI{5}{\percent} of its maximum beyond \SI{4}{\meter}.
Its policy reaches \res{G2}{terrain}{succ}\,\% and \res{G2}{mazes}{succ}\,\% of the goals of the two suites and none beyond \SI{6}{\meter} (\cref{S-fig:distance}), even with the heading tolerance relaxed to \SI{0.5}{\radian} (\cref{S-sec:eval_details}).

\subsection{Active Perception}
\label{sec:exp_active}

With the prior, the policy learns to look where it is about to walk, as a walking human does: where its path bends by more than \SI{30}{\degree} to one side, the head points to that side \res{M3}{gaze}{strong}\,\% of the time, against \res{M3N}{gaze}{strong}\,\% without the prior and a chance level of \SI{50}{\percent} (\cref{S-tab:gaze}; \cref{S-fig:gaze}).
Such a head turn shifts the observed part of the height grid to that side (\cref{fig:perception}).
\Cref{tab:active} compares the goals reached with three gaze settings on two depth inputs, each policy trained from scratch: the gaze is \emph{fixed} at the default neck pose or learned, \emph{without} or \emph{with} the gaze prior, and depth enters as the \emph{full image} or \emph{reprojected} into the height grid.
Without the prior, no reward specifies where to look (\cref{S-sec:eval_details}), and the learned gaze reaches fewer goals than the fixed gaze on both depth inputs.
On the reprojected grid, the prior closes this gap: it raises the success rate from \res{M3N}{terrain}{succ}\,\% to \res{M3}{terrain}{succ}\,\%, against \res{P3}{terrain}{succ}\,\% for the fixed gaze.
On the full depth image, the prior leaves the success rate unchanged, at \res{P2}{terrain}{succ}\,\% with it and \res{P2N}{terrain}{succ}\,\% without, against \res{P1}{terrain}{succ}\,\% for the fixed gaze.
We attribute this to a harder learning problem: every head motion shifts the terrain across the pixels, and the policy must learn from the neck angles how to align successive frames.
The reprojection computes this alignment explicitly.
The two thus complement each other: the prior guides where to look, and the reprojection keeps what is seen in place.
The grid is local and sees less far than the image, yet with a fixed gaze it reaches a similar success rate, and training on it peaks at \res{grid}{train}{mem}\,GB of GPU memory, against \res{image}{train}{mem}\,GB on the full image (\cref{S-sec:eval_details}).
We therefore kept the grid at this size: the longer range of the image brings no overall gain in our scenarios, and a larger grid would raise the training memory.

\begin{table}[t]
  \centering
  \caption{Gaze Control, Depth Representation, and Training Memory}
  \label{tab:active}
  \footnotesize\setlength{\tabcolsep}{4pt}\resrows{P1,P2N,P2,P3,M3N,M3}
  \newcommand{\dashedmidrule}{\noalign{\vskip 2pt\hbox to\columnwidth{\color{black!50}\leaders\hbox{\vrule height 0.3pt width 2.4pt\hskip 1.8pt}\hfill}\vskip 2pt}}
  \begin{threeparttable}
  \begin{tabularx}{\columnwidth}{@{}lXccc@{}}
    \toprule
    Depth input & Gaze & Success $\uparrow$ & Failure $\downarrow$ & Memory $\downarrow$ \\
    \midrule
    \multirow{3}{*}{Full image} & Fixed & \res{P1}{terrain}{succ} & \res{P1}{terrain}{fail} & \multirow{3}{*}{\resrows{grid,image}\res{image}{train}{mem}} \\
    & Learned, w/o prior & \res{P2N}{terrain}{succ} & \res{P2N}{terrain}{fail} & \\
    & Learned, w/ prior & \res{P2}{terrain}{succ} & \res{P2}{terrain}{fail} & \\
    \dashedmidrule
    \multirow{3}{*}{Reprojected} & Fixed & \res{P3}{terrain}{succ} & \res{P3}{terrain}{fail} & \multirow{3}{*}{\resrows{grid,image}\res{grid}{train}{mem}} \\
    & Learned, w/o prior & \res{M3N}{terrain}{succ} & \res{M3N}{terrain}{fail} & \\
    & Learned, w/ prior (\ours{}) & \res{M3}{terrain}{succ} & \res{M3}{terrain}{fail} & \\
    \bottomrule
  \end{tabularx}
  \tablenote{Success and physical-failure rates on the terrain suite, in percent, and peak GPU memory of training in GB, averaged over the three policies on the same depth input; best in bold.}
  \end{threeparttable}
\end{table}

\begin{table}[t]
  \centering
  \caption{Design Alternatives}
  \label{tab:alternatives}
  \footnotesize
  \begin{threeparttable}
  \begin{tabularx}{\columnwidth}{@{}Xcc@{}}
    \toprule
    Variant & Success $\uparrow$ & Failure $\downarrow$ \\
    \midrule
    \ours{} (reference) & \resd{M3}{terrain}{succ} & \resd{M3}{terrain}{fail} \\
    \midrule
    $-$ terrain reconstruction & \resdd{R0}{terrain}{succ} & \resdd{R0}{terrain}{fail} \\
    $-$ SRU (LSTM in its place) & \resdd{LSTM}{terrain}{succ} & \resdd{LSTM}{terrain}{fail} \\
    + two-clock memory & \resdd{TwoClock}{terrain}{succ} & \resdd{TwoClock}{terrain}{fail} \\
    + stability-priority projection & \resdd{M4}{terrain}{succ} & \resdd{M4}{terrain}{fail} \\
    \bottomrule
  \end{tabularx}
  \tablenote{Each row removes ($-$) or adds ($+$) one element of the reference system. Reference: success and physical-failure rates on the terrain suite, in percent; other rows: difference from the reference on the same walking goals, in percentage points.}
  \end{threeparttable}
\end{table}

\begin{figure*}[t]
  \centering
  \input{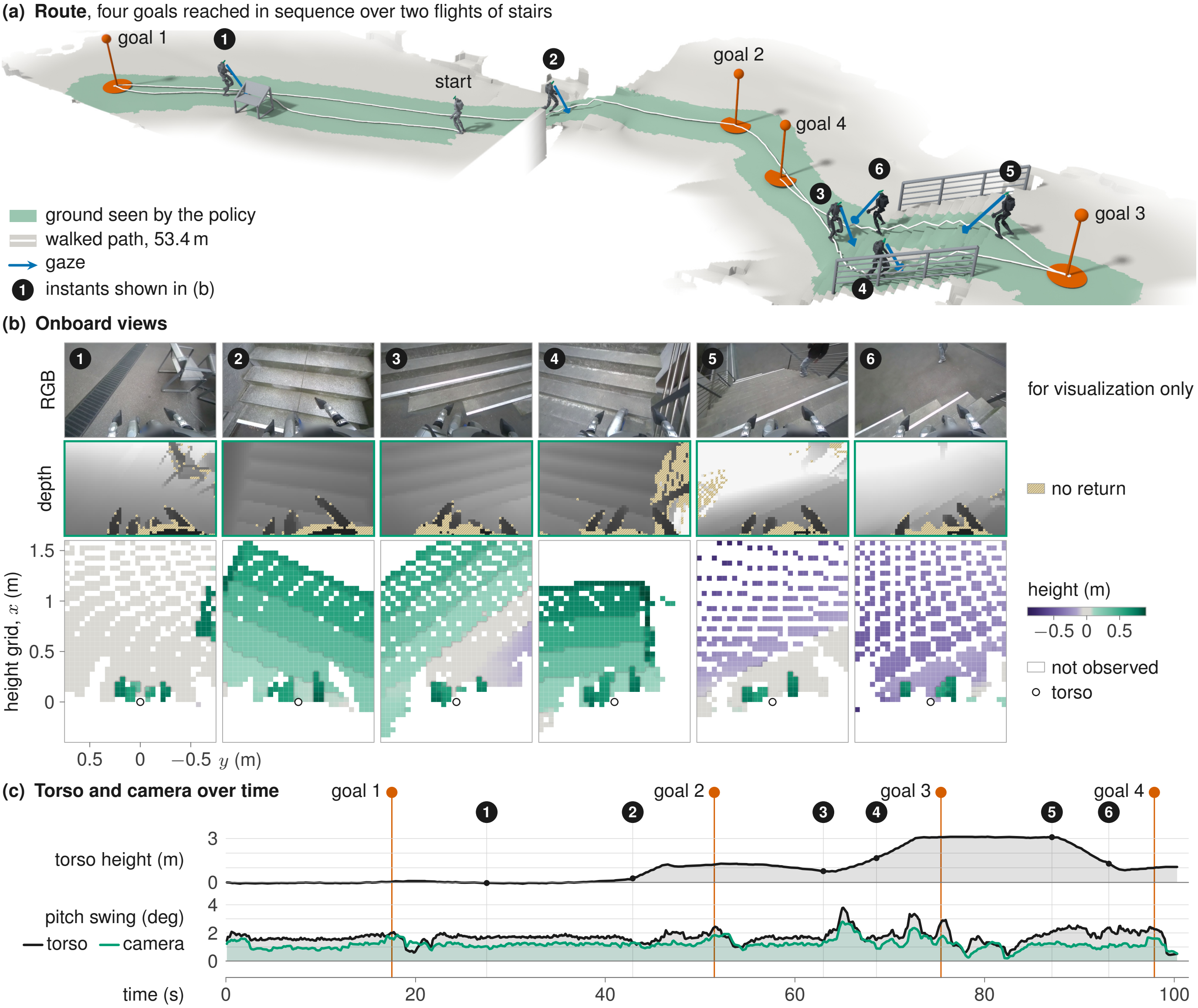}\par
  \caption{Goal reaching over stairs on the robot: four consecutive goals in an offline visualization of the recorded run on a lidar map, with the onboard views at the six numbered instants. In~(b), the depth image is the policy's terrain input and the height grid below it, forward up, is the reprojection that the network receives; heights are relative to the plane \SI{1}{\meter} below the torso. In~(c), the pitch swing is the standard deviation of the pitch in a window of \SI{2}{\second}, and the time spent standing between goals is omitted.}
  \label{fig:real}
\end{figure*}

\begin{figure*}[tp]
  \centering
  \input{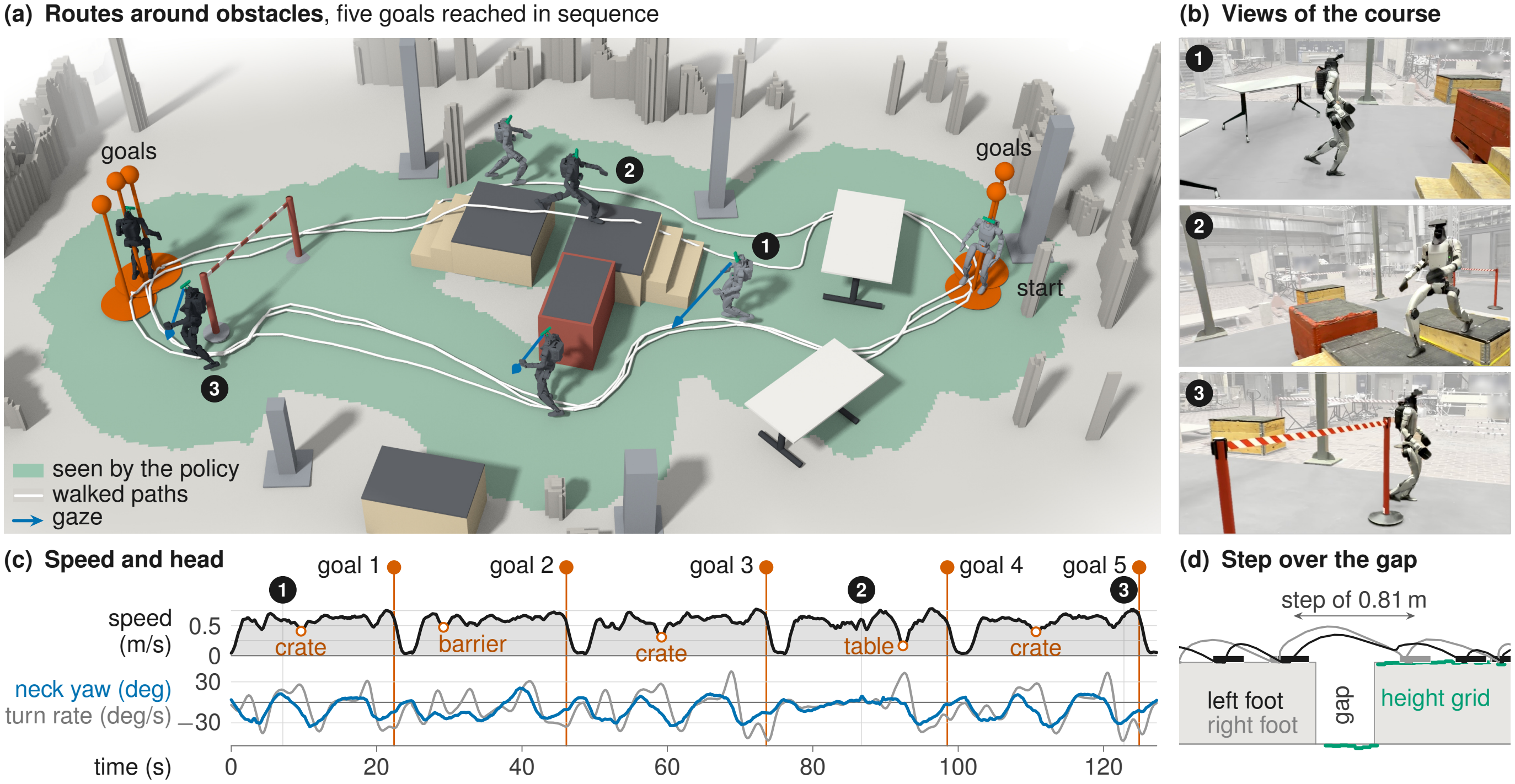}\par
  \caption{Goal reaching on an obstacle course: five consecutive goals in an offline visualization of the recorded run, whose obstacles are modeled on the robot's lidar returns and depth images, with views of the robot at the numbered places. In~(c), the numbers mark when the robot passes these places, neck yaw and turn rate are positive to the left, the time spent standing between goals is omitted, and a ring, labeled with the obstacle next to it, marks the slowest point of each goal, its first and last \SI{3}{\second} excluded. Panel~(d) shows the soles of the feet in a step over the gap, drawn from the leg encoders.}
  \label{fig:course}
\end{figure*}

\begin{figure*}[tp]
  \centering
  \input{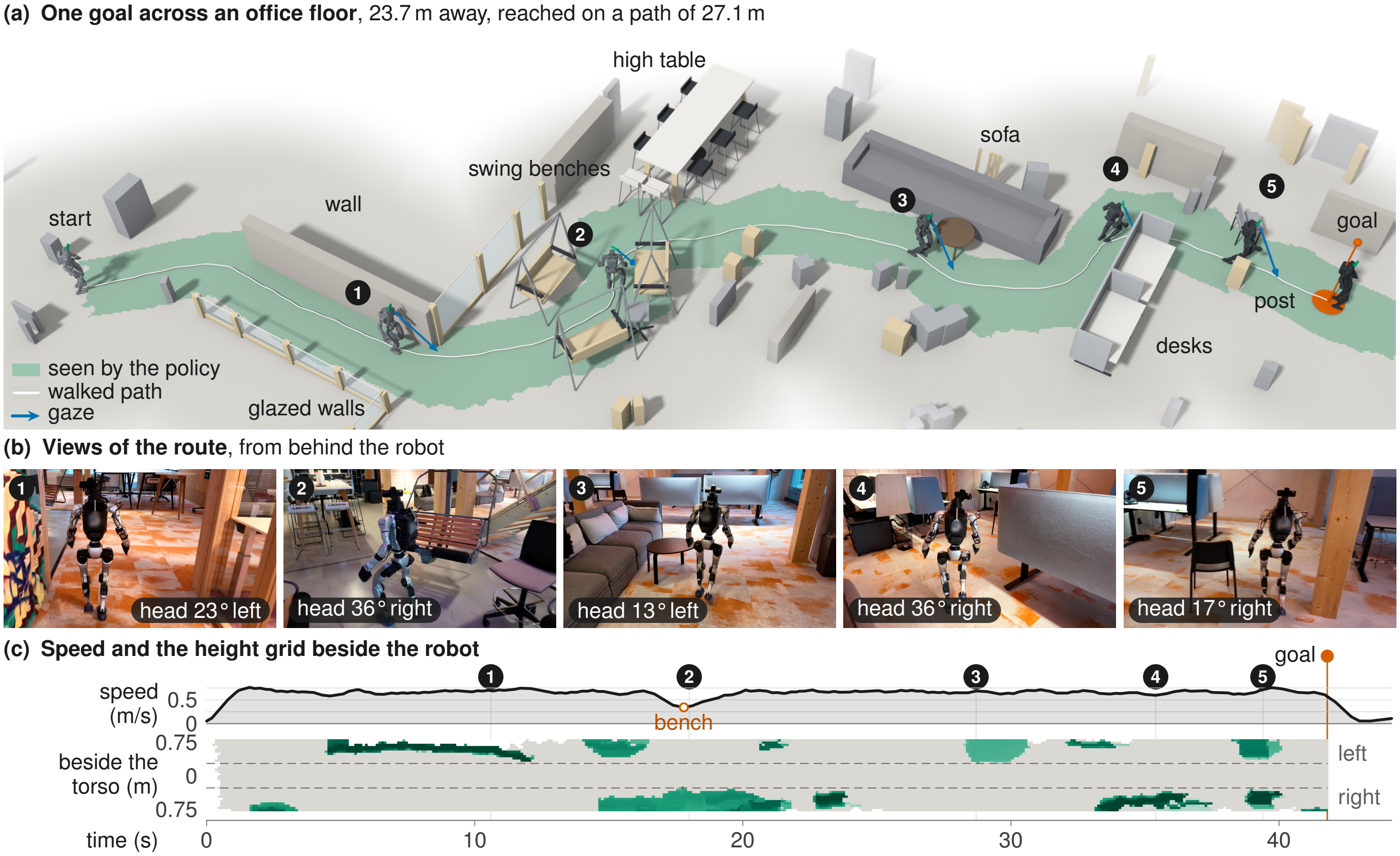}\par
  \caption{Goal reaching across an office floor: one goal in an offline visualization of the recorded run, whose furniture is modeled after images and placed where the robot's depth camera and lidar show it, with views of the robot at the numbered instants. The strip in~(c) shows how high the policy's height grid reaches beside the body over time, at each distance left and right of its mid-plane (gray: floor; green: higher; white: not observed). The dashed lines mark where the hands are carried in free walking, and the ring marks the slowest point, the first and last \SI{3}{\second} excluded.}
  \label{fig:office}
\end{figure*}

\begin{figure}[t]
  \centering
  \input{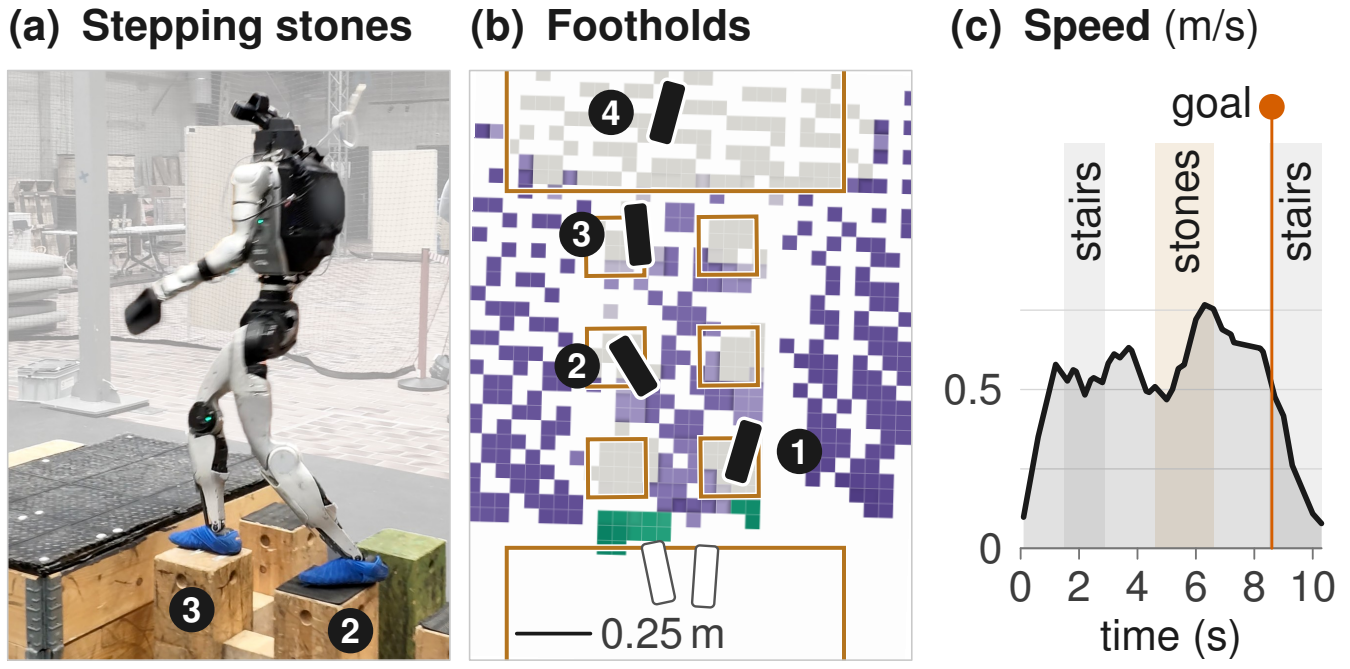}\par
  \caption{The robot crosses stepping stones between two platforms reached by stairs. Panel~(b) shows its next four footholds, three on stones (2 and~3 marked in~(a)), on the policy's height grid from just before the first step, forward up (gray: level of the platforms and the stone tops; purple: lower; green: the robot's own legs; white: not observed). The stones and platforms are outlined from the depth camera and lidar, and the feet are drawn from the leg encoders, the current stance in white. Panel~(c) shows the speed of the torso.}
  \label{fig:stones}
\end{figure}

\begin{figure}[t]
  \centering
  \input{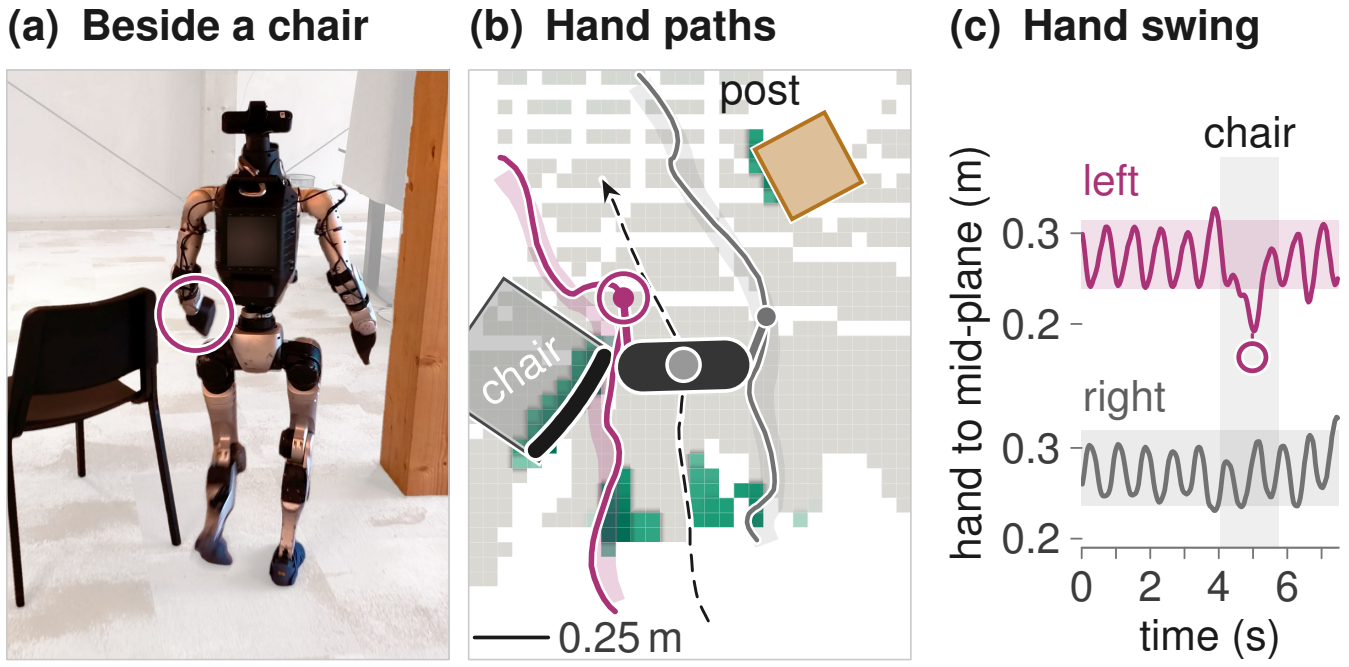}\par
  \caption{The arm gives way to an obstacle: between a chair and a post, the robot draws in its left hand. The ring marks this hand at the instant of~(a). Panel~(b) shows this instant from above, forward up: the robot with the paths of its torso (dashed) and hands, and the chair and the post as measured by the depth camera, on the policy's height grid from \SI{0.9}{\second} earlier (gray: floor; green: higher, at the bottom the robot's own body; white: not observed). The bands in~(b) and~(c) show where each hand is carried in free walking.}
  \label{fig:arm}
\end{figure}

\subsection{Design Alternatives}
\label{sec:exp_alternatives}

\Cref{tab:alternatives} examines the design of the policy from both sides: it removes two elements of the reference system and adds two mechanisms to it, one at a time.
The removals show that both elements contribute (\cref{sec:policy}; \cref{S-tab:paired_terrain}).
Without the terrain reconstruction, the policy reaches fewer goals and walks less safely: success changes by \res{R0}{terrain}{dsucc} and physical failures by \res{R0}{terrain}{dfail} percentage points.
This matches the purpose of the reconstruction, which supervises the memory of the terrain under the next footsteps (\cref{S-fig:reconstruction}).
With a standard LSTM cell~\cite{hochreiter1997long} of the same width in place of the SRU, success changes by \res{LSTM}{terrain}{dsucc} percentage points, which supports the choice of the SRU (\cref{sec:policy}; \cref{S-sec:eval_details}).

The additions carry the time-scale argument further.
The \emph{two-clock memory} adds a second recurrent unit, written only at every tenth control step and meant for the recall of terrain and route (\cref{S-sec:memory}).
The \emph{stability-priority projection}, adapted from Peri et al.~\cite{peri2025nonconflicting}, gives stability priority over navigation, and both priority over the auxiliary losses: from each gradient, it removes the component that conflicts with a gradient of higher priority (\cref{S-sec:projection}).
Both raise the success rate, by \res{TwoClock}{terrain}{dsucc} percentage points with the two-clock memory and by \res{M4}{terrain}{dsucc} with the projection, although the intervals of both paired differences include zero (\cref{S-tab:paired_terrain}).
Neither gain is clear enough to justify the added complexity, so \ours{} does not include them.

\subsection{Hardware Experiments}
\label{sec:exp_real}

The robot is a Unitree G1 with the actuated neck of \cref{sec:problem} and a ZED~X stereo camera; the policy and the reprojection of \cref{sec:perception} run at \SI{50}{\hertz} on an onboard Jetson Thor computer, and an onboard state estimator~\cite{nubert2026holistic}, which uses a lidar, supplies the velocity and the pose of the torso.
We tested the policy at three sites (\cref{S-tab:robot_goals}): an outdoor campus area with stairs, walls, and obstacles (\cref{fig:teaser}(b) and \cref{fig:real}), an indoor obstacle course that we built (\cref{fig:course}), and an office floor with furniture of different kinds (\cref{fig:office}).
The only command to the policy is the operator's goal pose.
The route, the speed, the gaze, the footholds, and the motion of the arms are its own choices.
The policy finds its own route to goals far beyond its training range.
No training goal is farther than $d_{\max}=\SI{10}{\meter}$, yet the robot reached goals about twice as far, over stairs (\cref{fig:real}(a)) and across the office floor, where it walked \SI{27.1}{\meter} around a wall and furniture to a goal \SI{23.7}{\meter} away (\cref{fig:office}(a); \cref{S-sec:real_details}).
We attribute this to two choices in the formulation of the task.
First, the goal enters as a direction and a logarithmically compressed distance (\cref{sec:problem}), so a goal at twice the training range exceeds the largest distance input of training by only about a quarter (\cref{S-sec:details}).
Second, the policy never observes the time budget on which its reward depends, and at the expiry of the budget, the value is bootstrapped as if the episode continued~\cite{pardo2018time} (\cref{S-sec:goal_details}).
What it learns is therefore to keep approaching the goal, not to arrive within a given time.
Between the two ends of the obstacle course, the robot took three routes: around the obstacles on either side and over the platform (\cref{fig:course}(a)).
It also sets its own speed: the slowest point of each of the five goals there lay next to an obstacle (\cref{fig:course}(c)), and across the office floor the robot slowed down once, in a sharp turn beside a bench (\cref{fig:office}(c)).
\looseness=-1

The gaze shows both features of human walking described in \cref{sec:intro}: the head is steadied in pitch, and it turns before the body.
On the stairs, the camera swings less in pitch than the torso does (\cref{fig:real}(c); \cref{S-sec:real_details}), as the gravity-referenced pitch prior intends.
On the obstacle course, the neck yaw led the turn of the torso (\cref{fig:course}(c)).

The policy also chooses its footholds, with depth as its only terrain input (\cref{fig:real}(b)).
At a gap between two crates of the obstacle course, which is visible in the policy's height grid, the robot crossed in one step about twice as long as any of its other steps on the platform (\cref{fig:course}(b) and~(d)).
The same policy walked over stepping stones whose tops are only as long as the robot's sole: it slowed at the platform edge (\cref{fig:stones}(c)) and crossed with three footholds, each on a separate stone (\cref{fig:stones}(a) and~(b)).
\looseness=-1

Because one policy commands every joint, the robot walks through narrow spaces: an arm gives way to an obstacle, where a planner above a velocity-tracking controller would have to keep the whole swing of the arms clear (\cref{sec:intro}).
On the office floor, furniture came as close to the mid-plane of the body as the hands are carried in free walking (\cref{fig:office}(c)).
\Cref{fig:arm}(a) shows one such place, between a chair and a post about \SI{0.8}{\meter} apart: the robot drew in the hand beside the chair, whereas the other hand kept its swing (\cref{fig:arm}(c); \cref{S-sec:real_details}).
This response is systematic: in simulation and on the robot, the nearer an obstacle, the closer the hand passes the body (\cref{S-sec:arm_passage}).
No reward term describes this motion: training only penalizes arm contact with an obstacle and ends the episode (\cref{sec:goals}).
\looseness=-1

\section{Conclusion and Future Work}
\label{sec:conclusion}
We presented \ours{}, a framework that learns humanoid locomotion, goal-directed navigation, and gaze control in one policy and one training stage.
It places temporal abstraction in the objective, not in a control hierarchy: stability and navigation are rewarded in separate channels, each with its own critic and a horizon that matches its response time.
Our experiments show that these separate horizons are the key to learning navigation from a sparse reward on the goal pose.
Trained on the same reward at the shared horizon in common use, with one critic or two, the policy reached at most \res{M1}{terrain}{succ}\,\% of the goals of the terrain suite, against \res{M3}{terrain}{succ}\,\% for \ours{}.
The sparse reward does not prescribe a path, which matters where the route leads away from the goal: in mazes, \ours{} reached more than twice as many goals as with the better of two dense navigation rewards from the literature.
For perception, the robot's own motion supervises the gaze: a hindsight prior rewards the head for having looked where the robot walked next.
Guided by it, the policy learned to look where it was about to walk, as a walking human does.
Reprojecting depth into a robot-centric height grid keeps the terrain input aligned as the head moves.
On this grid, the guided gaze reached more goals than an unguided one, and training took less memory than on the full depth image.
Transferred directly to the robot, the policy walked over stairs and stepping stones, around obstacles, and to goals beyond \SI{20}{\meter}, twice its training range, choosing its route, speed, gaze, footholds, and arm motion itself.
\looseness=-1

The policy so far perceives only geometry, and its arms and hands only avoid contact.
Future work will add semantic understanding of the scene and let the arms and hands use contact, for support on the terrain and for manipulation.
It will also address more agile motion, such as humanoid parkour~\cite{wu2026perceptive}, where we expect active perception to matter more.

\section*{Acknowledgment}
The authors thank Harshith Reddy Vangala, Xing Li, Matthias Heyrman, Per Frivik, Xinyi Chen, Zhengyu Fu, Fabio B\"uhler, and Chong Zhang for their help with safety and filming during the robot experiments.
This work was supported by the Swiss Innovation Agency (Innosuisse) under Grant 141.188 IP-ICT.
The authors used a generative AI system (Claude, Anthropic) to help draft and edit the text of the manuscript and its supplement and to write the code that draws the figures and tables.
The method, the experiments, and the results are the authors' own.
The authors verified all content and take full responsibility for it.

\bibliographystyle{IEEEtran}
\bibliography{refs}

\clearpage
\onecolumn
\setcounter{section}{0}\setcounter{figure}{0}\setcounter{table}{0}\setcounter{equation}{0}
\renewcommand{\thesection}{S\arabic{section}}
\renewcommand{\thesubsection}{\thesection.\arabic{subsection}}
\renewcommand{\thefigure}{S\arabic{figure}}
\renewcommand{\thetable}{S\arabic{table}}
\renewcommand{\theequation}{S\arabic{equation}}
\makeatletter
\renewcommand{\thesectiondis}{\thesection}
\renewcommand{\thesubsectiondis}{\thesubsection}
\makeatother
\renewcommand{\theHsection}{S\arabic{section}}
\renewcommand{\theHsubsection}{\theHsection.\arabic{subsection}}
\renewcommand{\theHfigure}{S\arabic{figure}}
\renewcommand{\theHtable}{S\arabic{table}}
\renewcommand{\theHequation}{S\arabic{equation}}
\let\mainsection\section
\renewcommand{\section}{\FloatBarrier\mainsection}
\begin{center}\LARGE Supplementary Material\end{center}
\vspace{1ex}
\noindent This document supplements the manuscript, which can be read without it.
\Cref{S-sec:details} gives the implementation details of the reference system, and \cref{S-sec:rewards,S-sec:projection_analysis,S-sec:terrain_details,S-sec:dr} its reward terms, reprojection measurements, terrain dimensions, and randomization ranges.
\Cref{S-sec:results} holds the results that back statements of the manuscript: what the memory retains of the terrain, how the gaze follows the coming path, and the benchmark results by difficulty, terrain, goal distance, and horizon.
\Cref{S-sec:real_details} gives the measurements of the hardware experiments, and \cref{S-sec:arm_passage} shows how the policy fits its arms to narrow openings, in simulation and on the robot.
\Cref{S-sec:memory,S-sec:projection} specify the two design alternatives that the manuscript evaluates but does not adopt: a two-clock memory and a stability-priority gradient projection.

\section{Implementation Details}
\label{S-sec:details}

All descriptions refer to one configuration, the reference system of the manuscript: policy-controlled gaze under the gaze prior of \cref{S-sec:gaze_details}, the sensor models of \cref{S-sec:dr}, an actor with a single SRU, and the objective of \cref{eq:actor_loss} without gradient projection; \cref{S-tab:hyper} lists its hyperparameters.

\subsection{Goal Encoding and Action Map}
The goal is given in the torso frame as the five-dimensional vector
\begin{equation}
  \mathbf{x}^{\mathrm{goal}}_t=\Big[\frac{d_{x,t}}{\sqrt{d_t^2+d_0^2}},\ \frac{d_{y,t}}{\sqrt{d_t^2+d_0^2}},\ \log(1+d_t/d_{\mathrm{ref}}),\ \cos\Delta\psi_t,\ \sin\Delta\psi_t\Big],
  \label{S-eq:goal}
\end{equation}
where $(d_{x,t},d_{y,t})$ is the planar offset to the goal in the torso frame, $d_t$ its norm, $\Delta\psi_t$ the heading error, and $d_0$ and $d_{\mathrm{ref}}$ the scales of \cref{S-tab:hyper}.
The regularized direction is continuous at the goal, and the logarithm compresses the distance, so that a goal at twice the training range exceeds the largest distance input of training by only about a quarter (\cref{sec:exp_real}).
At the output, the target of a body joint is $q_0+0.5\,a$ for action $a$ and nominal posture $q_0$.
The two neck joints (\cref{sec:active}) receive the bounded targets $q_0+\Delta q\tanh(\eta a)$ around a default pose in which the camera looks \SI{60}{\degree} below the horizon, with $\eta=0.5$ and $\Delta q=\SI{114}{\degree}$ in yaw and $\eta=1.0$ and $\Delta q=\SI{19}{\degree}$ in pitch, i.e., \SI{95}{\percent} of the mechanical travel.

\subsection{Networks}
The encoder concatenates four learned channels of $40\times30$ values, initialized at zero, to the two layers of the grid $\mathbf{M}_t$.
Three $3\times3$ convolutions with stride two and ELU activations~\cite{clevert2016fast} reduce these six channels to $96$ channels on $5\times4$ cells, and a $1\times1$ convolution and a linear layer with layer normalization~\cite{ba2016layer} give the embedding $\mathbf{e}_t$, to which a linear skip connection from the flattened grid is added.

The spatially-enhanced recurrent unit (SRU)~\cite{yang2025spatially} maps an input $\mathbf{x}$ and a state $(\mathbf{h},\mathbf{c})$ to an output $\mathbf{y}$ and a new state, $(\mathbf{y},\mathbf{h}',\mathbf{c}')=\mathrm{SRU}(\mathbf{x};\mathbf{h},\mathbf{c})$.
As used here, it is
\begin{align}
  [\mathbf{i},\mathbf{f},\mathbf{o},\mathbf{g}] &= \mathbf{W}\,[\mathbf{x};\mathbf{h}] + \mathbf{b}, \nonumber\\
  \tilde{\mathbf{g}} &= \tanh\!\big((\mathbf{W}_{\!x}\mathbf{x}+\mathbf{b}_x)\odot\mathbf{g}\big), \nonumber\\
  \hat{\mathbf{f}} &= \sigma(\mathbf{i})\odot\big(1-(1-\sigma(\mathbf{f}))^{2}\big) + \big(1-\sigma(\mathbf{i})\big)\odot\sigma(\mathbf{f})^{2}, \label{S-eq:sru}\\
  \mathbf{c}' &= \hat{\mathbf{f}}\odot\mathbf{c} + (1-\hat{\mathbf{f}})\odot\tilde{\mathbf{g}}, \qquad
  \mathbf{h}' = \sigma(\mathbf{o})\odot\tanh(\mathbf{c}'), \nonumber\\
  \mathbf{y} &= \operatorname{LN}(\mathbf{h}') + \mathbf{W}_{r}\,\mathbf{x}, \nonumber
\end{align}
where $\sigma$ is the logistic function, $\odot$ the element-wise product, and $\operatorname{LN}$ layer normalization~\cite{ba2016layer}.
The cell follows the long short-term memory (LSTM) cell with a forget gate~\cite{hochreiter1997long,gers2000learning}, with two changes: an input transformation gate multiplies the candidate by a learned linear map of the input (second line), and a refined forget gate~\cite{gu2020improving} replaces the separate input and forget gates (third and fourth lines), which widens the range of time constants that the cell can represent.
The output stage (last line) is our addition to the original unit: it normalizes the hidden state and adds a linear residual path~\cite{he2016deep} from the input.

\begin{table}[ht]
  \centering
  \caption{Hyperparameters of the Reference System}
  \label{S-tab:hyper}
  \small
  \begin{tabular}{@{}p{6.2cm}p{9.0cm}@{}}
    \toprule
    Parameter & Value \\
    \midrule
    \multicolumn{2}{@{}l}{\emph{Data collection}} \\
    Parallel environments & $2048$ \\
    Rollout and backpropagation length $H$ & $64$ steps (\SI{1.28}{\second}) \\
    Updates & $20\,000$ \\
    Control period / physics step & \SI{20}{\milli\second} / \SI{5}{\milli\second} \\
    \multicolumn{2}{@{}l}{\emph{Goal encoding}} \\
    Regularization and distance scales $d_0$, $d_{\mathrm{ref}}$ & \SI{0.1}{\meter}, \SI{1}{\meter} \\
    \multicolumn{2}{@{}l}{\emph{Optimization}} \\
    Epochs / mini-batches per update & $5$ / $4$ \\
    Stability critic $(\gamma_{\mathrm{stab}},\lambda_{\mathrm{stab}})$ & $(0.95,\ 0.95)$ \\
    Navigation critic $(\gamma_{\mathrm{nav}},\lambda_{\mathrm{nav}})$ & $(0.997,\ 0.97)$ \\
    Policy clip $\epsilon$ / value clip & $0.2$ / $0.5$ \\
    Entropy coefficient & $0.015$ \\
    Learning rate & $10^{-3}$, exponential decay to $1.7\times10^{-5}$ \\
    Gradient-norm clip (actor; each critic; decoder) & $1.0$ \\
    Optimizer & Muon~\cite{jordan2024muon} (hidden weight matrices and convolution kernels), Adam~\cite{kingma2015adam} (other parameters) \\
    Reconstruction loss & weight $w_{\mathrm{rec}}=2.0$; SmoothL1~\cite{girshick2015fast} with its transition at \SI{5}{\centi\meter}; height-difference term with weight $1.0$ and transition at \SI{2.5}{\centi\meter}; additional weight on edges ($>\SI{2}{\centi\meter}$) and hazards ($>\SI{5}{\centi\meter}$) \\
    Symmetry loss & weight $w_{\mathrm{sym}}=0.5$ \\
    \multicolumn{2}{@{}l}{\emph{Network}} \\
    Terrain embedding $\mathbf{e}_t$ & $256$ \\
    Recurrent unit (actor and each critic) & width $512$ \\
    Policy head & $512$--$256$--$128$, ELU \\
    Critic heads & $256$--$128$--$64$, ELU \\
    Initial action standard deviation & $1.0$ (neck: $0.3$) \\
    Minimum standard deviation of the neck-yaw action & $0.15$ up to update $5000$, released by update $6000$ \\
    \bottomrule
  \end{tabular}
\end{table}

The actor follows \cref{eq:memory}; the navigation critic uses an SRU and the stability critic an LSTM cell, each with its own encoder of the actor's type (\cref{S-tab:hyper}).
The terrain decoder predicts the true terrain height on a $24\times20$ window of the grid, $x\in[-0.25,0.95]\,\si{\meter}$ and $|y|\le\SI{0.5}{\meter}$, where the next footsteps fall (\cref{fig:perception}(d)), from the policy features $\mathbf{y}_t$ and the feature map of the encoder after its second convolution.
The reconstruction loss $L_{\mathrm{rec}}$ is a SmoothL1 loss on the predicted heights and on the height differences between adjacent cells, averaged over the cells with a valid target, with additional weight at edges and hazards (\cref{S-tab:hyper}).

\subsection{Gaze Prior}
\label{S-sec:gaze_details}
Of the three terms of the gaze prior (\cref{sec:active}), the pitch and smoothness terms stay the same throughout training (\cref{S-tab:rewards}); only the yaw term changes.
Up to update $1000$, it holds the neck yaw straight ahead, so that the view is steady while the policy learns to walk, and between updates $1000$ and $5000$ it changes linearly into the hindsight term of \cref{eq:hindsight}.
The hindsight term penalizes the deviation of the neck yaw from the bearing $\beta_t$ only outside a free band of $\pm\SI{0.15}{\radian}$, which leaves small head movements to the policy.
Its span of $\tau=\SI{1.2}{\second}$ is longer than a stride, about \SI{0.9}{\second}, so that the target does not sway from side to side with the gait.
Where the robot turns on the spot along its route, the target is the direction that the body faces half a span later, so that the head leads this turn as well.
Within \SI{0.5}{\meter} of the goal, the target fades into the direction of the goal heading.
Because the reward arrives $\tau$ after the gaze, it is credited to the neck action through the navigation critic, as the outcome of a route decision is (\cref{sec:objective}).
This critic is recurrent and observes the neck angles, so a neck action that turns the head away from the coming path lowers the value and receives a lower advantage before the penalty is paid.

\subsection{Goals and Episodes}
\label{S-sec:goal_details}
In \SI{80}{\percent} of the episodes the goal requires walking; in \SI{10}{\percent} the robot turns in place to a new heading, and in \SI{10}{\percent} it holds its pose.
The time budget of a walking goal is $T_g=\max(2.5\,d_{\mathrm{init}}/v_{\mathrm{ref}},\SI{8}{\second})$ plus an allowance for the initial and final turns, where $d_{\mathrm{init}}$ is the distance at which the goal is issued and $v_{\mathrm{ref}}=\SI{0.8}{\meter\per\second}$; an episode is limited to \SI{40}{\second}.
A walking episode ends once the pose has been captured and a randomized hold of \SIrange{1}{5}{\second} at the goal has passed; the hold is not part of the success criterion of \cref{eq:pose_capture}.
A physical failure is a fall, an excessive foot impulse, an ankle that leaves the workspace of its linkage, or contact of the torso, a hip, an upper arm, or a hand with the terrain or an obstacle.
In a quarter of the walking episodes the goal is replaced once while the robot is walking, and the goal observation is occasionally perturbed (\cref{S-tab:dr}).
In evaluation and on the robot, the recurrent state starts at zero.
In training, it is carried across rollouts, and at a reset the state of the actor is copied from another environment in \SI{90}{\percent} of the cases, so that the policy also learns to start from a non-empty memory.

The time budget sets when the goal reward is paid and when the episode is reset; the policy never observes it.
On the robot, there is no reset: the policy is trained to keep approaching until it is at the goal, and to keep standing there.
We therefore treat the episode limit, goal completion, and expiry of the time budget as truncations and bootstrap the value from the final observation before the reset, adapting partial-episode bootstrapping~\cite{pardo2018time}; all other episode ends, such as a physical failure, are terminal.
A completed goal is thus valued as if the robot kept holding its pose, and an unfinished approach as if it continued (\cref{sec:exp_real}).
The navigation critic also receives the remaining budget as privileged input (\cref{sec:critics}), which tells it when the goal reward is paid.

\subsection{Training and Evaluation Protocol}
\label{S-sec:eval_details}
Every policy in the tables of the manuscript is trained on a single GPU for $20\,000$ updates, i.e., $2.6\times10^{9}$ control steps or about $1.7$ years of simulated experience (\cref{S-tab:hyper}); the reference system takes about \SI{136}{\hour} on an RTX~5090.
The parameter $\lambda_k$ of \cref{eq:gae} sets how much an advantage relies on observed rewards and how much on the value that its critic predicts~\cite{schulman2016high}.
A larger $\lambda_k$ lengthens the trace of observed rewards, with an effective length of about $1/(1-\gamma_k\lambda_k)$ steps, and trades bias from an inaccurate critic for variance.
The navigation critic uses a larger value than the stability critic, $0.97$ against $0.95$, so that more observed rewards count over its longer horizon; we raise it no further to limit the variance.
The effective lengths are $30$ and $10$ steps within a rollout of $64$, so credit over the seconds of a route relies on bootstrapping through the navigation critic.
Unless a table states otherwise, the final checkpoint of each run is evaluated with deterministic actions, on terrain and goals drawn with held-out seeds.
The terrain suite covers the $19$ tile families of \cref{S-sec:terrain_details} at rows $0$, $3$, $6$, and $9$ of the ten difficulty rows.
Sensor noise and dynamics randomization are those of the end of training, and no environment receives the noise-free inputs of the sensing curriculum (\cref{S-sec:dr}).
The fixed-gaze policies and those on the full depth image receive the same perturbations of the neck and the camera as \ours{}.
A physical failure after the pose capture, during the hold at the goal, leaves the goal a success; for \ours{}, it occurs on \res{M3}{terrain}{aftercap} of the \res{M3}{terrain}{n} walking goals of the terrain suite and on none of the maze suite.
Goals on the same tile or in the same maze tend to succeed or fail together, so all confidence intervals come from a bootstrap that resamples whole tiles and mazes rather than single goals.

In the objective comparison, single-critic PPO gives its one critic the union of the privileged inputs of \cref{tab:obs}, and the separated reward keeps the two critics of \ours{}, each with its own inputs, at the shared $(\gamma,\lambda)$.
The two baselines with a dense navigation reward follow the works that they come from, in the reward term and in the objective: both works sum their reward terms into one reward for PPO, and Gallant trains with one critic at $(\gamma,\lambda)=(0.99,0.95)$~\cite{ben2026gallant}.
Directional guidance adds one term to the reward of single-critic PPO: the cosine, clipped at zero, between the planar velocity of the torso and a guidance direction, set to one at the goal.
As in the released code of Gallant~\cite{ben2026gallant}, this direction is the direction to the goal, deflected by a repulsive and a tangential field around the obstacles within \SI{1}{\meter}; as there, the weight of the term equals that of the position reward, here its peak of $10.5$ (\cref{S-tab:rewards}).
The dense pose reward is $\exp[-k(d^{2}+2I(1-\cos\Delta\psi))]$ for the distance $d$ and the heading error $\Delta\psi$ to the goal pose; it keeps the parameters of the original work~\cite{dugar2025nomore}, $k=\SI{0.2}{\per\square\meter}$ and $I=\SI{1}{\square\meter}$, since wider kernels reached fewer goals in two screenings of $3000$ updates (\cref{S-tab:kernel}).
The resulting policy reaches the goal position on \res{G2}{terrain}{reached}\,\% of the walking goals of the terrain suite but captures the pose on only \res{G2}{terrain}{posesucc}\,\%: it settles at a heading error of about \res{G2}{terrain}{missyaw}\,\si{\radian}, where the reward has \SI{98.8}{\percent} of its maximum.
We therefore also count a walking goal of this configuration as a success if its pose at the end of the episode lies within \SI{0.5}{\meter} and \SI{0.5}{\radian} of the goal pose; its reward weights this heading error like the position tolerance.

\begin{table}[ht]
  \centering
  \caption{Screening of the Kernel Width of the Dense Pose Reward}
  \label{S-tab:kernel}
  \small
  \begin{threeparttable}
  \begin{tabularx}{\textwidth}{@{}Xccccc@{}}
    \toprule
    & & & & \multicolumn{2}{c}{Pose captured, by goal distance} \\
    \cmidrule(l){5-6}
    Kernel & $k$ (\si{\per\square\meter}) & Walking goals & Goal position reached & below \SI{4}{\meter} & \SI{4}{\meter} or beyond \\
    \midrule
    \multicolumn{6}{@{}l}{\emph{First screening}} \\
    Original~\cite{dugar2025nomore} & $0.2$ & $748$ & $124$ & $24$ of $343$ & $0$ of $405$ \\
    Four times as wide & $0.0125$ & $748$ & $11$ & $6$ of $343$ & $0$ of $405$ \\
    \midrule
    \multicolumn{6}{@{}l}{\emph{Second screening}} \\
    Original~\cite{dugar2025nomore} & $0.2$ & $747$ & $90$ & $21$ of $340$ & $0$ of $407$ \\
    Twice as wide & $0.05$ & $747$ & $15$ & $6$ of $340$ & $0$ of $407$ \\
    \bottomrule
  \end{tabularx}
  \tablenote{Numbers of walking goals after $3000$ updates of training; within a screening, both policies are given the same goals.}
  \end{threeparttable}
\end{table}

In the perception comparison, the full depth image has $64\times40$ pixels over a field of view of about $\SI{106}{\degree}\times\SI{79}{\degree}$ and passes through an encoder of the same design as that of the grid; the neck angles remain available through proprioception.
These policies follow the same schedule of noise-free depth as those on the grid; the ground-truth grid of that schedule applies to the reprojected input only (\cref{S-sec:dr}).
The policies with a learned gaze and no prior are trained without the pitch and yaw terms of the gaze prior and without a nominal neck posture at the goal, so that no reward term specifies where the head should point; the smoothness term remains (\cref{S-tab:rewards}).
The memory of \cref{tab:active} is the peak GPU memory of a whole training run, simulator included.
The policies on the height grid were trained on a \SI{32}{\giga\byte} GPU (RTX~5090); those on the full depth image ran out of memory on it and were trained on a \SI{96}{\giga\byte} GPU (RTX~PRO~6000).
Among the design alternatives of \cref{tab:alternatives}, the LSTM cell replaces the SRU of \cref{eq:memory} both in the policy and in the navigation critic, without the output stage of \cref{S-eq:sru}.

\section{Additional Results}
\label{S-sec:results}

\subsection{Terrain Memory}
\label{S-sec:res_memory}
\begin{figure}[ht]
  \centering
  \input{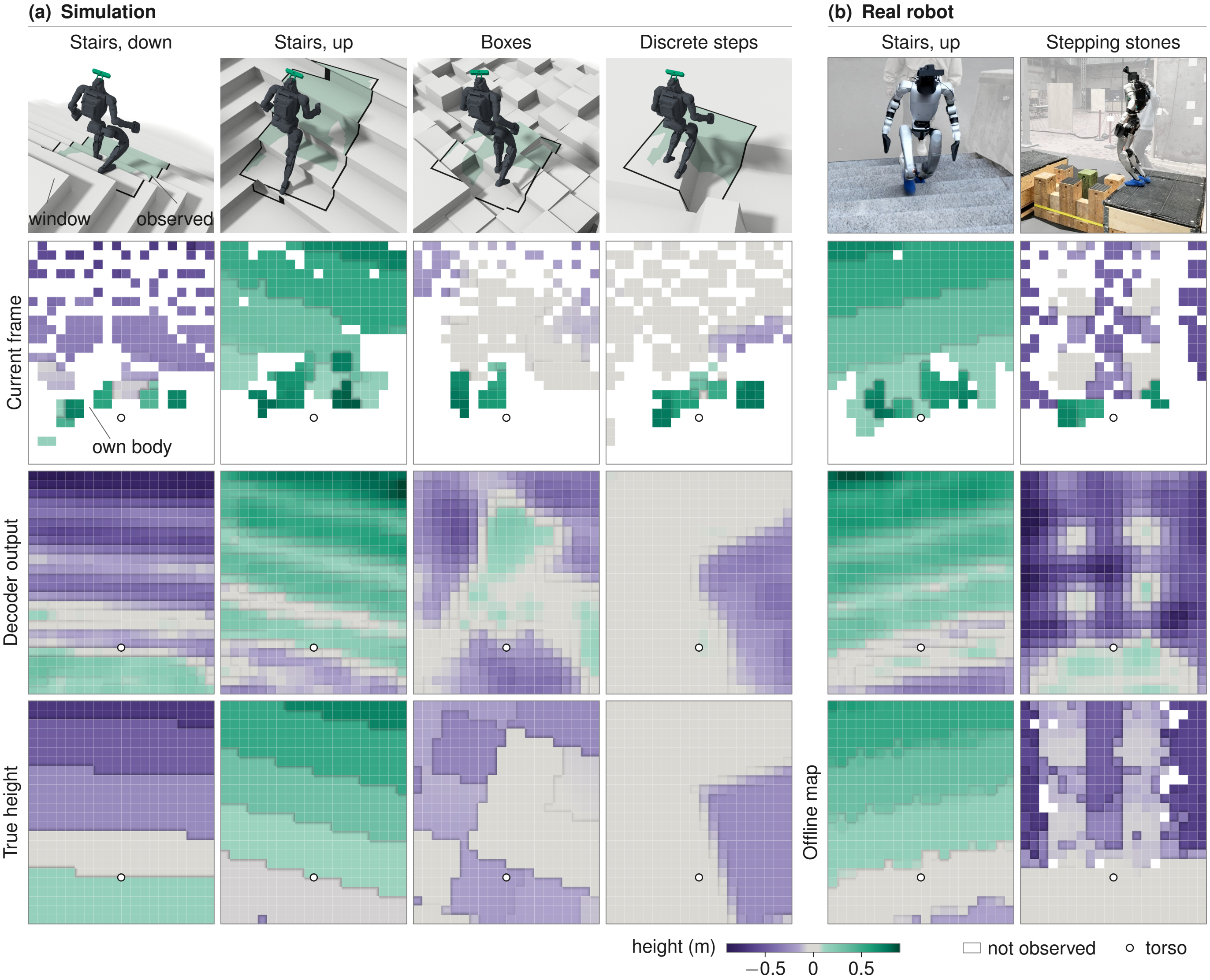}\par
  \caption{Terrain reconstruction from memory, at one instant on four terrains of the training ground and in two of the hardware experiments: the scene, the decoder window in the current frame, the decoder output, and the true height, forward up, with heights relative to the plane \SI{1}{\meter} below the torso. On the robot, the last row is an estimate of the true height, a map built offline from the recorded lidar and depth frames. The surroundings in the two views of the robot are faded toward white.}
  \label{S-fig:reconstruction}
\end{figure}

\Cref{S-fig:reconstruction} shows what the decoder recovers from the memory, in simulation and on the robot.
Much of its window is missing from the current frame: on the terrain suite, \res{M3}{recon}{noreturn}\,\% of the cells are not observed.
On these cells, the mean absolute height error of the decoder is \res{M3}{recon}{memory}\,\si{\centi\meter}, against \res{M3}{recon}{frame}\,\si{\centi\meter} when the memory starts from its zero state at that frame.
The memory thus retains what was seen earlier.
On the robot, where the true height is not known, the decoder output stands beside a map built offline from the recordings; neither enters the control.

\subsection{Learned Gaze}
\label{S-sec:res_gaze}
\begin{figure}[ht]
  \centering
  \input{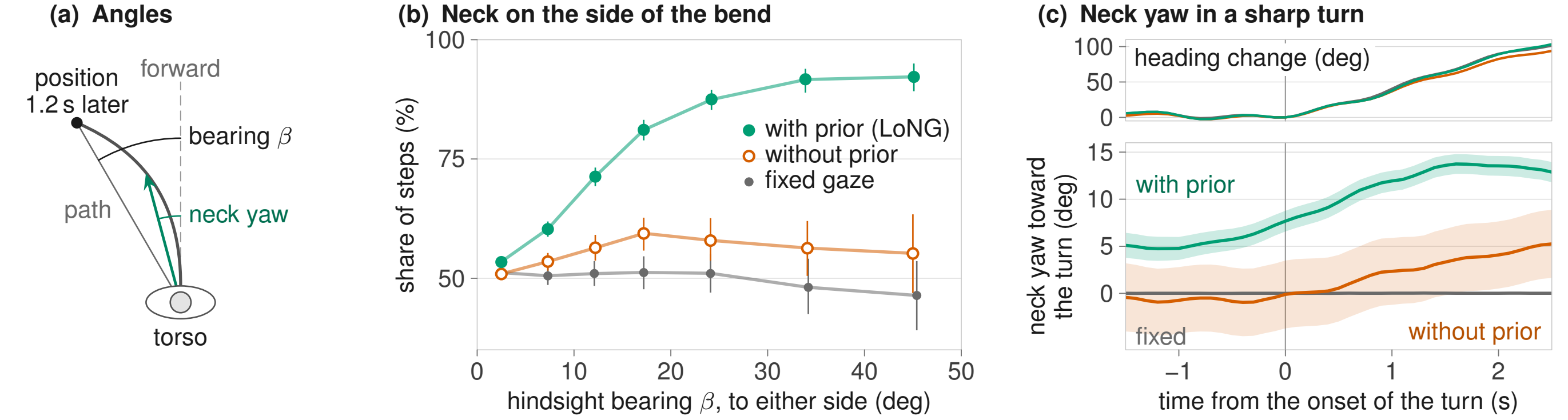}
\begin{tikzpicture}[tanfig]
  \def\hP{3.59}
  \pgfmathsetmacro{\yT}{\hP+0.20}

  \node[panel] at (0.10,\yT) {(a)\enspace Angles};
  \begin{scope}[shift={(1.62,0.55)}]
    \draw[cInk!45, line width=0.4pt, densely dashed] (0,0) -- (90:2.55);
    \node[note, anchor=south, inner sep=1.5pt] at (90:2.55) {forward};
    \draw[cInk!65, line width=0.5pt] (0,0) -- (120:2.40);
    \draw[cInk!75, line width=1.0pt] (0,0.2) .. controls (0,1.2) and (-0.45,1.75) .. (120:2.40);
    \node[note, anchor=east, inner sep=2pt] at (-0.72,1.05) {path};
    \fill[cInk] (120:2.40) circle[radius=1.9pt];
    \node[lbl, anchor=south, inner sep=3pt] at (120:2.40) {position\\\SI{1.2}{\second} later};
    \draw[cInk, line width=0.5pt] (90:1.90) arc[start angle=90, end angle=120, radius=1.90];
    \node[lbl, anchor=west, inner sep=2.5pt] at (90:1.90) {bearing $\beta$};
    \draw[cPerc!85!black, line width=0.9pt, ->] (0,0) -- (105:1.55);
    \draw[cPerc!85!black, line width=0.5pt] (90:1.00) arc[start angle=90, end angle=105, radius=1.00];
    \node[lbl, anchor=west, text=cPerc!70!black, inner sep=2.5pt] at (90:1.00) {neck yaw};
    \filldraw[fill=white, draw=cInk!75, line width=0.5pt] (0,0) ellipse[x radius=0.40, y radius=0.19];
    \filldraw[fill=cInk!12, draw=cInk!75, line width=0.5pt] (0,0) circle[radius=0.12];
    \node[lbl, anchor=north, inner sep=3pt] at (0,-0.19) {torso};
  \end{scope}

  \def\xS{5.05}
  \def\uS{0.112}
  \def\uP{0.05523}
  \node[panel] at ({\xS-0.92},\yT) {(b)\enspace Neck on the side of the bend};
  \begin{scope}[shift={(\xS,{-35*\uP})}, x=\uS cm, y=\uP cm]
    \foreach \v in {50,75,100} \draw[rule] (0,\v) -- (50,\v);
    \gazeSideLineFixed{cMute, curve, opacity=0.55}
    \gazeSideLineNone{cSlow, curve, opacity=0.55}
    \gazeSideLinePrior{cPerc, curve, opacity=0.55}
    \foreach \b/\l/\m/\u in \gazeSideFixed \draw[cMute, line width=0.5pt, line cap=butt] (\b,\l) -- (\b,\u);
    \foreach \b/\l/\m/\u in \gazeSideNone \draw[cSlow, line width=0.5pt, line cap=butt] (\b,\l) -- (\b,\u);
    \foreach \b/\l/\m/\u in \gazeSidePrior \draw[cPerc, line width=0.5pt, line cap=butt] (\b,\l) -- (\b,\u);
    \foreach \b/\l/\m/\u in \gazeSideFixed \fill[cMute] (\b,\m) circle[radius=1.5pt];
    \foreach \b/\l/\m/\u in \gazeSideNone \filldraw[fill=white, draw=cSlow, line width=0.8pt] (\b,\m) circle[radius=1.7pt];
    \foreach \b/\l/\m/\u in \gazeSidePrior \fill[cPerc] (\b,\m) circle[radius=2.0pt];
    \fill[cPerc] ([xshift=0.12cm]27,81) circle[radius=2.0pt];
    \node[lbl, anchor=west, inner sep=0pt] at ([xshift=0.30cm]27,81) {with prior (\ours{})};
    \filldraw[fill=white, draw=cSlow, line width=0.8pt] ([xshift=0.12cm]27,75.6) circle[radius=1.7pt];
    \node[lbl, anchor=west, inner sep=0pt] at ([xshift=0.30cm]27,75.6) {without prior};
    \fill[cMute] ([xshift=0.12cm]27,70.2) circle[radius=1.5pt];
    \node[lbl, anchor=west, inner sep=0pt] at ([xshift=0.30cm]27,70.2) {fixed gaze};
    \draw[cRule, line width=0.3pt] (0,35) rectangle (50,100);
    \foreach \v in {50,75,100} {
      \draw[tickmark] (0,\v) -- ++(-0.07cm,0);
      \node[ticklabel, anchor=east] at ([xshift=-0.08cm]0,\v) {\v};
    }
    \foreach \v in {0,10,20,30,40,50} {
      \draw[tickmark] (\v,35) -- ++(0,-0.07cm);
      \node[ticklabel, anchor=north] at ([yshift=-0.08cm]\v,35) {\v};
    }
    \node[lbl, rotate=90, anchor=south] at ([xshift=-0.62cm]0,67.5) {share of steps (\%)};
    \node[lbl, anchor=north] at ([yshift=-0.42cm]25,35) {hindsight bearing $\beta$, to either side (deg)};
  \end{scope}

  \def\xC{12.55}
  \def\uT{1.2325}
  \def\uN{0.109}
  \def\uH{0.0082}
  \def\yH{2.65}
  \node[panel] at ({\xC-1.02},\yT) {(c)\enspace Neck yaw in a sharp turn};
  \begin{scope}[shift={({\xC+1.5*\uT},{6*\uN})}, x=\uT cm, y=\uN cm]
    \foreach \v in {0,5,10,15} \draw[rule] (-1.5,\v) -- (2.5,\v);
    \draw[cInk!45, line width=0.4pt] (0,-6) -- (0,16);
    \begin{scope}
      \clip (-1.5,-6) rectangle (2.5,16);
      \gazeTurnBandNone{cSlow, opacity=0.16}
      \gazeTurnBandPrior{cPerc, opacity=0.20}
      \gazeTurnFixed{cMute, curve}
      \gazeTurnNone{cSlow, curve}
      \gazeTurnPrior{cPerc, curve}
    \end{scope}
    \node[lbl, anchor=south west, inner sep=1.5pt, text=cPerc!70!black] at (-1.45,9.6) {with prior};
    \node[lbl, anchor=south east, inner sep=1.5pt, text=cSlow!85!black] at (2.45,-6) {without prior};
    \node[lbl, anchor=south west, inner sep=1.5pt, text=cMute] at (-1.45,-6) {fixed};
    \draw[cRule, line width=0.3pt] (-1.5,-6) rectangle (2.5,16);
    \foreach \v in {0,5,10,15} {
      \draw[tickmark] (-1.5,\v) -- ++(-0.07cm,0);
      \node[ticklabel, anchor=east] at ([xshift=-0.08cm]-1.5,\v) {\v};
    }
    \foreach \v/\l in {-1/\textminus 1, 0/0, 1/1, 2/2} {
      \draw[tickmark] (\v,-6) -- ++(0,-0.07cm);
      \node[ticklabel, anchor=north] at ([yshift=-0.08cm]\v,-6) {\l};
    }
    \node[lbl, rotate=90, anchor=south] at ([xshift=-0.50cm]-1.5,5) {neck yaw toward\\the turn (deg)};
    \node[lbl, anchor=north] at ([yshift=-0.42cm]0.5,-6) {time from the onset of the turn (s)};
  \end{scope}
  \begin{scope}[shift={({\xC+1.5*\uT},{\yH+5*\uH})}, x=\uT cm, y=\uH cm]
    \foreach \v in {0,50,100} \draw[rule] (-1.5,\v) -- (2.5,\v);
    \draw[cInk!45, line width=0.4pt] (0,-5) -- (0,110);
    \begin{scope}
      \clip (-1.5,-5) rectangle (2.5,110);
      \gazeHeadingFixed{cMute, curve, line width=0.8pt}
      \gazeHeadingNone{cSlow, curve, line width=0.8pt}
      \gazeHeadingPrior{cPerc, curve, line width=0.8pt}
    \end{scope}
    \node[lbl, anchor=north west, inner sep=1.5pt, fill=white] at ([xshift=0.04cm, yshift=-0.04cm]-1.5,110) {heading change (deg)};
    \draw[cRule, line width=0.3pt] (-1.5,-5) rectangle (2.5,110);
    \foreach \v in {0,50,100} {
      \draw[tickmark] (-1.5,\v) -- ++(-0.07cm,0);
      \node[ticklabel, anchor=east] at ([xshift=-0.08cm]-1.5,\v) {\v};
    }
  \end{scope}
\end{tikzpicture}\par
  \caption{Where the head points and where the robot walks next, in simulation, for the three gaze settings of \cref{S-tab:gaze}. Panel~(a) shows the two angles from above: the neck yaw and the hindsight bearing $\beta$, i.e., the bearing of the position that the torso reaches \SI{1.2}{\second} later, both positive to the left. Panel~(b) shows the share of steps with the neck on the side of $\beta$, by the size of $\beta$; a share of \SI{50}{\percent} is the chance level. Panel~(c) shows, for the sharp turns, i.e., the turns of \cref{S-tab:gaze} with more than \SI{60}{\degree} of heading change within \SI{2}{\second}, the mean heading change of the torso since the onset and the mean neck yaw, both positive in the direction of the turn. Bars and bands are \SI{95}{\percent} confidence intervals.}
  \label{S-fig:gaze}
\end{figure}

\Cref{S-tab:gaze} and \cref{S-fig:gaze} measure how far the trained gaze follows the coming path, on the walking goals of the terrain suite for two of its five held-out seeds, for the three gaze settings on the height grid (\cref{tab:active}).
They compare the neck yaw with the direction in which the robot walks next, measured as the bearing $\beta$ of \cref{eq:hindsight}, that of the position it reaches \SI{1.2}{\second} later (\cref{S-fig:gaze}(a)).
With the prior, the policy looks where it is about to walk.
The stronger the bend of the path, the more reliably its head points to that side (\cref{S-fig:gaze}(b)).
The share of steps with the neck on that side rises from \SI{53}{\percent}, where the robot walks almost straight ahead with a bearing within \SI{5}{\degree}, to \res{M3}{gaze}{side}\,\% over all bends and to \res{M3}{gaze}{strong}\,\% where the bearing exceeds \SI{30}{\degree} (\cref{S-tab:gaze}).
The fixed gaze lies at the chance level of \SI{50}{\percent}.
The head also points into a turn before the body rotates.
At the onset of a turn, it already points into the turn in \res{M3}{gaze}{onside}\,\% of the cases, and during the turn the neck yaw reaches a median of \res{M3}{gaze}{turnyaw}\si{\degree} toward it (\cref{S-tab:gaze}; \cref{S-fig:gaze}(c)).
Without the prior, no reward specifies where to look, and the learned gaze hardly follows the path.
The neck is on the side of the bend in less than \SI{60}{\percent} of the steps, however strong the bend, and deviates more from the coming path than a fixed neck (\cref{S-fig:gaze}(b); \cref{S-tab:gaze}).
At the onset of a turn, it points into the turn in \res{M3N}{gaze}{onside}\,\% of the cases, the chance level (\cref{S-tab:gaze}), and the head turns only slightly, and late (\cref{S-fig:gaze}(c)).
In short, the prior ties the gaze to the robot's own coming motion: guided by it, the head looks where the robot is about to walk, more reliably the stronger the bend, and into a turn before the body rotates.

\begin{table}[ht]
  \centering
  \caption{Gaze of the Trained Policies Relative to the Coming Path}
  \label{S-tab:gaze}
  \small\setlength{\tabcolsep}{4.5pt}
  \begin{threeparttable}
  \begin{tabularx}{\textwidth}{@{}Xccccc@{}}
    \toprule
    & \multicolumn{2}{c}{All bends\tablemark{a}} & Strong bends\tablemark{b} & \multicolumn{2}{c}{Turns\tablemark{c}} \\
    \cmidrule(lr){2-3}\cmidrule(lr){4-4}\cmidrule(l){5-6}
    Gaze & Neck on that side (\%) & Deviation (\si{\degree}) & Neck on that side (\%) & Neck on that side (\%) & Neck yaw reached (\si{\degree}) \\
    \midrule
    Fixed & \res{P3}{gaze}{side} & \res{P3}{gaze}{dev} & \res{P3}{gaze}{strong} & \res{P3}{gaze}{onside} & \res{P3}{gaze}{turnyaw} \\
    Learned, w/o prior & \res{M3N}{gaze}{side} & \res{M3N}{gaze}{dev} & \res{M3N}{gaze}{strong} & \res{M3N}{gaze}{onside} & \res{M3N}{gaze}{turnyaw} \\
    Learned, w/ prior (\ours{}) & \res{M3}{gaze}{side} & \res{M3}{gaze}{dev} & \res{M3}{gaze}{strong} & \res{M3}{gaze}{onside} & \res{M3}{gaze}{turnyaw} \\
    \bottomrule
  \end{tabularx}
  \tablenote{Policies on the reprojected depth input (\cref{tab:active}), on the walking goals of the terrain suite for two of its five held-out seeds. Neck on that side: share of steps with the neck yaw on the side of the bend or turn; a share of \SI{50}{\percent} is the chance level. \tablemark{a}Walking steps whose hindsight bearing $\beta$~\cref{eq:hindsight} lies outside the free band of $\pm\SI{0.15}{\radian}$ (\SI{8.6}{\degree}); deviation: mean absolute difference between the neck yaw and $\beta$, with $\beta$ limited to $\pm\SI{0.8}{\radian}$ as in the prior. \tablemark{b}Of these steps, those with $\beta$ beyond \SI{30}{\degree}. \tablemark{c}Turns of more than \SI{0.5}{\radian} within \SI{1}{\second}: share at the step at which the turn begins; neck yaw reached: median of the largest neck yaw toward the turn in the following \SI{2.5}{\second}.}
  \end{threeparttable}
\end{table}

\subsection{Return Horizons and Benchmark Breakdown}
\label{S-sec:res_benchmark}
\Cref{S-tab:horizons} sets both critics to the stability horizon, the common setting (the separated reward of \cref{tab:objective}), or the navigation horizon, with the reward weights unchanged, and shows what each horizon provides.
With both critics at the stability horizon, the robot stays on its feet on most goals, but all its successes on the terrain suite lie within \SI{2}{\meter}.
With both at the navigation horizon, training collapses within the first $200$ updates, and at the evaluated checkpoint no episode with a walking goal exceeds \SI{1.1}{\second}.
One further row keeps the stability critic at its horizon and sets only the navigation critic to the common setting: on the terrain suite, the robot stays on its feet as often as with \ours{} but reaches \res{N99}{terrain}{succ}\,\% of the goals, so the distant goals need the long navigation horizon.
With the stability critic at the short horizon and the navigation critic at the long one, the same two critics provide both: stable walking and goals beyond \SI{6}{\meter}.

\begin{table}[ht]
  \centering
  \caption{Shared and Separate Horizons of the Two Critics}
  \label{S-tab:horizons}
  \small\setlength{\tabcolsep}{5pt}\resrows{S95,M2,S997,N99,M3}
  \begin{threeparttable}
  \begin{tabularx}{\textwidth}{@{}Xcccccc@{}}
    \toprule
    & \multicolumn{2}{c}{$(\gamma,\lambda)$ and return horizon} & \multicolumn{2}{c}{Terrain suite} & \multicolumn{2}{c}{Maze suite} \\
    \cmidrule(lr){2-3}\cmidrule(lr){4-5}\cmidrule(l){6-7}
    Configuration & Stability critic & Navigation critic & Success $\uparrow$ & Failure $\downarrow$ & Success $\uparrow$ & Failure $\downarrow$ \\
    \midrule
    Shared, stability horizon & $(0.95,0.95)$, \SI{0.4}{\second} & $(0.95,0.95)$, \SI{0.4}{\second} & \res{S95}{terrain}{succ} & \resn{S95}{terrain}{fail} & \res{S95}{mazes}{succ} & \resn{S95}{mazes}{fail} \\
    Shared, common setting (\cref{tab:objective}) & $(0.99,0.95)$, \SI{2.0}{\second} & $(0.99,0.95)$, \SI{2.0}{\second} & \res{M2}{terrain}{succ} & \resn{M2}{terrain}{fail} & \res{M2}{mazes}{succ} & \resn{M2}{mazes}{fail} \\
    Shared, navigation horizon\tablemark{a} & $(0.997,0.97)$, \SI{6.7}{\second} & $(0.997,0.97)$, \SI{6.7}{\second} & \res{S997}{terrain}{succ} & \resn{S997}{terrain}{fail} & \res{S997}{mazes}{succ} & \resn{S997}{mazes}{fail} \\
    Separate, navigation at the common setting & $(0.95,0.95)$, \SI{0.4}{\second} & $(0.99,0.95)$, \SI{2.0}{\second} & \res{N99}{terrain}{succ} & \resn{N99}{terrain}{fail} & \res{N99}{mazes}{succ} & \resn{N99}{mazes}{fail} \\
    \midrule
    \ours{}: separate horizons & $(0.95,0.95)$, \SI{0.4}{\second} & $(0.997,0.97)$, \SI{6.7}{\second} & \res{M3}{terrain}{succ} & \resn{M3}{terrain}{fail} & \res{M3}{mazes}{succ} & \resn{M3}{mazes}{fail} \\
    \bottomrule
  \end{tabularx}
  \tablenote{Success and physical-failure rates in percent, highest success rate in bold. \tablemark{a}Training collapses within the first $200$ updates; checkpoint of update $10\,000$.}
  \end{threeparttable}
\end{table}

\begin{figure}[ht]
  \centering
  \input{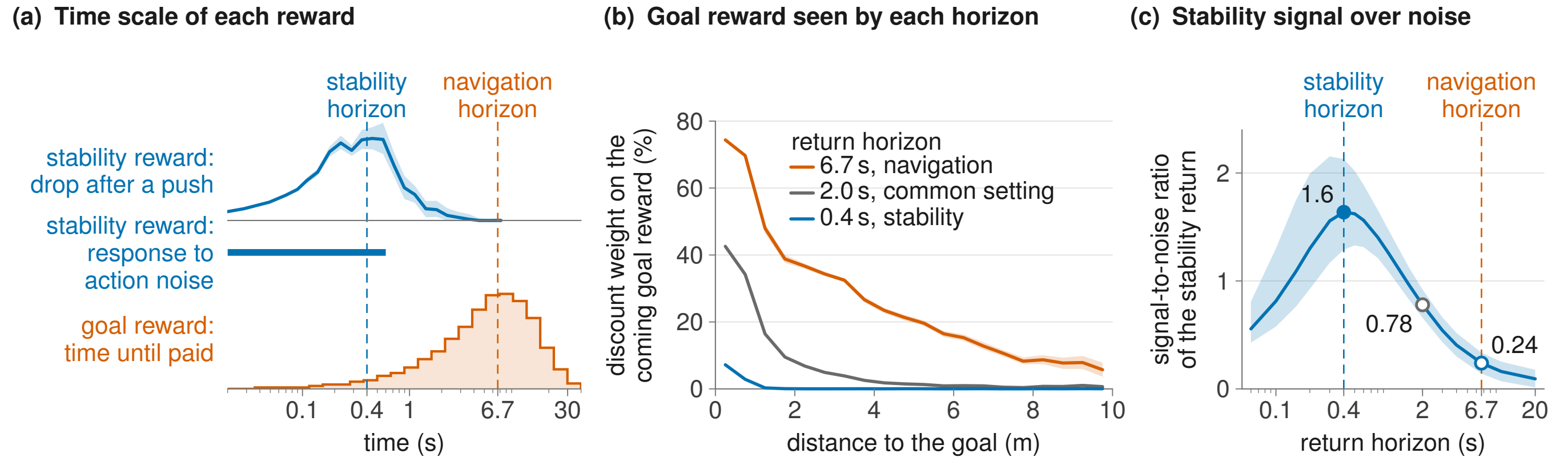}
\begin{tikzpicture}[tanfig]
  \def\hH{3.1}
  \def\lS{-0.39794}\def\lN{0.82413}\def\lC{0.30103}
  \tikzset{
    hzline/.style={line width=0.5pt, densely dashed, line cap=butt},
    hzname/.style={lbl, anchor=south, inner sep=1pt},
  }
  \newcommand{\hzlogticks}[4]{%
    \foreach \d in {#1,...,#2} \foreach \k in {2,...,9} {
      \pgfmathsetmacro{\xt}{\d+log10(\k)}
      \pgfmathparse{(\xt<#4 && \xt>#3) ? 1 : 0}
      \ifnum\pgfmathresult=1 \draw[tickmark, line width=0.25pt] (\xt,0) -- ++(0,-0.045cm);\fi
    }}
  \newcommand{\hzcritics}{%
    \draw[cFast, hzline] (\lS,0) -- (\lS,\hH cm);
    \draw[cSlow, hzline] (\lN,0) -- (\lN,\hH cm);
    \node[hzname, text=cFast] at ([yshift=\hH cm]\lS,0) {stability\\horizon};
    \node[hzname, text=cSlow] at ([yshift=\hH cm]\lN,0) {navigation\\horizon};}

  \def\xA{2.75}\def\uA{1.24}
  \node[panel] at (0.25,{\hH+1.12}) {(a)\enspace Time scale of each reward};
  \begin{scope}[shift={({\xA+1.69897*\uA},0)}, x=\uA cm, y=1cm]
    \begin{scope}
      \clip (-1.69897,0) rectangle (1.60206,\hH);
      \begin{scope}[shift={(0,1.95)}, yscale=0.95]
        \hzPushBand{cFast, opacity=0.20}
        \hzPush{cFast, curve}
      \end{scope}
      \begin{scope}[yscale=1.1]
        \hzWaitArea{cSlow, opacity=0.16}
        \hzWait{cSlow, line width=0.8pt, line join=miter, line cap=butt}
      \end{scope}
    \end{scope}
    \hzcritics
    \draw[baseline] (-1.69897,1.95) -- (1.60206,1.95);
    \draw[baseline] (-1.69897,0) -- (1.60206,0);
    \draw[cFast, line width=2.2pt, line cap=butt] (-1.69897,1.58) -- (-0.22185,1.58);
    \node[lbl, text=cFast, align=right, anchor=east, inner sep=0pt] at ([xshift=-0.15cm]-1.69897,2.50) {stability reward:\\drop after a push};
    \node[lbl, text=cFast, align=right, anchor=east, inner sep=0pt] at ([xshift=-0.15cm]-1.69897,1.58) {stability reward:\\response to\\action noise};
    \node[lbl, text=cSlow, align=right, anchor=east, inner sep=0pt] at ([xshift=-0.15cm]-1.69897,0.55) {goal reward:\\time until paid};
    \hzlogticks{-2}{1}{-1.70}{1.60206}
    \foreach \v/\l in {-1/0.1, \lS/0.4, 0/1, \lN/6.7, 1.47712/30} {
      \draw[tickmark] (\v,0) -- ++(0,-0.08cm);
      \node[ticklabel, anchor=north] at ([yshift=-0.08cm]\v,0) {\l};
    }
    \node[lbl, anchor=north] at ([yshift=-0.45cm]-0.04846,0) {time (s)};
  \end{scope}

  \def\xB{8.40}
  \node[panel] at ({\xB-1.30},{\hH+1.12}) {(b)\enspace Goal reward seen by each horizon};
  \begin{scope}[shift={(\xB,0)}, x=0.46cm, y=0.03875cm]
    \foreach \v in {20,40,60,80} \draw[rule] (0,\v) -- (10,\v);
    \foreach \v in {0,20,40,60,80} {
      \draw[tickmark] (0,\v) -- ++(-0.07cm,0);
      \node[ticklabel, anchor=east] at ([xshift=-0.08cm]0,\v) {\v};
    }
    \draw[baseline] (0,0) -- (10,0);
    \draw[baseline] (0,0) -- (0,80);
    \hzDistLongBand{cSlow, opacity=0.20}
    \hzDistMidBand{cMute, opacity=0.20}
    \hzDistLong{cSlow, curve}
    \hzDistMid{cMute, curve}
    \hzDistShort{cFast, curve}
    \node[lbl, anchor=west, inner sep=0pt] at (1.9,74) {return horizon};
    \foreach \t/\c [count=\i] in {{\SI{6.7}{\second}, navigation}/cSlow, {\SI{2.0}{\second}, common setting}/cMute, {\SI{0.4}{\second}, stability}/cFast} {
      \draw[\c, curve] ([yshift={-\i*0.30cm}]1.9,74) -- ++(0.26cm,0);
      \node[lbl, anchor=west, inner sep=0pt] at ([xshift=0.33cm, yshift={-\i*0.30cm}]1.9,74) {\t};
    }
    \foreach \v in {0,2,4,6,8,10} {
      \draw[tickmark] (\v,0) -- ++(0,-0.08cm);
      \node[ticklabel, anchor=north] at ([yshift=-0.08cm]\v,0) {\v};
    }
    \node[lbl, anchor=north] at ([yshift=-0.45cm]5,0) {distance to the goal (m)};
    \node[lbl, rotate=90, anchor=south] at ([xshift=-0.62cm]0,40) {discount weight on the\\coming goal reward (\%)};
  \end{scope}

  \def\xC{14.50}\def\uB{1.3054}
  \node[panel] at ({\xC-1.30},{\hH+1.12}) {(c)\enspace Stability signal over noise};
  \begin{scope}[shift={({\xC+1.30103*\uB},0)}, x=\uB cm, y=1.25cm]
    \foreach \v in {1,2} \draw[rule] (-1.30103,\v) -- (1.38021,\v);
    \foreach \v in {0,1,2} {
      \draw[tickmark] (-1.30103,\v) -- ++(-0.07cm,0);
      \node[ticklabel, anchor=east] at ([xshift=-0.08cm]-1.30103,\v) {\v};
    }
    \hzcritics
    \draw[baseline] (-1.30103,0) -- (1.38021,0);
    \draw[baseline] (-1.30103,0) -- (-1.30103,2.4);
    \hzSnrBand{cFast, opacity=0.20}
    \hzSnr{cFast, curve}
    \fill[cFast] (\lS,\hzSnrShort) circle[radius=2.4pt];
    \filldraw[fill=white, draw=cFast, line width=0.9pt] (\lN,\hzSnrLong) circle[radius=2.0pt];
    \node[lbl, anchor=south east, inner sep=3pt] at (\lS,\hzSnrShort) {\hzSnrShortText};
    \node[lbl, anchor=south west, inner sep=3pt] at (\lN,\hzSnrLong) {\hzSnrLongText};
    \filldraw[fill=white, draw=cMute, line width=0.9pt] (\lC,\hzSnrMid) circle[radius=2.0pt];
    \node[lbl, anchor=north east, inner sep=3pt] at (\lC,\hzSnrMid) {\hzSnrMidText};
    \hzlogticks{-2}{1}{-1.30103}{1.38021}
    \foreach \v/\l in {-1/0.1, \lS/0.4, \lC/2, \lN/6.7, 1.30103/20} {
      \draw[tickmark] (\v,0) -- ++(0,-0.08cm);
      \node[ticklabel, anchor=north] at ([yshift=-0.08cm]\v,0) {\l};
    }
    \node[lbl, anchor=north] at ([yshift=-0.45cm]0.03959,0) {return horizon (s)};
    \node[lbl, rotate=90, anchor=south] at ([xshift=-0.42cm]-1.30103,1.2) {signal-to-noise ratio\\of the stability return};
  \end{scope}
\end{tikzpicture}\par
  \caption{Response time of each reward and its return at each horizon, measured post hoc on rollouts of the trained \ours{} policy in simulation. Panel~(a) shows, on one time axis, the drop in the stability reward after a push of \SI{60}{\newton} for \SI{0.2}{\second}, the delays at which this reward responds to action noise (bar), and the distribution of the time until the goal reward is first paid; curve and distribution are scaled to their peaks. Panel~(b) shows the discount weight on the coming goal reward, i.e., its discounted sum as a share of its undiscounted sum, by the distance to the goal. Panel~(c) shows the signal-to-noise ratio of the stability return by the return horizon: the mean drop of the return caused by the push, over the standard deviation of the return across rollouts that continue from the same state and action. The markers are the stability horizon, the common setting, and the navigation horizon; bands are \SI{95}{\percent} bootstrap confidence intervals.}
  \label{S-fig:horizon}
\end{figure}

\begin{figure}[H]
  \centering
  \input{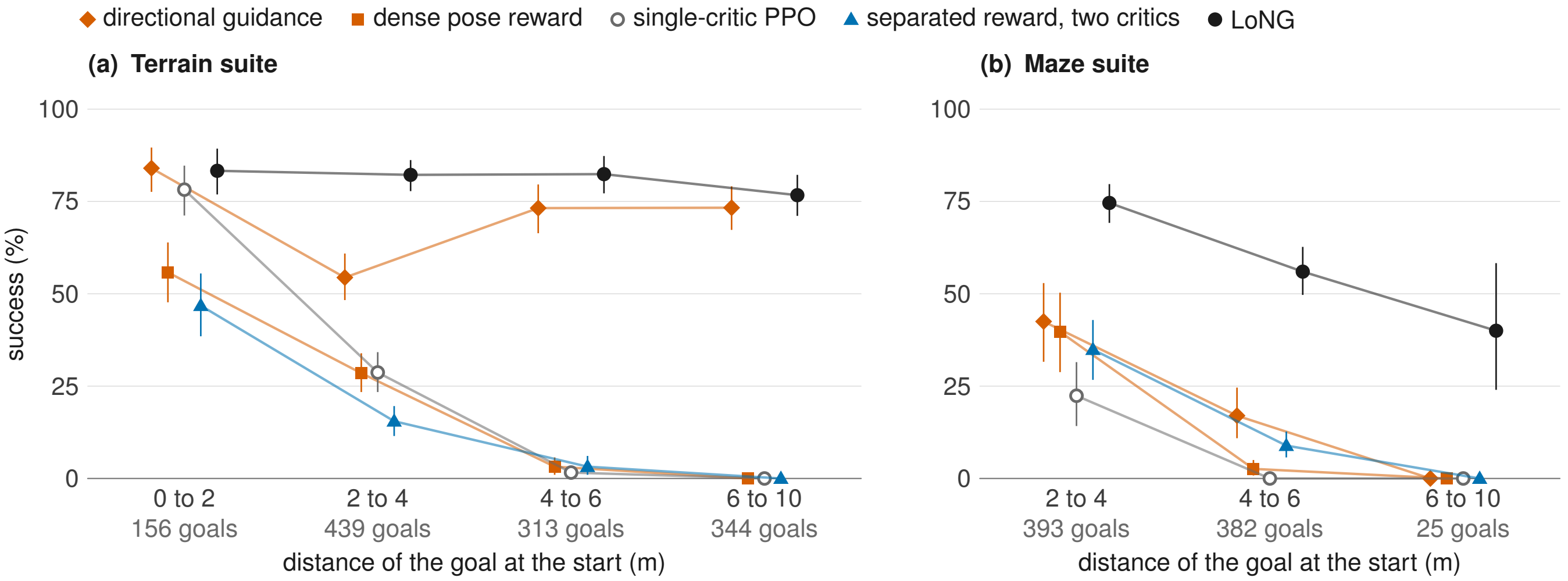}
\newcommand{\dsmark}[4]{%
  \begin{scope}[shift={(#3,#4)}, x=1pt, y=1pt]
    \def\tmp{#1}%
    \def\tst{disc}\ifx\tmp\tst \fill[#2] (0,0) circle[radius=2.3];\fi
    \def\tst{ring}\ifx\tmp\tst \draw[#2, line width=0.9pt, fill=white] (0,0) circle[radius=1.9];\fi
    \def\tst{square}\ifx\tmp\tst \fill[#2] (-1.95,-1.95) rectangle (1.95,1.95);\fi
    \def\tst{triangle}\ifx\tmp\tst \fill[#2] (-2.5,-1.75) -- (2.5,-1.75) -- (0,2.6) -- cycle;\fi
    \def\tst{diamond}\ifx\tmp\tst \fill[#2] (0,-2.75) -- (2.75,0) -- (0,2.75) -- (-2.75,0) -- cycle;\fi
  \end{scope}}
\newcommand{\dspanel}[5]{%
  \ifcsname bd@dist@#5@#1\endcsname
    \edef\bdlist{\csname bd@dist@#5@#1\endcsname}%
    \begin{scope}[shift={(\dsx,0)}, x=\uD cm, y=\uY cm]
      \foreach \p/\v/\lo/\hi [count=\i, remember=\p as \pp, remember=\v as \pv] in \bdlist {
        \ifnum\i>1 \draw[#3, curve, line width=0.8pt, opacity=0.55] ({\pp+#2*\dD},\pv) -- ({\p+#2*\dD},\v); \fi
      }
      \foreach \p/\v/\lo/\hi in \bdlist {
        \draw[#3, line width=0.5pt, line cap=butt] ({\p+#2*\dD},\lo) -- ({\p+#2*\dD},\hi);
        \dsmark{#4}{#3}{{\p+#2*\dD}}{\v}
      }
    \end{scope}
  \fi}
\newcommand{\dsseries}[4]{%
  \def\dsx{\xA}\dspanel{#1}{#2}{#3}{#4}{terrain}%
  \def\dsx{\xB}\dspanel{#1}{#2}{#3}{#4}{mazes}}
\newcommand{\dskey}[4]{%
  \ifcsname bd@dist@terrain@#1\endcsname
    \node[lbl, anchor=west, inner sep=0pt] (dsk) at ([xshift=0.56cm]dskey) {#4};
    \begin{scope}[shift={([xshift=-0.17cm]dsk.west)}] \dsmark{#3}{#2}{0}{0} \end{scope}
    \coordinate (dskey) at (dsk.east);
  \fi}
\newcommand{\dscounts}[1]{%
  \ifcsname bd@distcount@#1\endcsname
    \edef\bdlist{\csname bd@distcount@#1\endcsname}%
    \foreach \p/\n in \bdlist \node[ticklabel, text=cMute, anchor=north] at ({\dsx+\p*\uD},-0.40) {\n\ goals};
  \fi}
\begin{tikzpicture}[tanfig]
  \def\uY{0.042}
  \def\uD{2.2}\def\dD{0.085}
  \def\xA{1.63}\def\xB{9.58}
  \foreach \x/\w in {0.53/8.8, 10.68/6.6} {
    \begin{scope}[shift={(\x,0)}, y=\uY cm]
      \foreach \v in {25,50,75,100} \draw[rule] (0,\v) -- (\w,\v);
      \draw[baseline] (0,0) -- (\w,0);
      \foreach \v in {0,25,50,75,100} \node[ticklabel, anchor=east] at (-0.04,\v) {\v};
    \end{scope}
  }
  \begin{scope}[shift={(0.53,0)}, y=\uY cm]
    \node[lbl, rotate=90, anchor=south] at (-0.62,50) {success (\%)};
  \end{scope}
  \node[panel] at (0.53,4.62) {(a)\enspace Terrain suite};
  \foreach \p/\l in {0/{0 to 2}, 1/{2 to 4}, 2/{4 to 6}, 3/{6 to 10}}
    \node[ticklabel, anchor=north] at ({\xA+\p*\uD},-0.06) {\l};
  \def\dsx{\xA}\dscounts{terrain}
  \node[lbl, anchor=north] at ({\xA+1.5*\uD},-0.78) {distance of the goal at the start (m)};
  \node[panel] at (10.68,4.62) {(b)\enspace Maze suite};
  \foreach \p/\l in {1/{2 to 4}, 2/{4 to 6}, 3/{6 to 10}}
    \node[ticklabel, anchor=north] at ({\xB+\p*\uD},-0.06) {\l};
  \def\dsx{\xB}\dscounts{mazes}
  \node[lbl, anchor=north] at ({\xB+2*\uD},-0.78) {distance of the goal at the start (m)};
  \dsseries{G1}{-2}{cSlow}{diamond}
  \dsseries{G2}{-1}{cSlow}{square}
  \dsseries{M1}{0}{cMute}{ring}
  \dsseries{M2}{1}{cFast}{triangle}
  \dsseries{M3}{2}{cInk}{disc}
  \coordinate (dskey) at (0.14,5.22);
  \dskey{G1}{cSlow}{diamond}{directional guidance}
  \dskey{G2}{cSlow}{square}{dense pose reward}
  \dskey{M1}{cMute}{ring}{single-critic PPO}
  \dskey{M2}{cFast}{triangle}{separated reward, two critics}
  \dskey{M3}{cInk}{disc}{\ours{}}
\end{tikzpicture}\par
  \caption{Success by the straight-line distance of the goal at the start of the episode, for the configurations of \cref{tab:objective}, with \SI{95}{\percent} confidence intervals. The dense pose reward is scored with a heading tolerance of \SI{0.5}{\radian}, the others with \SI{0.1}{\radian}. The maze suite has no goal within \SI{2}{\meter}.}
  \label{S-fig:distance}
\end{figure}

A post hoc analysis measures the response times that motivate the two horizons (\cref{sec:objective}), and its results agree with these outcomes (\cref{S-fig:horizon}).
After training, we record rollouts of the \ours{} policy on the terrain suite in simulation and compute the discounted return of each reward at each horizon.
The stability reward responds to action noise within \SI{0.6}{\second}, and after a push starts, it drops most between \SI{0.2}{\second} and \SI{0.6}{\second} and recovers within \SI{2}{\second}.
The goal reward arrives later: from a control step on the way to a goal, a median of \SI{5.8}{\second} passes until it is first paid (\cref{S-fig:horizon}(a)).
A short horizon therefore discounts the goal reward to almost nothing.
Over the steps before the goal, the discount weight on the coming goal reward averages \SI{0.3}{\percent} at the stability horizon, \SI{7}{\percent} at the common setting, and \SI{31}{\percent} at the navigation horizon.
Beyond \SI{6}{\meter} from the goal, it averages \SI{0.04}{\percent}, \SI{0.7}{\percent}, and \SI{10}{\percent} (\cref{S-fig:horizon}(b)).
Success by goal distance on the terrain suite is in line with these weights.
With the stability critic at its horizon and the navigation critic at the common setting, success drops from \res{N99}{terrain}{d02}\,\% on goals within \SI{2}{\meter} to \res{N99}{terrain}{d610}\,\% on those beyond \SI{6}{\meter}.
With the navigation critic at the navigation horizon, as in \ours{}, success stays between \res{M3}{terrain}{d610}\,\% and \res{M3}{terrain}{d02}\,\% at every distance (\cref{S-fig:distance}(a)).
Over all steps before the goal, the discount weight on the goal reward is \SI{0.7}{\percent} with the decay $\gamma\lambda$ of the advantage trace of the navigation critic (\cref{S-sec:eval_details}), against \SI{31}{\percent} with $\gamma$.

A long horizon, in turn, adds the variance of long returns to the stability return.
The signal-to-noise ratio of this return peaks near the stability horizon, where the push changes the return by $1.6$ standard deviations.
The ratio drops to $0.78$ at the common setting and $0.24$ at the navigation horizon (\cref{S-fig:horizon}(c)), where the standard deviation of the return is $12$ times that at the stability horizon.
The failure rates on the terrain suite are in line with this drop (\cref{S-tab:horizons}).
With the navigation critic at the common setting, moving the stability critic from the stability horizon to the common setting raises failure from \res{N99}{terrain}{fail}\,\% to \res{M2}{terrain}{fail}\,\%.

\begin{figure}[H]
  \centering
  \input{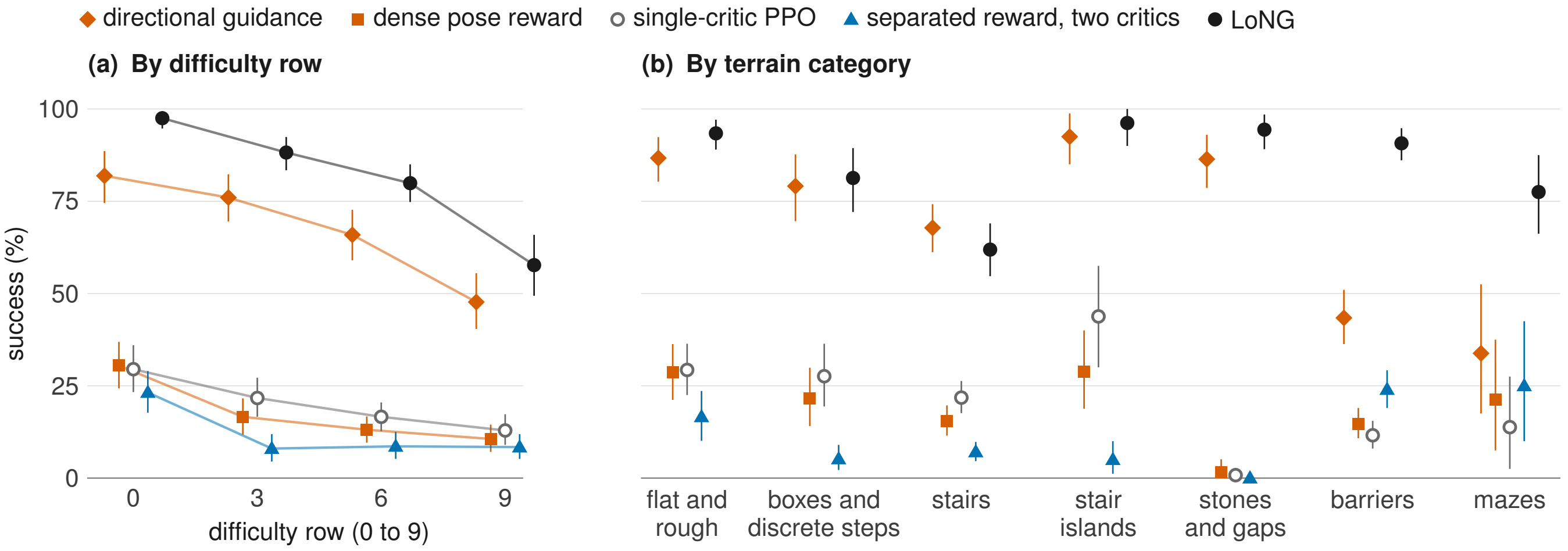}
\providecommand{\bdcontent}{%
  \bdseries{G1}{-2}{cSlow}{diamond}
  \bdseries{G2}{-1}{cSlow}{square}
  \bdseries{M1}{0}{cMute}{ring}
  \bdseries{M2}{1}{cFast}{triangle}
  \bdseries{M3}{2}{cInk}{disc}
  \coordinate (bdkey) at (0.14,5.22);
  \bdkey{G1}{cSlow}{diamond}{directional guidance}
  \bdkey{G2}{cSlow}{square}{dense pose reward}
  \bdkey{M1}{cMute}{ring}{single-critic PPO}
  \bdkey{M2}{cFast}{triangle}{separated reward, two critics}
  \bdkey{M3}{cInk}{disc}{\ours{}}}
\newcommand{\bdmark}[4]{%
  \begin{scope}[shift={(#3,#4)}, x=1pt, y=1pt]
    \def\tmp{#1}%
    \def\tst{disc}\ifx\tmp\tst \fill[#2] (0,0) circle[radius=2.3];\fi
    \def\tst{ring}\ifx\tmp\tst \draw[#2, line width=0.9pt, fill=white] (0,0) circle[radius=1.9];\fi
    \def\tst{square}\ifx\tmp\tst \fill[#2] (-1.95,-1.95) rectangle (1.95,1.95);\fi
    \def\tst{triangle}\ifx\tmp\tst \fill[#2] (-2.5,-1.75) -- (2.5,-1.75) -- (0,2.6) -- cycle;\fi
    \def\tst{diamond}\ifx\tmp\tst \fill[#2] (0,-2.75) -- (2.75,0) -- (0,2.75) -- (-2.75,0) -- cycle;\fi
    \def\tst{cross}\ifx\tmp\tst \draw[#2, line width=1.1pt, line cap=butt] (-2,-2) -- (2,2) (-2,2) -- (2,-2);\fi
  \end{scope}}
\newcommand{\bdseries}[4]{%
  \ifcsname bd@level@#1\endcsname
    \edef\bdlist{\csname bd@level@#1\endcsname}%
    \begin{scope}[shift={(\xA,0)}, x=\uA cm, y=\uY cm]
      \foreach \p/\v/\lo/\hi [count=\i, remember=\p as \pp, remember=\v as \pv] in \bdlist {
        \ifnum\i>1 \draw[#3, curve, line width=0.8pt, opacity=0.55] ({\pp+#2*\dA},\pv) -- ({\p+#2*\dA},\v); \fi
      }
      \foreach \p/\v/\lo/\hi in \bdlist {
        \draw[#3, line width=0.5pt, line cap=butt] ({\p+#2*\dA},\lo) -- ({\p+#2*\dA},\hi);
        \bdmark{#4}{#3}{{\p+#2*\dA}}{\v}
      }
    \end{scope}
    \edef\bdlist{\csname bd@cat@#1\endcsname}%
    \begin{scope}[shift={(\xB,0)}, x=\uB cm, y=\uY cm]
      \foreach \p/\v/\lo/\hi in \bdlist {
        \draw[#3, line width=0.5pt, line cap=butt] ({\p+#2*\dB},\lo) -- ({\p+#2*\dB},\hi);
        \bdmark{#4}{#3}{{\p+#2*\dB}}{\v}
      }
    \end{scope}
  \fi}
\newcommand{\bdkey}[4]{%
  \ifcsname bd@level@#1\endcsname
    \node[lbl, anchor=west, inner sep=0pt] (bdk) at ([xshift=0.56cm]bdkey) {#4};
    \begin{scope}[shift={([xshift=-0.17cm]bdk.west)}] \bdmark{#3}{#2}{0}{0} \end{scope}
    \coordinate (bdkey) at (bdk.east);
  \fi}
\begin{tikzpicture}[tanfig]
  \def\uY{0.042}
  \def\xA{1.05}\def\uA{0.47}\def\dA{0.35}
  \def\xB{7.35}\def\uB{1.56}\def\dB{0.105}
  \foreach \x/\w in {\xA/4.95, \xB/10.45} {
    \begin{scope}[shift={(\x-0.52,0)}, y=\uY cm]
      \foreach \v in {25,50,75,100} \draw[rule] (0,\v) -- (\w,\v);
      \draw[baseline] (0,0) -- (\w,0);
    \end{scope}
  }
  \begin{scope}[shift={(\xA-0.52,0)}, y=\uY cm]
    \foreach \v in {0,25,50,75,100} \node[ticklabel, anchor=east] at (-0.04,\v) {\v};
    \node[lbl, rotate=90, anchor=south] at (-0.62,50) {success (\%)};
  \end{scope}
  \node[panel] at (\xA-0.52,4.62) {(a)\enspace By difficulty row};
  \begin{scope}[shift={(\xA,0)}, x=\uA cm]
    \foreach \p in {0, 3, 6, 9} \node[ticklabel, anchor=north] at (\p,-0.06) {\p};
    \node[lbl, anchor=north] at (4.5,-0.44) {difficulty row (0 to 9)};
  \end{scope}
  \node[panel] at (\xB-0.52,4.62) {(b)\enspace By terrain category};
  \begin{scope}[shift={(\xB,0)}, x=\uB cm]
    \foreach \p/\l in {0/{flat and\\rough}, 1/{boxes and\\discrete steps}, 2/{stairs}, 3/{stair\\islands},
                       4/{stones\\and gaps}, 5/{barriers}, 6/{mazes}}
      \node[ticklabel, anchor=north, align=center] at (\p,-0.06) {\strut\l};
  \end{scope}
  \bdcontent
\end{tikzpicture}\par
  \caption{Success on the terrain suite by difficulty row and by terrain category, for the configurations of \cref{tab:objective}, with \SI{95}{\percent} confidence intervals. The dense pose reward is scored with a heading tolerance of \SI{0.5}{\radian}, the others with \SI{0.1}{\radian}.}
  \label{S-fig:breakdown}
\end{figure}

\Cref{S-tab:paired,S-tab:paired_terrain} list the paired difference of every policy of \cref{tab:objective,tab:active,tab:alternatives} from \ours{}, and \cref{S-fig:breakdown,S-fig:distance} resolve the success rates of the objective comparison (\cref{tab:objective}) by difficulty row, terrain category, and goal distance.

\begin{table}[H]
  \centering
  \caption{Paired Differences From the Reference System: Objectives and Navigation Rewards}
  \label{S-tab:paired}
  \newcommand{\pdiff}[3]{\ifcsname res@#1@#2@d#3\endcsname\res{#1}{#2}{d#3}\ [\res{#1}{#2}{d#3lo}, \res{#1}{#2}{d#3hi}]\else\tbd\fi}
  \newcommand{\prow}[2]{#1 & \pdiff{#2}{terrain}{succ} & \pdiff{#2}{terrain}{fail} & \pdiff{#2}{mazes}{succ} & \pdiff{#2}{mazes}{fail} \\}
  \small
  \begin{threeparttable}
  \begin{tabularx}{\textwidth}{@{}Xcccc@{}}
    \toprule
    & \multicolumn{2}{c}{Terrain suite} & \multicolumn{2}{c}{Maze suite} \\
    \cmidrule(lr){2-3}\cmidrule(l){4-5}
    Configuration (\cref{tab:objective}) & Success $\uparrow$ & Failure $\downarrow$ & Success $\uparrow$ & Failure $\downarrow$ \\
    \midrule
    \prow{Directional guidance}{G1}
    \prow{Dense pose reward\tablemark{a}}{G2}
    \prow{Single-critic PPO}{M1}
    \prow{Separated reward, two critics}{M2}
    \bottomrule
  \end{tabularx}
  \tablenote{Success and physical-failure rates minus those of \ours{} on the same walking goals, in percentage points, with \SI{95}{\percent} confidence intervals in brackets. \tablemark{a}Scored with a heading tolerance of \SI{0.5}{\radian}, \ours{} with \SI{0.1}{\radian} (\cref{S-sec:eval_details}).}
  \end{threeparttable}
\end{table}

\begin{table}[H]
  \centering
  \caption{Paired Differences From the Reference System: Perception and Design Alternatives}
  \label{S-tab:paired_terrain}
  \newcommand{\pdiff}[3]{\ifcsname res@#1@#2@d#3\endcsname\res{#1}{#2}{d#3}\ [\res{#1}{#2}{d#3lo}, \res{#1}{#2}{d#3hi}]\else\tbd\fi}
  \newcommand{\prow}[2]{#1 & \pdiff{#2}{terrain}{succ} & \pdiff{#2}{terrain}{fail} \\}
  \small
  \begin{threeparttable}
  \begin{tabularx}{0.62\textwidth}{@{}Xcc@{}}
    \toprule
    Policy & Success $\uparrow$ & Failure $\downarrow$ \\
    \midrule
    \multicolumn{3}{@{}l}{\emph{Gaze control and depth representation} (\cref{tab:active})} \\
    \prow{Full image, fixed gaze}{P1}
    \prow{Full image, learned gaze w/o prior}{P2N}
    \prow{Full image, learned gaze w/ prior}{P2}
    \prow{Reprojected, fixed gaze}{P3}
    \prow{Reprojected, learned gaze w/o prior}{M3N}
    \midrule
    \multicolumn{3}{@{}l}{\emph{Design alternatives} (\cref{tab:alternatives})} \\
    \prow{$-$ terrain reconstruction}{R0}
    \prow{$-$ SRU (LSTM in its place)}{LSTM}
    \prow{+ two-clock memory}{TwoClock}
    \prow{+ stability-priority projection}{M4}
    \bottomrule
  \end{tabularx}
  \tablenote{Success and physical-failure rates minus those of \ours{} on the same walking goals of the terrain suite, in percentage points, with \SI{95}{\percent} confidence intervals in brackets.}
  \end{threeparttable}
\end{table}

\section{Reward Terms}
\label{S-sec:rewards}

\Cref{S-tab:rewards} lists the reward terms by channel.
The gate of the position kernels opens on arrival within $\varepsilon_p$ and otherwise during the last $T_{\mathrm{hold}}$ of the time budget, where $T_{\mathrm{hold}}\sim\mathcal{U}(\SI{1}{\second},\SI{5}{\second})$ is the hold at the goal (\cref{S-sec:goal_details}).
The navigation channel carries the same two action regularizers as the stability channel, at its own weights, so that the navigation return also penalizes abrupt actions.

\begin{table}[ht]
  \centering
  \caption{Reward Terms and Weights}
  \label{S-tab:rewards}
  \small
  \begin{threeparttable}
  \begin{tabular}{@{}>{\raggedright\arraybackslash}p{3.0cm}p{13.4cm}@{}}
    \toprule
    Group & Terms (weight) \\
    \midrule
    \multicolumn{2}{@{}l}{\emph{Navigation channel}} \\
    Goal position & broad kernel of goal distance, $s=\SI{2.5}{\meter}$ ($0.5$); sharp kernel, $s=\SI{0.25}{\meter}$ ($10$) \\
    Goal heading & broad kernel of heading error, $s=\SI{1.5}{\radian}$ ($0.25$); sharp kernel, $s=\SI{0.1}{\radian}$ ($7.5$); turning toward the goal heading after arrival ($2.0$) \\
    At goal & standing still ($2.0$) \\
    Gaze, yaw term & deviation of the neck yaw from the gaze target ($-5.0$; five times this weight in the initial phase, when the target is straight ahead) \\
    Regularization & second difference of the action ($-0.05$); action magnitude ($-0.005$) \\
    Failure & physical failure ($-100$) \\
    \midrule
    \multicolumn{2}{@{}l}{\emph{Stability channel}} \\
    Gait and contact & swing duration in \SIrange{0.20}{0.30}{\second} ($+0.2$); excess step frequency ($-0.1$); flight phase ($-1$); foot slip ($-0.5$); torsional slip ($-0.04\!\to\!-0.2$); crossing of the feet ($-3$); low swing clearance ($-0.5$); stubbing ($-0.1\!\to\!-1$); contact force ($-0.0625\!\to\!-1.25$); peak force ($-0.1\!\to\!-0.5$); loading rate ($-0.05$); foot placement near edges ($-1\!\to\!-10$); self-contact of the feet ($-2$); knee and other undesired contacts ($-1$ each) \\
    Body motion & torso tilt ($-3$); linear momentum ($-0.01\!\to\!-0.1$); angular momentum ($-0.25\!\to\!-2.5$); yaw momentum rate ($-0.5\!\to\!-5$); kinetic energy ($-0.25$); velocity beyond the envelope ($0\!\to\!-0.25$); lateral ($-1$) and backward ($-0.5$) motion \\
    Actuation & torque ($-0.1$); joint velocity ($-1.25\!\times\!10^{-4}$); mechanical power ($-0.025$); velocity near the motor limit ($-1.25\!\times\!10^{-4}$); ankle torque ($-0.25$); joint position limits ($-5$); ankle linkage travel ($-40$); ankle end-stop load ($-1$) \\
    Posture and smoothness & deviation from nominal posture ($-1$, per-joint weights); gated posture terms for hip yaw ($-0.25$), hip roll ($-0.5$), hip pitch ($-0.025$), knee ($-0.025$), and shoulder pitch ($-0.5$); action magnitude ($-0.005$); second difference of the action ($-0.01$); waist motion ($-0.002$); joint motion at the goal ($-0.0025\!\to\!-0.005$); nominal posture at the goal ($-0.05\!\to\!-0.5$) \\
    Gaze, pitch and smoothness terms & pitch deviation from the gravity-referenced default pose ($-2.0$); for smoothness, neck yaw velocity and rate of change of the camera depression angle ($-0.05$) and second difference of the neck command ($-0.05$) \\
    Failure & physical failure ($-50$) \\
    \bottomrule
  \end{tabular}
  \tablenote{Each term is multiplied by its weight and by the control period. The goal kernels are the kernel $\kappa$ of \cref{eq:goal_reward} with the stated scale $s$. An arrow marks a weight that follows a schedule during training.}
  \end{threeparttable}
\end{table}

\section{Reprojection Coverage in the Illustrative Scene}
\label{S-sec:projection_analysis}

A head turn changes which cells of the height grid are observed, not where the terrain lies in it (\cref{sec:perception}).
In the simulated scene of \cref{fig:perception}, where the two views, \SI{30}{\degree} apart, both measure the terrain, the heights agree within \SI{2}{\centi\meter} in $411$ of $447$ cells; the others lie at step edges.
Within the target range of the gaze prior, $\pm\SI{46}{\degree}$, one frame observes \SIrange{44}{53}{\percent} of the grid: a head turn shifts the observed part of the grid to that side (\cref{sec:exp_active}).

\section{Terrain Dimensions and Placement Rules}
\label{S-sec:terrain_details}

The tiles (\cref{fig:terrain}) are drawn from the following families: pyramid and ledge stairs (rise up to \SI{30}{\centi\meter}) and open-riser stairs (up to \SI{20}{\centi\meter}), each ascending and descending, stair islands, random boxes, discrete steps, rough ground at two scales, stepping stones (stones of about \SI{20}{\centi\meter} with gaps of \SIrange{10}{14}{\centi\meter}), gaps (\SIrange{14}{30}{\centi\meter}), and flat ground; five further columns are flat tiles with one barrier each, a V, a U, an L, or a pair of staggered walls, and ten are maze courses.
The ten rows of the ground form a curriculum: after each walking episode, the environment moves to a harder row if the robot reached the goal position and to an easier one after a physical failure or the expiry of the time budget.
Obstacles are superimposed on the stairs, the boxes, the discrete steps, the rough ground, and the stair islands: nominally one to three pillars or thin poles and up to two walls, a third of which are replaced by open rails.
Thin poles and open rails return little depth to the camera.
The flat ground carries the same obstacles with longer walls, and one to three pits.
On the harder rows, pits and other obstacles are also superimposed around stair islands and beside barriers, where they leave free the start, the goal, and the checked route, i.e., the collision-free route computed when the tile is generated (\cref{sec:terrain}).
Stepping stones and gaps have no obstacles.
Barriers also appear on some tiles of the other families, where a route around them exists.

A maze tile has $4\times4$ cells of \SI{2}{\meter}.
Over the first five difficulty rows, the start and the goal move farther apart and most loops of the maze are closed, so that the shortest route grows from \SI{3}{\meter} to \SI{9}{\meter} on average.
From the fourth row on, some of the routes lead away from the goal at least twice and are up to \SI{16}{\meter} long.
Hazards such as pillars, pits, and rough patches are superimposed on the corridors, and some of the interior walls are open rails.

For a barrier or a maze, the time budget follows the length of the checked route instead of the straight-line distance, with a factor of $1.5$ and $2.5$, respectively, plus an allowance for turning and settling; the longer maze routes extend the episode limit of \SI{40}{\second} to at most \SI{60}{\second}.

\section{Sensor and Actuator Models and Randomization}
\label{S-sec:dr}

For direct transfer to the robot, the simulation models its sensors and actuators and randomizes dynamics, actuation, and sensing~\cite{tobin2017domain,peng2018sim} within the ranges of \cref{S-tab:dr}.
Body joints are modeled as DC motors with torque--speed saturation, the ankle through a closed-form model of its parallel linkage, and the neck servos by a model identified from recordings of the hardware.
The simulated camera has the nominal intrinsics of the stereo camera on the robot, randomized per environment (\cref{S-tab:dr}), and ray-casts against the terrain and the robot's own body, so that self-occlusion is present in training.
The camera pose used for the reprojection is perturbed consistently with proprioception, by an extrinsic calibration error, noise and bias of the neck encoders, a one-step synchronization lag, and an attitude error shared with the gravity observation.

\begin{table}[ht]
  \centering
  \caption{Randomization of Dynamics, Actuation, and Sensing}
  \label{S-tab:dr}
  \small
  \begin{threeparttable}
  \begin{tabular}{@{}p{4.6cm}p{11.8cm}@{}}
    \toprule
    Quantity & Range \\
    \midrule
    Foot friction & static $0.4$--$1.2$, dynamic $0.35$--$1.0$ \\
    Torso mass / leg link mass & $\times[0.85,1.2]$ / $\times[0.9,1.1]$ \\
    Torso center of mass & $\pm5$, $\pm4$, $\pm3$\,cm ($x$, $y$, $z$) \\
    Joint gains & $\times[0.85,1.15]$ \\
    Joint armature & body $\times[0.9,1.1]$, neck $\times[0.9,1.2]$ \\
    Joint friction & randomized static, dynamic, and viscous components \\
    Encoder offset & legs $\pm0.02$, waist $\pm0.015$, arms $\pm0.03$, neck $\pm0.015$\,rad \\
    Ankle linkage & motor torque and speed $\times[0.85,1.05]$ \\
    Gravity & $\times[0.9,1.1]$; ramped up from $0.2\,g$ over the first $1000$ updates \\
    Initial state & position $\pm\SI{0.25}{\meter}$, any heading; joint positions $\times[0.8,1.2]$ \\
    Pushes on the torso\tablemark{a} & up to \SI{60}{\newton} (occasionally \SI{75}{\newton}) for \SIrange{0.1}{0.2}{\second}, every \SIrange{4}{8}{\second} \\
    Other disturbances\tablemark{a} & wind on the torso ($\pm\SI{2}{\newton}$ sinusoidal, $\pm\SI{3}{\newton}$ gusts); on one to three links of the legs and wrists, forces of $\pm\SI{5}{\newton}$ and torques of $\pm\SI{1}{\newton\meter}$ (legs) or $\pm\SI{0.5}{\newton\meter}$ (wrists) for \SIrange{0.1}{0.2}{\second}, every \SIrange{3}{10}{\second} \\
    Action delay & \SIrange{0}{10}{\milli\second}; neck servos a further \SIrange{5}{15}{\milli\second} \\
    Proprioception delay & \SIrange{0}{20}{\milli\second} per channel \\
    Depth delay & \SIrange{0}{60}{\milli\second} \\
    Velocity estimate & linear: noise $0.1$, bias $\pm0.03$\,m/s; angular: noise $0.04$, bias $\pm0.02$\,rad/s \\
    Attitude estimate & noise $0.01$\,rad; per-episode tilt $\pm0.05$\,rad; drift $0.01$\,rad with a time constant of \SI{5}{\second}; additional measurement noise $0.03$ on the gravity observation \\
    Joint position / velocity & noise $0.01$\,rad / $0.29$\,rad/s \\
    Camera intrinsics (per environment) & focal length $\pm\SI{5}{\percent}$; principal point $\pm1$\,pixel\tablemark{b} \\
    Camera mounting (per episode) & within $\pm\SI{1}{\centi\meter}$, $\pm\SI{1.5}{\degree}$ per axis \\
    Assumed camera pose (actor) & bias $\pm\SI{1}{\centi\meter}$, $\pm\SI{1.5}{\degree}$ per axis; one-step lag \\
    Goal observation & with probability $0.1$ per step: offset $\pm\SI{0.5}{\meter}$ per axis, rotation $\pm\SI{0.1}{\radian}$, and an independent offset of $\pm\SI{0.1}{\radian}$ on the final heading \\
    \bottomrule
  \end{tabular}
  \tablenote{Noise values are standard deviations; ranges marked $\pm$ are bounds. \tablemark{a}Active in \SI{80}{\percent} of the episodes, wind in half of these. \tablemark{b}Of the $64\times40$ depth image.}
  \end{threeparttable}
\end{table}

\begin{figure}[ht]
  \centering
  \input{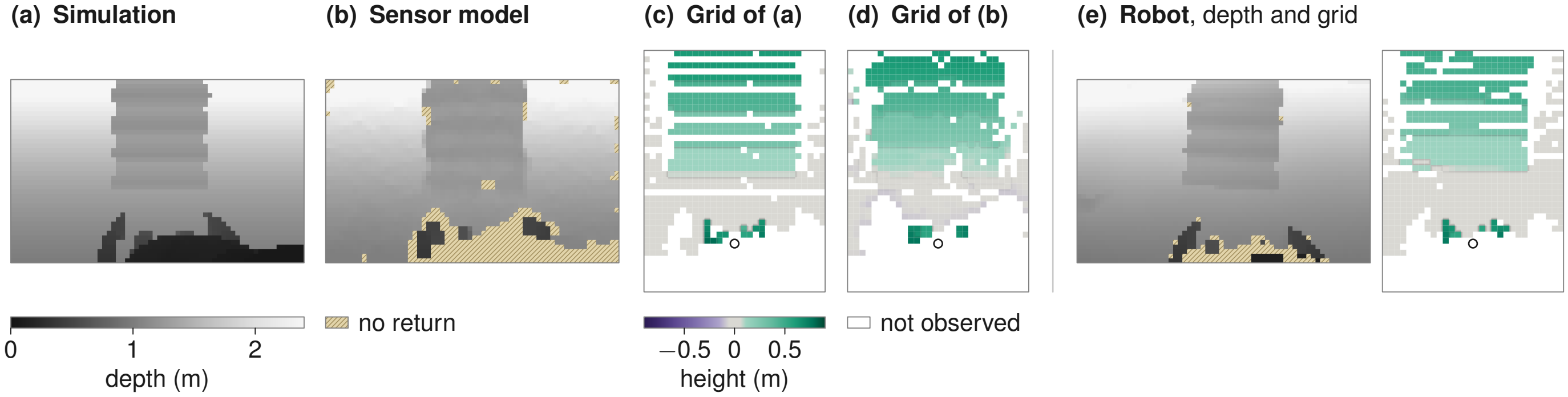}\par
  \caption{Stereo noise model: the simulated depth frame of \cref{fig:perception} with straight gaze, before~(a) and after~(b) the model is applied, and the height grids reprojected from the two~(c,~d), forward up, with heights relative to the plane \SI{1}{\meter} below the torso (circle). Panel~(e) shows a frame recorded on the robot in front of a wooden staircase, with its height grid.}
  \label{S-fig:noise}
\end{figure}

The stereo noise model acts on disparity rather than on depth, so that the depth error grows with the square of the depth, as for a real stereo sensor~\cite{gallup2008variable}.
The perturbation is the sum of
(i)~a per-episode calibration bias of up to $0.02$\,pixel with a slow drift;
(ii)~a spatially smooth, temporally correlated field with a standard deviation of up to $0.05$\,pixel;
(iii)~patches that are invalidated or displaced by up to $0.15$\,pixel, some of which persist over seconds;
(iv)~widening of foreground surfaces at depth discontinuities~\cite{scharstein2002taxonomy};
(v)~per-frame matching dropouts; and
(vi)~quantization to $1/32$\,pixel.
\Cref{S-fig:noise} shows the effect of the model on one frame, next to a frame recorded on the robot; in this frame, the noise changes the height of $152$ of the $476$ cells observed in both grids by more than \SI{2}{\centi\meter}.
To ease the early phase of training, \SI{80}{\percent} of the environments initially receive noise-free depth, and in these the ground-truth grid replaces the reprojected one; the noise-free share is then reduced to \SI{25}{\percent} and the ground-truth share to about \SI{6}{\percent} of all environments.

\section{Measurements of the Hardware Experiments}
\label{S-sec:real_details}
This section gives the measurements behind the figures of \cref{sec:exp_real}.
\Cref{S-tab:robot_goals} lists the outcome of the goals commanded at the three sites: of $85$ goals, $77$ ended with a pose capture.
On the stairs (\cref{fig:real}), the four consecutive goals were \SIrange{9.1}{19.9}{\meter} away, and the pitch swing averaged \SI{1.2}{\degree} for the camera and \SI{1.8}{\degree} for the torso.
On the obstacle course (\cref{fig:course}), the gap between the crates is about \SI{0.4}{\meter} wide; in the crossing of \cref{fig:course}(d), the robot stepped across it in one step of \SI{0.81}{\meter}, whereas its other steps on the platform were at most \SI{0.38}{\meter} long.
The stepping stones (\cref{fig:stones}) are six wooden blocks, each \SI{0.20}{\meter} square, between two platforms \SI{1.2}{\meter} apart; the sole of the robot is \SI{0.21}{\meter} long, and a safety line was attached to the robot for this crossing.
On the office floor, the robot reached six goals beyond \SI{20}{\meter}, \SIrange{21.6}{24.0}{\meter} away; on the run of \cref{fig:office}, it arrived at the goal position, \SI{23.7}{\meter} away, after \SI{42}{\second} on a path of \SI{27.1}{\meter}, on which obstacles at least \SI{0.55}{\meter} high came within \SI{0.28}{\meter} of the mid-plane of its body.
Beside the chair of \cref{fig:arm}, whose back came within \SI{0.22}{\meter} of the mid-plane, the left hand came in to \SI{0.19}{\meter} from it, below its range of \SIrange{0.24}{0.31}{\meter} in free walking, whereas the right hand kept its swing.

\begin{table}[ht]
  \centering
  \caption{Outcome of the Goals Commanded at the Three Sites}
  \label{S-tab:robot_goals}
  \small
  \begin{threeparttable}
  \begin{tabularx}{0.8\textwidth}{@{}Xcccc@{}}
    \toprule
    Site & Goals & Pose capture & Stalled & Emergency stop \\
    \midrule
    Campus area with stairs (\cref{fig:real}) & $28$ & $26$ & $0$ & $2$ \\
    Obstacle course (\cref{fig:course}) & $23$ & $17$ & $4$ & $2$ \\
    Office floor (\cref{fig:office}) & $34$ & $34$ & $0$ & $0$ \\
    \midrule
    All & $85$ & $77$ & $4$ & $4$ \\
    \bottomrule
  \end{tabularx}
  \tablenote{Pose capture: the pose capture of \cref{eq:pose_capture} while the goal was commanded; on the robot, no time budget applies. Stalled: the robot stood still farther than \SI{0.5}{\meter} from the goal until the operator ended the goal. Emergency stop: a fall or a stop by the operator.}
  \end{threeparttable}
\end{table}

\section{Arm Motion in Narrow Openings}
\label{S-sec:arm_passage}
\begin{figure}[ht]
  \centering
  \input{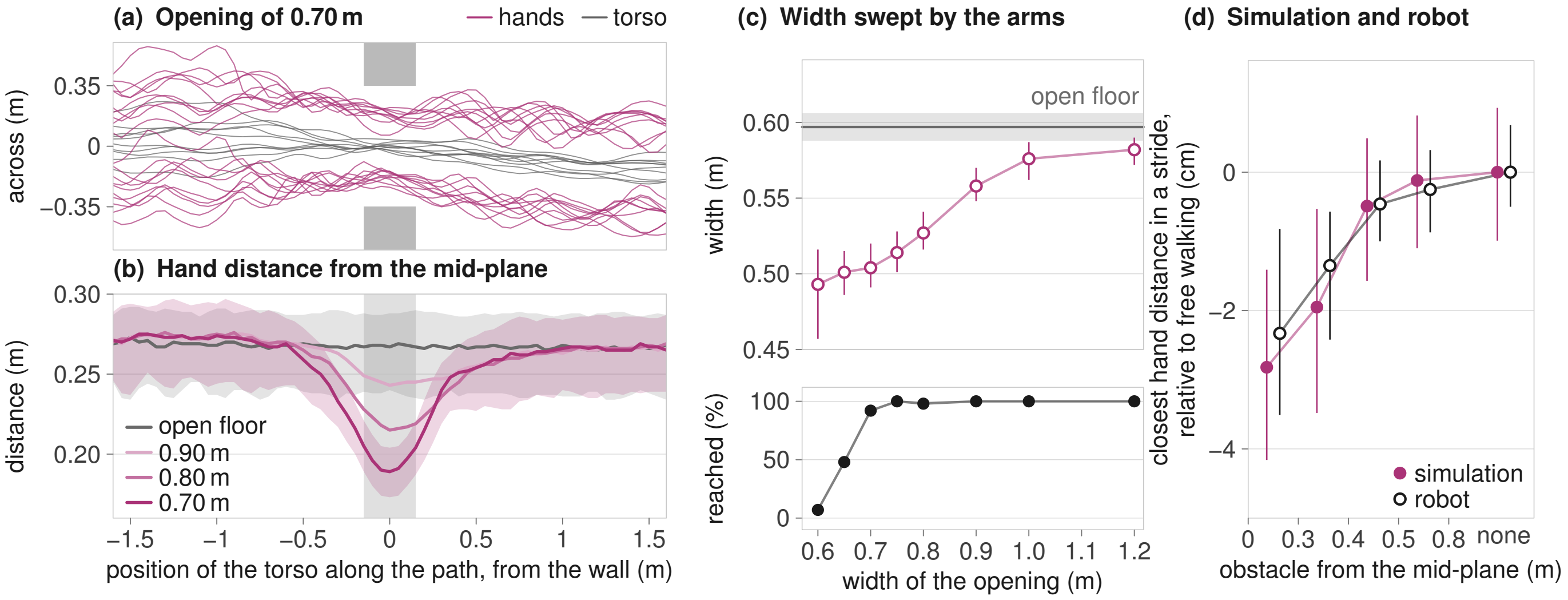}
\begin{tikzpicture}[tanfig]
  \definecolor{cHand}{HTML}{AA3377}
  \colorlet{cWall}{cInk!30}
  \def\uX{2.0}
  \def\xA{1.05}
  \def\yA{3.10}
  \def\hA{1.2*\uX}
  \def\uM{18.5}
  \def\hB{2.59}
  \def\mB{0.16}
  \pgfmathsetmacro{\xM}{\xA+1.6*\uX}
  \pgfmathsetmacro{\yT}{\yA+\hA+0.20}

  \node[panel] at (\xA,\yT) {(a)\enspace Opening of \SI{0.70}{\meter}};
  \foreach \t/\c/\o in {hands/cHand/2.30, torso/cInk!70/0.97} {
    \draw[\c, line width=0.7pt] ([yshift=0.09cm]{\xA+3.2*\uX-\o},\yT) -- ++(0.28,0);
    \node[lbl, anchor=base west, inner sep=0pt] at ({\xA+3.2*\uX-\o+0.35},\yT) {\t};
  }
  \begin{scope}[shift={(\xM,{\yA+0.5*\hA})}, x=\uX cm, y=\uX cm]
    \foreach \l/\r/\d in \passPlanEdges {
      \fill[cWall] (-\d/2,\l) rectangle (\d/2,0.6);
      \fill[cWall] (-\d/2,-\r) rectangle (\d/2,-0.6);
    }
    \begin{scope}
      \clip (-1.6,-0.6) rectangle (1.6,0.6);
      \passPathsTorso{cInk!70, line width=0.35pt, opacity=0.7}
      \passPathsLeft{cHand, line width=0.4pt, opacity=0.7}
      \passPathsRight{cHand, line width=0.4pt, opacity=0.7}
    \end{scope}
    \draw[cRule, line width=0.3pt] (-1.6,-0.6) rectangle (1.6,0.6);
    \foreach \v/\l in {-0.35/\textminus 0.35, 0/0, 0.35/0.35} {
      \draw[tickmark] (-1.6,\v) -- ++(-0.07cm,0);
      \node[ticklabel, anchor=east] at ([xshift=-0.08cm]-1.6,\v) {\l};
    }
    \node[lbl, rotate=90, anchor=south] at ([xshift=-0.92cm]-1.6,0) {across (m)};
  \end{scope}

  \node[panel] at (\xA,{\hB+0.20}) {(b)\enspace Hand distance from the mid-plane};
  \begin{scope}[shift={(\xM,{-\mB*\uM})}, x=\uX cm, y=\uM cm]
    \foreach \l/\r/\d in \passPlanEdges \fill[cWall, opacity=0.45] (-\d/2,\mB) rectangle (\d/2,{\mB+\hB/\uM});
    \foreach \v in {0.20,0.25,0.30} \draw[rule] (-1.6,\v) -- (1.6,\v);
    \begin{scope}
      \clip (-1.6,\mB) rectangle (1.6,{\mB+\hB/\uM});
      \passBandOpen{cMute, opacity=0.18}
      \passBandSeventy{cHand, opacity=0.20}
      \passHandOpen{cMute, curve}
      \passHandNinety{cHand!42, curve}
      \passHandEighty{cHand!70, curve}
      \passHandSeventy{cHand, curve}
    \end{scope}
    \draw[cRule, line width=0.3pt] (-1.6,\mB) rectangle (1.6,{\mB+\hB/\uM});
    \foreach \v in {0.20,0.25,0.30} {
      \draw[tickmark] (-1.6,\v) -- ++(-0.07cm,0);
      \node[ticklabel, anchor=east] at ([xshift=-0.08cm]-1.6,\v) {\v};
    }
    \foreach \v/\l in {-1.5/\textminus 1.5, -1/\textminus 1, -0.5/\textminus 0.5, 0/0, 0.5/0.5, 1/1, 1.5/1.5} {
      \draw[tickmark] (\v,\mB) -- ++(0,-0.07cm);
      \node[ticklabel, anchor=north] at ([yshift=-0.08cm]\v,\mB) {\l};
    }
    \node[lbl, rotate=90, anchor=south] at ([xshift=-0.92cm]-1.6,{\mB+0.5*\hB/\uM}) {distance (m)};
    \node[lbl, anchor=north] at ([yshift=-0.42cm]0,\mB) {position of the torso along the path, from the wall (m)};
    \foreach \t/\c [count=\i from 0] in {open floor/cMute, \SI{0.90}{\meter}/cHand!42, \SI{0.80}{\meter}/cHand!70, \SI{0.70}{\meter}/cHand} {
      \draw[\c, curve] ([yshift={1.05cm-\i*0.29cm}]-1.52,\mB) -- ++(0.28cm,0);
      \node[lbl, anchor=west, inner sep=0pt] at ([xshift=0.36cm, yshift={1.05cm-\i*0.29cm}]-1.52,\mB) {\t};
    }
  \end{scope}

  \def\xC{9.02}
  \def\wC{3.95}
  \def\uW{6.1}
  \def\mW{0.57}
  \def\uS{17.5}
  \def\mS{0.45}
  \def\yC{1.95}
  \def\hC{3.35}
  \def\uP{0.0135}
  \node[panel] at ({\xC-0.75},\yT) {(c)\enspace Width swept by the arms};
  \begin{scope}[shift={({\xC-\mW*\uW},{\yC-\mS*\uS})}, x=\uW cm, y=\uS cm]
    \foreach \v in {0.45,0.50,0.55,0.60} {
      \draw[rule] (\mW,\v) -- ({\mW+\wC/\uW},\v);
      \draw[tickmark] (\mW,\v) -- ++(-0.07cm,0);
      \node[ticklabel, anchor=east] at ([xshift=-0.08cm]\mW,\v) {\v};
    }
    \foreach \a/\b/\m/\c/\d in \passSweepOpen {
      \fill[cMute, opacity=0.18] (\mW,\b) rectangle ({\mW+\wC/\uW},\c);
      \draw[cMute, curve, line width=0.8pt] (\mW,\m) -- ({\mW+\wC/\uW},\m);
      \node[lbl, anchor=south east, inner sep=1.2pt, text=cMute] at ({\mW+\wC/\uW},\c) {open floor};
    }
    \foreach \w/\s/\a/\b/\m/\c/\d/\ok [remember=\w as \pw, remember=\m as \pm, count=\i] in \passSweep {
      \ifnum\i>1 \draw[cHand, curve, line width=0.8pt, opacity=0.55] (\pw,\pm) -- (\w,\m); \fi
    }
    \foreach \w/\s/\a/\b/\m/\c/\d/\ok in \passSweep {
      \draw[cHand, line width=0.5pt, line cap=butt] (\w,\b) -- (\w,\c);
      \filldraw[fill=white, draw=cHand, line width=0.8pt] (\w,\m) circle[radius=1.8pt];
    }
    \draw[cRule, line width=0.3pt] (\mW,\mS) rectangle ({\mW+\wC/\uW},{\mS+\hC/\uS});
    \node[lbl, rotate=90, anchor=south] at ([xshift=-0.80cm]\mW,{\mS+0.5*\hC/\uS}) {width (m)};
  \end{scope}
  \begin{scope}[shift={({\xC-\mW*\uW},0)}, x=\uW cm, y=\uP cm]
    \foreach \v in {0,50,100} {
      \draw[rule] (\mW,\v) -- ({\mW+\wC/\uW},\v);
      \draw[tickmark] (\mW,\v) -- ++(-0.07cm,0);
      \node[ticklabel, anchor=east] at ([xshift=-0.08cm]\mW,\v) {\v};
    }
    \foreach \w/\s/\a/\b/\m/\c/\d/\ok [remember=\w as \pw, remember=\s as \ps, count=\i] in \passSweep {
      \ifnum\i>1 \draw[cInk, curve, line width=0.8pt, opacity=0.55] (\pw,\ps) -- (\w,\s); \fi
    }
    \foreach \w/\s/\a/\b/\m/\c/\d/\ok in \passSweep \fill[cInk] (\w,\s) circle[radius=2.0pt];
    \foreach \v in {0.6,0.7,0.8,0.9,1.0,1.1,1.2} {
      \draw[tickmark] (\v,-10) -- ++(0,-0.07cm);
      \node[ticklabel, anchor=north] at ([yshift=-0.08cm]\v,-10) {\v};
    }
    \draw[cRule, line width=0.3pt] (\mW,-10) rectangle ({\mW+\wC/\uW},112);
    \node[lbl, rotate=90, anchor=south] at ([xshift=-0.80cm]\mW,51) {reached (\%)};
    \node[lbl, anchor=north] at ([yshift=-0.42cm]{\mW+0.5*\wC/\uW},-10) {width of the opening (m)};
  \end{scope}

  \def\xD{14.18}
  \def\uC{0.80}
  \def\mD{-5.0}
  \def\hD{5.29}
  \newcommand{\passBin}[1]{\pgfmathsetmacro{\px}{{0.5,1.5,2.5,3.5,5.1}[#1]}}
  \node[panel] at ({\xD-0.75},\yT) {(d)\enspace Simulation and robot};
  \begin{scope}[shift={(\xD,{-\mD*\uC})}, x=0.58cm, y=\uC cm]
    \foreach \v/\l in {-4/\textminus 4, -2/\textminus 2, 0/0} {
      \draw[rule] (0,\v) -- (5.7,\v);
      \draw[tickmark] (0,\v) -- ++(-0.07cm,0);
      \node[ticklabel, anchor=east] at ([xshift=-0.08cm]0,\v) {\l};
    }
    \foreach \s/\c/\o in {Sim/cHand/-0.13, Robot/cInk/0.13} {
      \edef\rows{\csname passStrides\s\endcsname}
      \foreach \k/\a/\m/\b [remember=\px as \ppx, remember=\m as \pm] in \rows {
        \passBin{\k}
        \ifnum\k>0 \draw[\c, curve, line width=0.8pt, opacity=0.55] ({\ppx+\o},\pm) -- ({\px+\o},\m); \fi
      }
      \foreach \k/\a/\m/\b in \rows {
        \passBin{\k}
        \draw[\c, line width=0.5pt, line cap=butt] ({\px+\o},\a) -- ({\px+\o},\b);
      }
    }
    \foreach \k/\a/\m/\b in \passStridesSim {
      \passBin{\k}
      \fill[cHand] ({\px-0.13},\m) circle[radius=2.1pt];
    }
    \foreach \k/\a/\m/\b in \passStridesRobot {
      \passBin{\k}
      \filldraw[fill=white, draw=cInk, line width=0.8pt] ({\px+0.13},\m) circle[radius=1.8pt];
    }
    \draw[cRule, line width=0.3pt] (0,\mD) rectangle (5.7,{\mD+\hD/\uC});
    \foreach \v/\l in {0/0, 1/0.3, 2/0.4, 3/0.5, 4/0.8} {
      \draw[tickmark] (\v,\mD) -- ++(0,-0.07cm);
      \node[ticklabel, anchor=north] at ([yshift=-0.08cm]\v,\mD) {\l};
    }
    \node[ticklabel, anchor=north] at ([yshift=-0.08cm]5.1,\mD) {none};
    \node[lbl, rotate=90, anchor=south] at ([xshift=-0.50cm]0,{\mD+0.5*\hD/\uC}) {closest hand distance in a stride,\\relative to free walking (cm)};
    \node[lbl, anchor=north] at ([yshift=-0.42cm]2.85,\mD) {obstacle from the mid-plane (m)};
    \fill[cHand] ([xshift=-1.55cm, yshift=0.52cm]5.7,\mD) circle[radius=2.1pt];
    \node[lbl, anchor=west, inner sep=0pt] at ([xshift=-1.39cm, yshift=0.52cm]5.7,\mD) {simulation};
    \filldraw[fill=white, draw=cInk, line width=0.8pt] ([xshift=-1.55cm, yshift=0.22cm]5.7,\mD) circle[radius=1.8pt];
    \node[lbl, anchor=west, inner sep=0pt] at ([xshift=-1.39cm, yshift=0.22cm]5.7,\mD) {robot};
  \end{scope}
\end{tikzpicture}\par
  \caption{Arm motion in narrow openings: in simulation, the policy walks through a wall opening of set width~(a--c), and its strides are compared with those of the robot~(d). Panel~(a) shows ten passes through an opening of \SI{0.70}{\meter} from above, walking to the right, with the wall in gray, as in~(b). Panel~(b) shows the distance of the hands from the mid-plane of the torso along the path. Panel~(c) shows the width that the two arms sweep at the wall and the share of attempts that reach the goal. Panel~(d) shows how close a hand comes to the mid-plane within a stride, by the distance of the nearest obstacle on its side, relative to free walking, i.e., the strides with no obstacle within \SI{0.8}{\meter} in simulation and with none in the height grid on the robot (none). In (b)--(d), distances and widths are medians, and bands and bars span the quartiles.}
  \label{S-fig:passage}
\end{figure}

Because one policy commands every joint, the robot walks through narrow spaces, where its arms give way to obstacles (\cref{sec:exp_real}).
\Cref{fig:arm} shows one instance, beside a chair.
This section shows that the response is systematic, in simulation and on the robot: the nearer an obstacle, the further the arm is drawn in (\cref{S-fig:passage}).

In simulation, the policy walks \SI{5}{\meter} straight to a goal through a wall with an opening of set width, under the conditions of the benchmark (\cref{S-sec:eval_details}).
The wall is \SI{0.3}{\meter} thick and \SI{1.2}{\meter} high, and each width is attempted 320 times, 64 times per held-out seed; the arms are measured in the attempts that walk through the opening.
The policy fits its arms to the opening.
On open floor, the two arms sweep a width of \SI{0.60}{\meter}, measured from the outermost position of the left hand or elbow to that of the right; the narrower the opening, the narrower this sweep, down to about \SI{0.50}{\meter} (\cref{S-fig:passage}(c)).
The response is timed to the wall: at the \SI{0.70}{\meter} opening, the hands come in over the last half meter before it, pass it close to the body, at \SI{0.19}{\meter} from the mid-plane instead of \SI{0.27}{\meter}, and swing out again within half a meter behind it (\cref{S-fig:passage}(a) and~(b)).
The policy thus walks through an opening only \SI{0.10}{\meter} wider than the free sweep of its arms: it reaches the goal in at least \SI{98}{\percent} of the attempts down to a width of \SI{0.75}{\meter} and in \SI{92}{\percent} at \SI{0.70}{\meter}.
The response has a limit: the sweep does not narrow below about \SI{0.50}{\meter}, and the rate falls to \SI{48}{\percent} at \SI{0.65}{\meter} and to \SI{7}{\percent} at \SI{0.60}{\meter}, the width of the free sweep.
The arms are one part of a response of the whole body, for which the same policy also chooses its speed and its route.
Ahead of the \SI{0.70}{\meter} opening, it slows from \SI{0.67}{\meter\per\second} to \SI{0.45}{\meter\per\second}; the slower pace alone does not explain the arms, since on open floor the distance of the hands changes by about \SI{3}{\milli\meter} over walking speeds from \SIrange{0.45}{0.80}{\meter\per\second}.
Where a wall stands on one side only, \SI{0.25}{\meter} from the straight line, it moves over by about \SI{0.33}{\meter} and keeps the full swing of its arms: with free space on one side, it makes way with its route rather than with its arms.

The robot responds in the same graded way (\cref{S-fig:passage}(d)).
For every stride of an arm, from one foremost position of the hand to the next, we take the closest distance of the hand from the mid-plane and the nearest obstacle beside the torso on that side: the wall in simulation, and on the robot the cells of the policy's height grid that stand at least \SI{0.55}{\meter} high; this grid reaches \SI{0.75}{\meter} to each side, so on the robot an obstacle farther away is not counted.
Across all recordings on the office floor ($1324$ strides), the nearer the obstacle, the closer the hand passes the body: \SI{2.3}{\centi\meter} closer with an obstacle within \SI{0.3}{\meter} of the mid-plane and \SI{1.4}{\centi\meter} closer with one at \SIrange{0.3}{0.4}{\meter} (37 and 196 strides) than with none counted.
In simulation, over the strides of all scenes above, the same measure gives \SI{2.8}{\centi\meter} and \SI{2.0}{\centi\meter}.
In free walking, the closest pass of the hand within a stride is at a median of \SI{0.24}{\meter} from the mid-plane on the robot and \SI{0.21}{\meter} in simulation.
On the robot and in simulation, the difference remains when only the strides of straight walking are counted.
No reward term prescribes this response: training only penalizes arm contact with an obstacle (\cref{sec:goals}), so how far and when the arms give way is, like the speed and the route, the policy's own choice.

\section{Design Alternative: Two-Clock Memory}
\label{S-sec:memory}

\begin{figure}[ht]
  \centering
  \begin{tikzpicture}[tanfig]
  \begin{scope}[shift={(0.25,0)}]
    \node[panel] at (-0.25,2.95) {(a)\enspace Data flow of one control step};
    \node[lbl] (zin) at (0,1.9) {$\mathbf{z}_t$};
    \node[fastb, text width=13mm] (sruf) at (1.55,1.9) {fast unit\\$\mathrm{SRU}_f$};
    \node[slowb, text width=13mm] (srus) at (4.05,0.45) {slow unit\\$\mathrm{SRU}_s$};
    \node[sig] (ycat) at (6.45,1.9) {$\mathbf{y}_t$};
    \node[neut, text width=9mm] (head) at (7.7,1.9) {policy\\head};
    \node[blk, text width=9mm, minimum height=6mm] (clk) at (4.05,-0.95) {clock};
    \draw[flow] (zin) -- (sruf);
    \draw[flow] (sruf) -- node[lbl, above, pos=0.3] {$\mathbf{y}^{f}_t$} (ycat);
    \draw[flow] (ycat) -- (head);
    \draw[flow] (sruf.south) |- node[lbl, above, pos=0.75] {$\phi_p(\mathbf{y}^{f}_{t-1})$} ([yshift=1.6mm]srus.west);
    \draw[flow] (zin.south) |- node[lbl, below, pos=0.75] {$\mathbf{z}_t$} ([yshift=-1.6mm]srus.west);
    \draw[flow] (srus.east) -| node[lbl, above, pos=0.25] {$\mathbf{W}_u\mathbf{y}^{s}_t$} (ycat.south);
    \draw[flow, densely dashed] (clk) -- node[lbl, right, xshift=1.5pt] {$w_t$} (srus);
  \end{scope}

  \begin{scope}[shift={(10.6,0)}]
    \node[panel] at (-1.5,2.95) {(b)\enspace Clocks over the first second of an episode};
    \foreach \i in {1,...,5} \draw[cRule, line width=0.4pt] (1.12*\i,-0.5) -- (1.12*\i,2.3);
    \foreach \i in {1,...,50} \draw[cFast, line width=0.45pt] (0.112*\i,1.5) -- ++(0,0.5);
    \node[lbl, anchor=east] at (-0.15,1.75) {fast unit};
    \node[lbl, anchor=west] at (5.72,1.75) {$50$ updates};
    \draw[cSlow!40, line width=1.6pt, line cap=butt] (0,0.3) -- (5.6,0.3);
    \foreach \i in {1,...,5} {
      \draw[cSlow, line width=0.8pt, line cap=butt] (1.12*\i,0.3) -- (1.12*\i,0.82);
      \fill[cSlow] (1.12*\i,0.82) circle (1.9pt);
    }
    \node[lbl, anchor=east] at (-0.15,0.56) {slow unit};
    \node[lbl, anchor=west] at (5.72,0.56) {$5$ writes};
    \draw[cInk, line width=0.5pt] (0,-0.5) -- (5.6,-0.5);
    \foreach \s/\l in {0/0, 1/0.2, 2/0.4, 3/0.6, 4/0.8, 5/1.0} {
      \draw[cInk, line width=0.5pt] (1.12*\s,-0.5) -- (1.12*\s,-0.61);
      \node[lbl, anchor=north] at (1.12*\s,-0.64) {\l};
    }
    \node[lbl, anchor=east] at (-0.15,-0.52) {time (s)};
  \end{scope}
\end{tikzpicture}\par
  \caption{The two-clock memory: the fast unit is updated at every control step and the slow unit is written at every tenth. At a write, signaled by the dashed arrow in~(a), the slow unit reads the previous output of the fast unit and the encoded observation $\mathbf{z}_t$. The outputs of both units are concatenated as the input of the policy head. Between writes, the slow unit holds its state and its output, drawn as the line in~(b).}
  \label{S-fig:memory}
\end{figure}
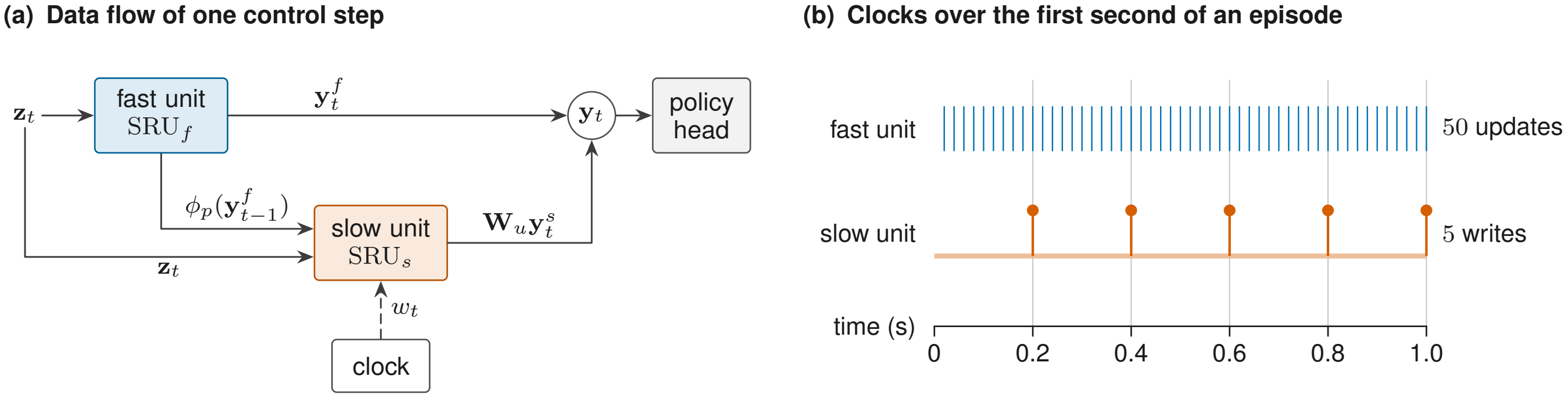

The two-clock memory carries the separation of time scales from the objective into the memory (\cref{sec:exp_alternatives}).
It keeps the SRU of \cref{eq:memory} as the \emph{fast} unit, updated at every control step, and adds a second SRU of the same width, the \emph{slow} unit, which is written only at every tenth control step, i.e., at \SI{5}{\hertz}, and holds its state in between (\cref{S-fig:memory}).
The fast unit is meant to support immediate state estimation and the slow unit the recall of terrain and route; this division of roles is left to learning.
The fixed period follows the clockwork RNN~\cite{koutnik2014clockwork}, in contrast to the learned boundaries of hierarchical multiscale RNNs~\cite{chung2017hierarchical}; unlike in the clockwork RNN, the slow unit reads the fast one and not the reverse.
\Cref{tab:alternatives} evaluates the two-clock memory with the objective, the critics, and the training protocol of the reference system; because its gain is small relative to the complexity that it adds, it is not part of the reference system (\cref{sec:exp_alternatives}).

Both units are SRUs as defined in \cref{S-eq:sru}, with output $\mathbf{y}$ and state $\mathbf{s}=(\mathbf{h},\mathbf{c})$.
The fast unit integrates the encoded observation $\mathbf{z}_t$ at every step,
\begin{equation}
  (\mathbf{y}^{f}_t,\mathbf{s}^{f}_t)=\mathrm{SRU}_f\big(\mathbf{z}_t;\ \mathbf{s}^{f}_{t-1}\big).
  \label{S-eq:fast}
\end{equation}
The slow unit is written on a fixed clock, at every $N$th control step $t$ of the episode, with $N=10$:
\begin{equation}
  w_t=\mathbf{1}\big[\,t \bmod N = 0\,\big].
  \label{S-eq:gate}
\end{equation}
The clock has no learned parameters and depends neither on the observation nor on the motion of the robot.
A write feeds the slow unit a compressed copy of the previous fast output and the current encoded observation, and between writes the unit holds its state and its output:
\begin{equation}
  (\mathbf{y}^{s}_t,\mathbf{s}^{s}_t) =
  \begin{cases}
    \mathrm{SRU}_s\big([\phi_p(\mathbf{y}^{f}_{t-1});\ \mathbf{z}_t];\ \mathbf{s}^{s}_{t-1}\big) & \text{if } w_t=1,\\[2pt]
    (\mathbf{y}^{s}_{t-1},\ \mathbf{s}^{s}_{t-1}) & \text{otherwise,}
  \end{cases}
  \label{S-eq:commit}
\end{equation}
where $\phi_p:\mathbb{R}^{512}\!\to\!\mathbb{R}^{128}$ is a linear layer followed by an ELU.
The slow output passes through a linear map $\mathbf{W}_u$ and is appended to the fast output:
\begin{equation}
  \mathbf{y}_t=\big[\mathbf{y}^{f}_t;\ \mathbf{W}_{u}\,\mathbf{y}^{s}_t\big]\in\mathbb{R}^{1024}.
  \label{S-eq:readout}
\end{equation}
$\mathbf{W}_u$ starts at zero, so that at initialization the actor computes the function of the reference system.
The slow unit is thus a recurrence over writes instead of control steps: each of its transitions spans \SI{0.2}{\second}, so the gradient crosses a rollout of $H=64$ steps (\cref{S-tab:hyper}) in six or seven of them, and what the unit keeps across a write is left to its gates.

\section{Design Alternative: Stability-Priority Gradient Projection}
\label{S-sec:projection}

The stability-priority projection carries the time-scale argument into the policy update: since every route presupposes balance, it gives stability priority over navigation, and both priority over the auxiliary losses (\cref{sec:exp_alternatives}).
It computes the actor gradients $\mathbf{g}^{k}=\nabla_\theta L^{k}$ of the two channels separately and resolves conflicts between them in favor of stability, similar to gradient surgery~\cite{yu2020gradient} but in one direction only, as in priority-based conflict resolution~\cite{munn2025scalable}.
It is adapted from the projection of Peri et al.~\cite{peri2025nonconflicting}, which removes from an energy gradient its component along the task gradient; here stability takes the place of the task, and only an opposing component is removed.
\Cref{tab:alternatives} evaluates the reference system with both projections of this section; because the gain is small relative to the complexity that the projections add, the reference system keeps the equal-weight sum of the two channel surrogates in \cref{eq:actor_loss}.

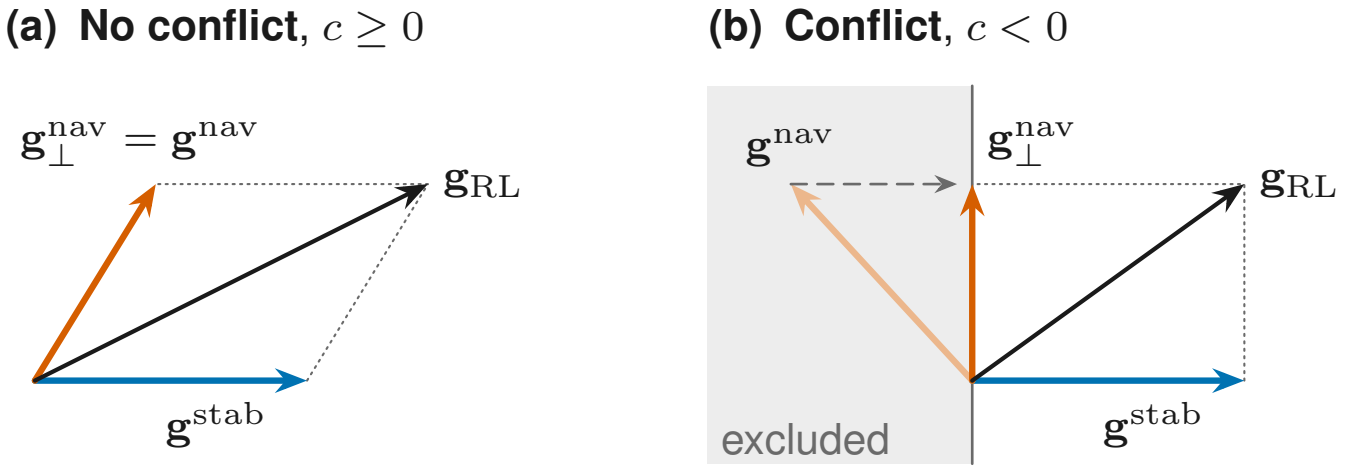
\begin{figure}[ht]
  \centering
  \begin{tikzpicture}[tanfig, >={Stealth[length=2.1mm,width=1.6mm]}]
  \tikzset{
    gs/.style={->, draw=cFast, line width=1.2pt},
    gn/.style={->, draw=cSlow, line width=1.2pt},
    gn0/.style={->, draw=cSlow!45, line width=1.2pt},
    gr/.style={->, draw=cInk, line width=0.8pt},
    aux/.style={draw=cMute, line width=0.4pt, densely dotted},
    cut/.style={->, draw=cMute, line width=0.5pt, densely dashed, >={Stealth[length=1.5mm,width=1.2mm]}},
  }
  \begin{scope}[shift={(0,0)}]
    \node[panel] at (-0.2,2.25) {(a)\enspace No conflict\mdseries, $c\ge 0$};
    \draw[aux] (1.8,0) -- (2.6,1.3) -- (0.8,1.3);
    \draw[gs] (0,0) -- (1.8,0);
    \draw[gn] (0,0) -- (0.8,1.3);
    \draw[gr] (0,0) -- (2.6,1.3);
    \node[lbl, anchor=north] at (1.2,-0.08) {$\mathbf{g}^{\mathrm{stab}}$};
    \node[lbl, anchor=south] at (0.7,1.36) {$\mathbf{g}^{\mathrm{nav}}_{\perp}=\mathbf{g}^{\mathrm{nav}}$};
    \node[lbl, anchor=west] at (2.64,1.3) {$\mathbf{g}_{\mathrm{RL}}$};
  \end{scope}
  \begin{scope}[shift={(6.2,0)}]
    \node[panel] at (-1.75,2.25) {(b)\enspace Conflict\mdseries, $c<0$};
    \fill[black!7] (-1.75,-0.55) rectangle (0,1.95);
    \draw[cMute, line width=0.5pt] (0,-0.55) -- (0,1.95);
    \node[note, anchor=south west] at (-1.72,-0.55) {excluded};
    \draw[aux] (1.8,0) -- (1.8,1.3) -- (0,1.3);
    \draw[gs] (0,0) -- (1.8,0);
    \draw[gn0] (0,0) -- (-1.2,1.3);
    \draw[cut] (-1.2,1.3) -- (-0.10,1.3);
    \draw[gn] (0,0) -- (0,1.3);
    \draw[gr] (0,0) -- (1.8,1.3);
    \node[lbl, anchor=north] at (1.2,-0.08) {$\mathbf{g}^{\mathrm{stab}}$};
    \node[lbl, anchor=south] at (-1.2,1.36) {$\mathbf{g}^{\mathrm{nav}}$};
    \node[lbl, anchor=south west] at (0.04,1.36) {$\mathbf{g}^{\mathrm{nav}}_{\perp}$};
    \node[lbl, anchor=west] at (1.84,1.3) {$\mathbf{g}_{\mathrm{RL}}$};
  \end{scope}
\end{tikzpicture}\par
  \caption{Stability-priority projection of the navigation gradient, from $\mathbf{g}^{\mathrm{nav}}$ to $\mathbf{g}^{\mathrm{nav}}_{\perp}$, without a conflict~(a) and with one~(b), where $c=\mathbf{g}^{\mathrm{stab}}\!\cdot\mathbf{g}^{\mathrm{nav}}$; $\mathbf{g}_{\mathrm{RL}}$ is the combined gradient. Navigation gradients in the gray region violate the constraint of \cref{S-eq:reserve_qp}. These are loss gradients; descent uses their negative direction.}
  \label{S-fig:projection}
\end{figure}

\subsection{Projection of the Navigation Gradient}
The stability gradient is never modified.
The navigation gradient is changed as little as possible such that the combined update keeps the first-order improvement that the stability gradient alone would achieve,
\begin{equation}
  \mathbf{g}^{\mathrm{nav}}_{\perp}=\arg\min_{\mathbf{g}}\ \tfrac12\lVert\mathbf{g}-\mathbf{g}^{\mathrm{nav}}\rVert^{2}
  \quad\text{s.t.}\quad
  \mathbf{g}^{\mathrm{stab}}\!\cdot\!\big(\mathbf{g}^{\mathrm{stab}}+\mathbf{g}\big)\ \ge\ \lVert\mathbf{g}^{\mathrm{stab}}\rVert^{2}.
  \label{S-eq:reserve_qp}
\end{equation}
This is the Euclidean projection of $\mathbf{g}^{\mathrm{nav}}$ onto a half-space, and with $c=\mathbf{g}^{\mathrm{stab}}\!\cdot\mathbf{g}^{\mathrm{nav}}$ its solution is (\cref{S-fig:projection})
\begin{equation}
  \mathbf{g}^{\mathrm{nav}}_{\perp}=\mathbf{g}^{\mathrm{nav}}-\frac{\min(c,0)}{\lVert\mathbf{g}^{\mathrm{stab}}\rVert^{2}}\,\mathbf{g}^{\mathrm{stab}} .
  \label{S-eq:projection}
\end{equation}
Aligned and orthogonal navigation gradients pass through unchanged; a conflict is resolved by removing the entire component of $\mathbf{g}^{\mathrm{nav}}$ that opposes $\mathbf{g}^{\mathrm{stab}}$.
The combined control gradient is $\mathbf{g}_{\mathrm{RL}}=\mathbf{g}^{\mathrm{stab}}+\mathbf{g}^{\mathrm{nav}}_{\perp}$.
The guarantee of \cref{S-eq:reserve_qp} is a first-order property of the raw surrogate gradients; the entropy term, the optimizer, and the finite step size act on the update afterward.

\subsection{Projection of the Auxiliary Gradients}
Similarly, the gradient $\mathbf{g}^{\mathrm{aux}}_j$ of each auxiliary loss $j\in\{\mathrm{rec},\mathrm{sym}\}$ may shape the representation only along directions that oppose neither the stability gradient nor the combined control gradient. With all gradients restricted to the parameters that the auxiliary loss reaches,
\begin{equation}
  \tilde{\mathbf{g}}^{\mathrm{aux}}_j=\arg\min_{\mathbf{g}}\ \tfrac12\lVert\mathbf{g}-\mathbf{g}^{\mathrm{aux}}_j\rVert^{2}
  \quad\text{s.t.}\quad \mathbf{g}^{\mathrm{stab}}\!\cdot\mathbf{g}\ge 0,\ \ \mathbf{g}_{\mathrm{RL}}\!\cdot\mathbf{g}\ge 0,
  \label{S-eq:aux_qp}
\end{equation}
and the result is rescaled to at most $0.1\,\lVert\mathbf{g}_{\mathrm{RL}}\rVert$ on these parameters.
The actor gradient is $\mathbf{g}_{\mathrm{RL}}+\nabla_\theta L^{\mathrm{ent}}+\sum_j\tilde{\mathbf{g}}^{\mathrm{aux}}_j$.

\end{document}